%% file: main.tex
\documentclass{article}

\usepackage{microtype}
\usepackage{graphicx}
\usepackage{subcaption}
\usepackage{booktabs} % for professional tables
\usepackage{hyperref}

\usepackage[eandd,final]{neurips_2026}

\usepackage{amsmath}
\usepackage{amssymb}
\usepackage{mathtools}
\usepackage{amsthm}
\usepackage{tabularx,booktabs,adjustbox,makecell,array}
\newcolumntype{Y}{>{\raggedright\arraybackslash}X} % wrapped, left-aligned X column

\usepackage[capitalize,noabbrev]{cleveref}
\usepackage{minted}
\usepackage[english]{babel}

\usepackage{algorithm}
\usepackage{tabularray}
\usepackage{float}
\usepackage{graphicx}
\usepackage{codehigh}
\usepackage[normalem]{ulem}
\UseTblrLibrary{booktabs}
\usepackage{subcaption}
\usepackage{booktabs} % for professional tables
\usepackage{listings}
\usepackage{threeparttable} % For better table notes
\UseTblrLibrary{siunitx}

\NewTableCommand{\tinytableDefineColor}[3]{\definecolor{#1}{#2}{#3}}
\usepackage{hyperref}
\usepackage{makecell} % Required package
\theoremstyle{plain}
\newtheorem{theorem}{Theorem}[section]
\newtheorem{proposition}[theorem]{Proposition}
\newtheorem{lemma}[theorem]{Lemma}

\theoremstyle{definition}

\theoremstyle{remark}

\usepackage[textsize=tiny]{todonotes}

\usepackage{hyperref}
\usepackage{comment}

\input{topmatter}

\title{Benchmarks as Measurement Instruments: Quantifying Signal and Noise for More Efficient AI Evaluations Under Distribution Shift}
\author{
    \textbf{Michael Hardy}$^{1,*}$ \qquad
    \textbf{Anka Reuel}$^{1,*}$ \\
    \textbf{Jodi M. Casabianca}$^{2}$ \quad
    \textbf{Hansol Lee}$^{1}$ \quad
    \textbf{Ben Domingue}$^{1}$ \\
    \textbf{Sanmi Koyejo}$^{1}$ \quad
    \textbf{Mykel Kochenderfer}$^{1}$ \\[0.5em]
    $^{1}$Stanford University \quad
    $^{2}$BroadMetrics \\[0.5em]
    \texttt{hardym@stanford.edu} \quad
    \texttt{anka.reuel@stanford.edu}\\[0.5em]
    {\small $^{*}$Equal contribution.} 
}

\begin{document}
\maketitle

\input{sections/0abstract}

\input{sections/1intro}

\input{sections/2relatedwork}

\input{sections/3method_new}

\input{sections/5exp}

\input{sections/8impactstatement}

\clearpage
\bibliographystyle{abbrvnat}
\bibliography{references}

\input{checklist}

\appendix
\onecolumn

\input{apx/limitations}

\input{apx/equations/correlation_attenuation_notes}

\input{apx/dataset_apx}
\input{apx/full_results}

\input{apx/distr_shift_formal}

\input{apx/dist_design_shift_formal}

\input{apx/temporal_cohort}
\input{apx/lambda_star}

\input{apx/multifacet}
\newpage

\input{apx/benchmarks_list}

\end{document}

%% file: topmatter.tex
\usepackage{amsmath,amsfonts,amsthm,amssymb}
\allowdisplaybreaks
\usepackage{graphicx}
\usepackage{url}
\usepackage{color}
\usepackage{algorithm}
\usepackage{bm}
\usepackage{stackrel}
\usepackage{enumitem}
\usepackage[parfill]{parskip}
\usepackage{tabularx}
\usepackage{bbm}
\usepackage{natbib}
\usepackage{textcomp}
\usepackage{tikz}
\usetikzlibrary{arrows.meta, positioning}
\usepackage{multirow}
\usepackage{amsmath}
\usepackage{mathrsfs}
\usepackage{booktabs}
\usepackage{listings}
\usepackage{longtable}
\usepackage{booktabs}
\usepackage{subcaption}
\usepackage{makecell}

\newcolumntype{M}[1]{>{\centering\arraybackslash}m{#1}} % Adjust column width

%% file: sections/0abstract.tex
\begin{abstract}
AI evaluations increasingly inform model comparisons, deployment decisions, and governance, yet their scores are often interpreted without establishing how reliably they support those conclusions. We formulate evaluation reliability as a measurement problem and use Generalizability Theory to decompose variation into model signal and measurement error. We provide tooling to distinguish reliability for model comparisons from dependability of absolute performance on new, similar tasks, allowing practitioners to assess whether an evaluation can support an intended conclusion, how many tasks are needed, and whether additional effort should go toward more tasks, repeated runs, improved judging, or other evaluation conditions. Across 127 benchmarks, we find that reliability varies substantially with evaluation design and model population. In particular, reliability frequently declines as models improve and top-performing systems become more similar: among benchmarks with sufficient models, only 44\% achieve $G\geq0.9$ for comparisons among the top ten models. We also show that reliable aggregate rankings can provide much weaker evidence about performance over small numbers of future, similar tasks. Finally, we derive a signal-informed item selector for the many-item, few-model regime common in AI evaluation. When selecting only 10\% of benchmark items using weaker models and applying them to stronger ones, it improves relative reliability over random selection in 46 of 51 settings, showing how evaluation cost can be reduced while preserving more reliable model comparisons.\footnote{Data and code are available at \url{https://github.com/hardy-education/benchmark_reliability}}

\end{abstract}

%\begin{abstract}
%Unidimensionality underpins measurement validity, yet traditional psychometric diagnostics (e.g., Pearson correlations, linear FA) hinge on strong distributional and linearity assumptions often violated by noisy, heterogeneous benchmarks --- particularly in AI evaluation datasets where item difficulty and dependence structures are complex.
%We present a suite of nonparametric methods and software (\texttt{nirtx}) that: (i) quantify interitem association via rank- and energy-based statistics; (ii) measure monotonic predictability using signed isotonic $R^2$; (iii) assess unidimensionality with assumption-lean indices (negative-edge violations, $\tau$, congeneric $\rho_c$); (iv) perform factor analysis on quasi-covariance matrices with principled regularization; and (v) provide partial associations conditioning on rest/total scores to separate multidimensionality from assumption violations and idiosyncratic noise.
%We illustrate how these tools resolve ambiguities on a widely used educational dataset (\texttt{hsmath.csv}), which is primarily unidimensional but contains secondary structure and many noisy items, and we discuss implications for AI benchmark design.
%\end{abstract}

%% file: sections/1intro.tex
\section{Introduction}

AI evaluations now sit at the center of research, deployment, and governance, informing procurement decisions, capability claims, safety thresholds, and regulatory oversight \citep{hardy2025more, maslej2025artificial}. Yet evaluation scores are often interpreted as stable evidence about model performance even when changes to item selection, grading, formatting, or stochastic inference can substantially alter reported scores and rankings \citep{truong2025fantastic, zhang2024inherent}. This raises a basic measurement question: how reliably do evaluation results support the conclusions drawn from them?

%For example, in early 2025, Artificial Analysis revised its evaluation of Meta's Llama~4 models after changing which answers were graded as correct. The model weights and task coverage were unchanged, yet leaderboard positions shifted by up to six places and composite scores by up to 20\% \citep{ArtificialAnlys2025Llama4Evals}. Such changes illustrate a basic measurement problem: observed evaluation results reflect both systematic differences among models and variation introduced by the particular conditions under which they are measured.

But asking whether an evaluation is ``reliable'' does not have a single answer. Consider a company deciding which model to deploy to handle customer-support requests. It evaluates several candidate models on a benchmark constructed from a sample of its own historical customer-support tickets and may want to know:
\begin{enumerate}[leftmargin=0.6cm,nosep]
\item Would the same models still be ranked in the same order if the benchmark contained a different set of comparable customer-support tickets?
\item If model A outperforms model B on the benchmark, how consistently would A also outperform B on a small set of new customer-support tickets?
\item If model A achieves, say, an 80\% success rate on the benchmark, how consistently would a similar success rate recur on new customer-support tickets?
\end{enumerate}
These questions concern different conclusions and therefore different notions of reliability. A benchmark may very reliably establish that one model has higher average performance than another while providing much weaker support for the claim that the same model will outperform on a small set of future similar tasks, or that its observed success rate will recur on those tasks. We analyze these questions using a variance-decomposition framework grounded in Generalizability theory (G-theory)\citep{brennan_generalizability_2001}. Rather than treating reliability as an intrinsic property of an evaluation, we characterize it relative to the conclusion it is intended to support, the model population being evaluated, and the sources of variation in the evaluation design.

\begin{figure}[t!]
    \centering
    \includegraphics[width=\linewidth]{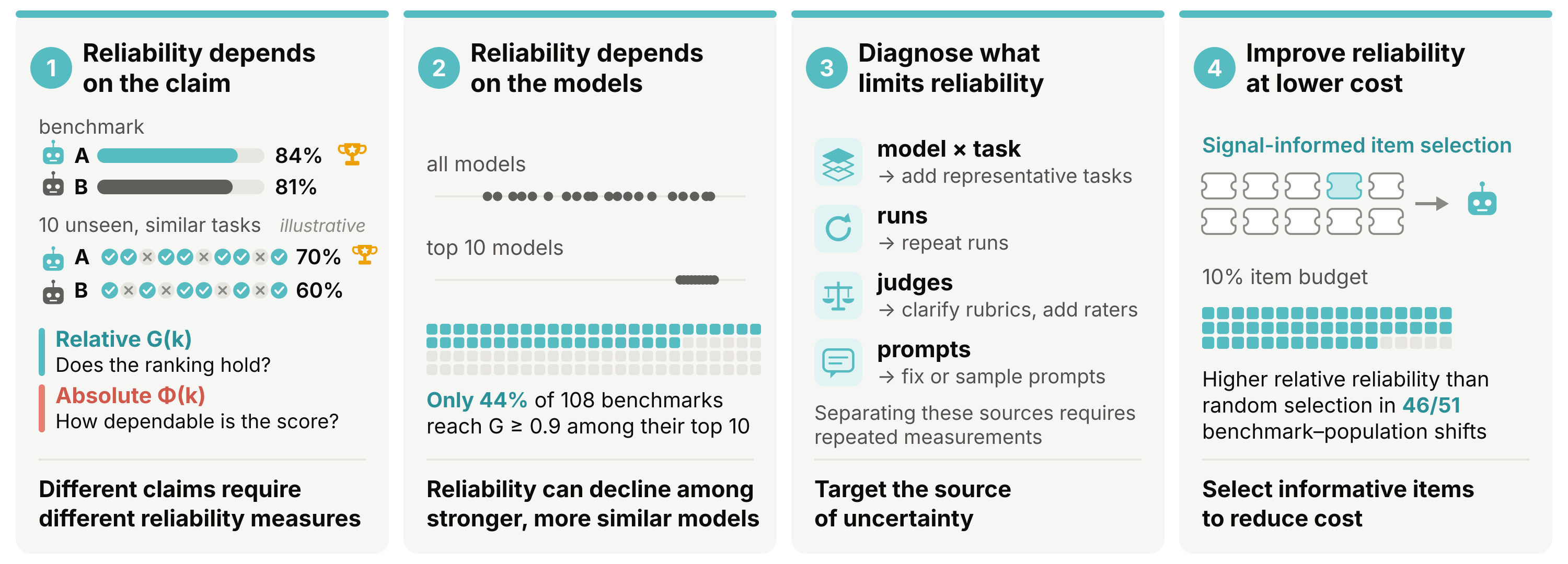}
    \caption{\textbf{Four contributions to reliable and efficient AI evaluation.} Reliability depends on the intended claim and model population. Variance decomposition identifies sources of uncertainty and informs evaluation design, while signal-informed item selection can improve reliability at lower cost. The examples in Panel 1 are illustrative.}
    \label{fig:placeholder}
\end{figure}

\paragraph{Our contributions.}
\begin{itemize}[leftmargin=0.6cm,nosep]

\item \textbf{We formalize evaluation reliability relative to the conclusion an evaluation is intended to support.}
Using G-theory, we distinguish reliability for comparing models from dependability of absolute performance on new, similar tasks. We derive the corresponding reliability coefficients and decision studies, which quantify how reliably an evaluation supports each conclusion.

\item \textbf{We show empirically that evaluation reliability does not necessarily transfer across model populations and can deteriorate as the models being compared become stronger.}
Across 127 public benchmarks, the same evaluation can reliably separate a broad model population while providing much weaker evidence among stronger, more similar models. Among benchmarks with sufficient models, only 44\% achieve $G \geq 0.9$ for comparisons among the top ten models. Reliability should therefore be assessed for the model population and conclusion of interest rather than treated as an intrinsic property of an evaluation.

\item \textbf{We provide diagnostics for identifying what limits reliability and what additional evaluations would help.}
Our variance decomposition separates model signal from task and residual variation; richer repeated-measurement designs can further isolate sources such as stochasticity, judges, prompts, and scaffolds. These estimates show whether additional tasks, repeated runs, or measurements along other evaluation facets are likely to improve reliability, and when low reliability instead reflects limited signal in the target model population.

\item \textbf{We develop signal-informed item selection for more efficient model comparisons.}
In the many-item, few-model regime common in AI evaluation, classical item-level reliability measures are ill-posed. We derive $\lambda_6^\star$, a tractable signal-informed selector designed for this setting, and evaluate it when items are selected using weaker models and applied to stronger ones. At a 10\% item budget, $\lambda_6^\star$ improves relative reliability over random selection in 46 of 51 such benchmark--population shifts, more consistently than other methods.
\end{itemize}

%% file: sections/2relatedwork.tex
\section{Related Work}\label{sec:related_work}

%Across the following lines of work, benchmarks are analyzed for errors, structure, efficiency, or construct validity, but benchmark reliability itself is rarely treated as a measurable property. In contrast, our work frames benchmarks as measurement instruments and explicitly decomposes observed performance variance into signal and noise components. This enables direct estimation of reliability at both the benchmark and item levels, providing a principled basis for interpreting benchmark scores and rankings.

\textbf{Evaluation Fragility \& Reliability.}
A growing body of work documents fragility and uncertainty in AI evaluations. Data-centric and psychometric analyses identify label errors, ambiguous items, and evaluation choices that can alter scores and leaderboard rankings \citep{northcutt2021pervasive,truong2025fantastic,zhang2024inherent,alzahrani2024benchmarks}. Other work quantifies specific sources of variation: \citet{madaan2024variance} study variation across training runs, trajectories, and scoring choices; \citet{miller2024errorbars} advocates for reporting uncertainty around evaluation scores and model differences; and \citet{homan2024ratings} show that too few repeated responses can undermine significance testing. Work on benchmark saturation similarly asks whether evaluations continue to distinguish increasingly capable models \citep{akhtar2026benchmarksplateau,vendrow2025reliability}.  \citet{heineman2025signal} characterize benchmarks by signal (what they define as the ability to separate models) and noise from training-step variability, showing that higher signal-to-noise ratios support lower scaling-law prediction error. We extend this perspective by distinguishing reliability for model comparisons from absolute-performance claims, making reliability population-dependent, and using G-Theory to decompose sources of variation so practitioners can diagnose whether an evaluation supports a given decision and what additional measurement would help.

\textbf{Efficient Evaluation and Benchmark Score Prediction.}
Motivated by evaluation cost, a growing literature seeks to reproduce full-benchmark scores or rankings from substantially fewer items, including microbenchmarking, anchor-point selection, IRT-based subset construction, and rank-preserving subset selection \citep{yauney2025reliable,vivek_anchor_2024,maiapolo2024tinybenchmarks,saranathan2025sublime,perlitz_efficient_2024,yauney_how_2025}. Benchmark-prediction methods similarly estimate unobserved full-benchmark performance from partial evaluations \citep{zhang2025benchmark}. These approaches optimize different targets, but many exploit performance relationships learned from previously evaluated models. Importantly, \citet{zhang2025benchmark} show that their effectiveness can deteriorate substantially when applied to stronger models outside the range used to construct or fit the efficient evaluation. Our work instead asks whether a reduced evaluation remains reliable for the target model population and conclusion. We re-estimate reliability after signal-informed item selection and under shifts toward stronger models, and develop an item selector for the many-item, few-model regime that tests whether items chosen on weaker models preserve reliable comparisons among stronger ones.

%% file: sections/3method_new.tex
\section{Methodology}
\label{sec:methodology}

\subsection{Evaluation setting}
\label{sec:methodology-setting}

We treat an AI evaluation as a measurement instrument: observed scores are used to compare models or support claims about their performance. Benchmarks provide our primary empirical setting, with each benchmark comprising a set of tasks or items over which model performance is aggregated.

Our analyses draw on up to 127 public benchmark instances from five sources of benchmark evaluation data: the \textit{Open LLM Leaderboard}~\citep{fourrier_open_2024}, \textit{HELM}~\citep{liang_holistic_2023}, \textit{What AI Benchmarks Actually Measure (WABM)}~\citep{desai_what_2026}, \textit{Open-Eval}~\citep{jiang_ai_2026}, and \textit{Every Eval Ever (EEE)}~\citep{batzner_every_2026}. We additionally use CAREBench~\citep{krishna-kumar_carebench_2026} to illustrate the application of our methodology to richer evaluation designs with repeated runs and multiple judges. Full details on dataset construction, benchmarks, as well as model and item counts are reported in Appendix~\ref{app:benchmarks-list}.

\subsection{Defining signal and noise with variance decomposition}
\label{sec:methodology-var_decomp}

We use G-theory \citep{brennan_generalizability_2001,cronbach_my_2004} to separate systematic differences between models from variation due to evaluated tasks and other measurement facets. Following G-theory, for a specified model population, we treat benchmark items as a sample from a universe of admissible, comparable tasks to which the evaluation is intended to generalize. For example, in a customer-support evaluation, the observed test set may contain a few hundred historical tickets, while the target task universe is the broader set of similar customer-support tickets the models could encounter.

For model $m$ evaluated on item $i$, we decompose the observed score as
\begin{equation}
Y_{mi}=\mu+u_m+v_i+e_{mi},
\qquad
\operatorname{Var}(Y_{mi})=V
=\sigma_M^2+\sigma_I^2+\sigma_R^2.
\label{eq:gt_model}
\end{equation}
Here, $\mu$ is the overall mean, and the remaining mean-zero, mutually orthogonal components are:
\begin{itemize}[leftmargin=0.6cm,nosep]
    \item $\sigma_M^2$ (\emph{model signal}): systematic differences in models' expected performance over the task universe;
    \item $\sigma_I^2$ (\emph{item variation}): differences in population-average task difficulty;
    \item $\sigma_R^2$ (\emph{residual variation}): model--item interaction and remaining evaluation noise.
\end{itemize}

Model-item interaction captures cases where models have different strengths across tasks within the same test set. For example, in a customer-support evaluation, one model may perform better on billing questions while another performs better on technical troubleshooting. Such variation may reflect meaningful specialization or indicate that the evaluation combines multiple underlying constructs. Either way, it reduces the stability of an estimate of average performance across the task universe. In addition, to separate this task-specific variation from run-to-run stochasticity, we need multiple responses from each model on each item.

The decomposition applies to binary and bounded scores on their observed scale. We estimate nonnegative variance components by REML under a crossed random-intercept working model, using observed cells for incomplete matrices and averaging replicates and prompt variants within model--item cells. 

The model--item decomposition is the simplest G-theory design, so $\sigma_R^2$ absorbs model--item interaction and other unmodeled variation. Richer designs can model facets such as repeated runs, judges, prompts, or scaffolds explicitly, separating their contributions from $\sigma_R^2$ and helping identify what limits reliability. We illustrate this in an example in  Section~\ref{sec:improving-reliability} by explicitly modeling variation from repeated runs and judges. Estimation assumptions and richer designs are described in Appendices~\ref{app:gt-estimation} and~\ref{app:multifacet-reliability}.

\subsection{Relative and absolute reliability}
\label{sec:methodology-reliability}
\label{subsec:relative-absolute}

For $n$ independently sampled, equally weighted items, shared across models, averaging reduces item and residual variance by $1/n$ while leaving between-model signal unchanged. For model comparisons, common item-difficulty effects cancel, giving the \emph{generalizability coefficient}
\begin{equation}
G(n)=
\frac{\sigma_M^2}
{\sigma_M^2+\sigma_R^2/n}.
\label{eq:g_rel}
\end{equation}
$G(n)$ measures how consistently the evaluation distinguishes models across different samples of comparable tasks. For example, if model A outperforms model B on a customer-support benchmark, a high $G(n)$ indicates that A would also tend to outperform B on another sample of similar tickets.

For claims about absolute performance, item difficulty also matters because an easier or harder task sample can change the observed score. The \emph{dependability coefficient} is therefore
\begin{equation}
\Phi(n)=
\frac{\sigma_M^2}
{\sigma_M^2+(\sigma_I^2+\sigma_R^2)/n}.
\label{eq:g_abs}
\end{equation}
$\Phi(n)$ measures how consistently absolute performance levels recur across samples of new, comparable tasks. If a model achieves an 80\% success rate on a customer-support benchmark, for example, $\Phi(n)$ captures how reliably a similar performance level would be observed on future, similar tickets.

Because absolute claims are affected by both item and residual variation, whereas comparisons are affected only by residual variation, $\Phi(n)\leq G(n)$. An evaluation can therefore reliably show that one model outperforms another while providing weaker evidence about the absolute average performance either would achieve on $n$ similarly constructed tasks.

These coefficients quantify generalization across alternative samples of comparable tasks. If the target is only the fixed test set itself, item sampling is not a source of uncertainty, although other evaluation facets may still introduce variation as discussed in Section~\ref{sec:methodology-var_decomp} and Appendix~\ref{app:design-dependence}.

\label{subsec:estimation-map}
The corresponding signal-to-noise ratios are
\begin{equation}
\operatorname{SNR}_{\mathrm{rel}}(n)
=\frac{n\sigma_M^2}{\sigma_R^2},
\qquad
\operatorname{SNR}_{\mathrm{abs}}(n)
=\frac{n\sigma_M^2}{\sigma_I^2+\sigma_R^2}.
\label{eq:snr_def}
\end{equation}
Reliability equals $\operatorname{SNR}/(1+\operatorname{SNR})$. Connections to explained variance and rank stability are developed in Appendix~\ref{app:reliability_rank_connection}. 
We demonstrate the use of three SNR thresholds---4, 9, and 100--inspired by laboratory science, signal engineering.  $\operatorname{SNR}=9$, means that measurement-error SD is one-third of between-model SD; it does not mean that every model comparison is correct with probability $0.9$. equivalent to reliability $0.9$. For SNR=100, error is about 10\% of estimated population SD, as an illustrative reference point rather than a universal adequacy threshold. 
Common plot boundaries use a common reference item count; benchmark-specific reliability uses each benchmark's actual length.

\label{sec:methodology-shift}
Reliability is also population-dependent because $\sigma_M^2$ reflects between-model variation within the models being compared. Near saturation, signal can shrink faster than error (Appendix~\ref{app:reliability_shift}). We therefore re-estimate all variance components for the full model set, the higher-performing 50\%, and the top ten models.

\subsection{Evaluation design}
\label{sec:methodology-design}
\label{sec:methodology-optimized}

G-theory also supports \emph{decision studies}: projecting reliability at alternative item counts using Eqs.~\eqref{eq:g_rel}--\eqref{eq:g_abs}. These projections assume additional comparable, independently sampled items. Define
\[
B_{\mathrm{rel}}=\sigma_R^2,
\qquad
B_{\mathrm{abs}}=\sigma_I^2+\sigma_R^2.
\]
For decision type $d\in\{\mathrm{rel},\mathrm{abs}\}$, target reliability $r\in(0,1)$, and $\sigma_M^2>0$, the independent-item design requires
\begin{equation}
n_d^\star
=
\max\left\{
1,\,
\left\lceil
\frac{r}{1-r}\frac{B_d}{\sigma_M^2}
\right\rceil
\right\}.
\label{eq:required-items}
\end{equation}
Thus, given the estimated signal and error variance, $n_d^\star$ is the minimum number of comparable tasks required to reach target reliability $r$.

Selecting different tasks can change the measurement target and all variance components, so optimized subsets require a new variance decomposition and checks on retained task coverage\citep{salaudeen_measurement_2025}. Correlated tasks, unequal weights, and repeated runs require design-specific adjustments described in Appendix~\ref{app:design-dependence}.

For relative model comparisons, we additionally introduce $\lambda_6^\star$ (Appendix~\ref{app:lambda_star}), a signal-informed item-selection method designed for the many-item, few-model regime common in AI evaluation and for settings where items selected using existing models are later applied to stronger ones. We score items on lower-performing models and evaluate the selected subsets on higher-performing models. Because item selection can change both reliability and the construct being measured, $\lambda_6^\star$ informs selection but does not itself guarantee improved reliability or validity.

%% file: sections/5exp.tex
\section{Results}
\subsection{Reliability of Model Comparisons}
\label{sec:results_comparison}

We first ask whether an evaluation reliably distinguishes the models being compared. Relative reliability $G$ measures whether between-model differences are large enough, relative to variation in error sources, to preserve model ordering across new samples of comparable tasks.

\begin{figure*}[t]
    \centering
    \begin{subfigure}[t]{0.5\textwidth}
        \centering
        \includegraphics[width=\linewidth]{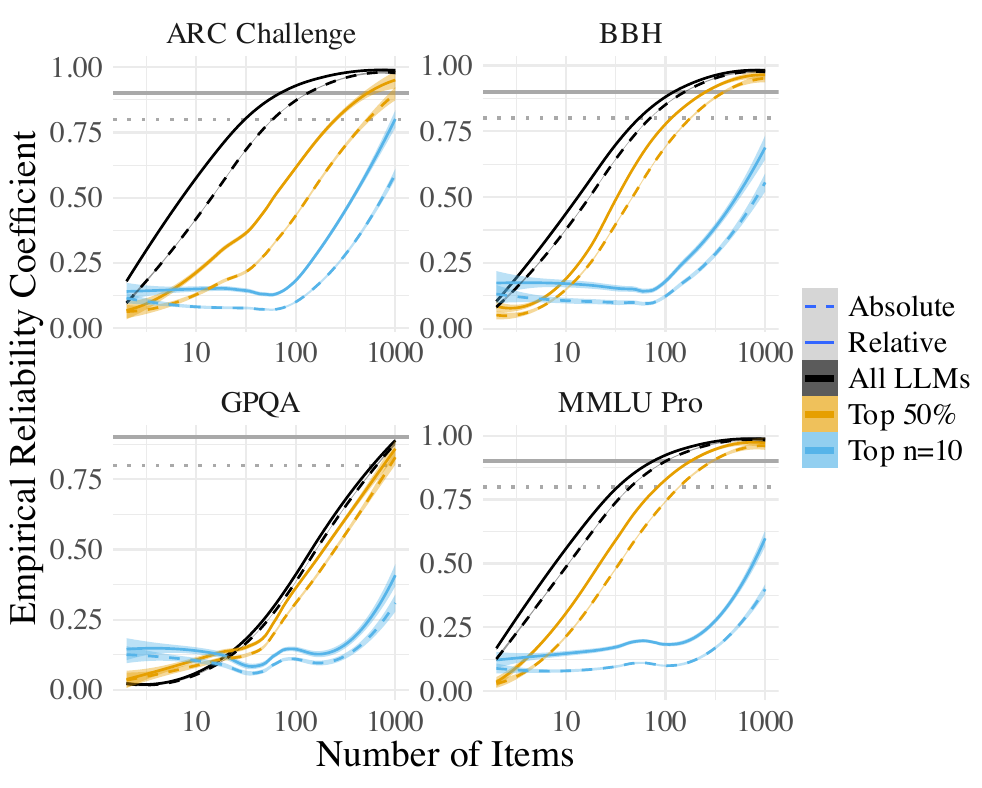}
        \caption{Reliability as a function of the number of evaluation items across different model populations.}
        \label{fig:reliability_curves}
    \end{subfigure}
    \hfill
    \begin{subfigure}[t]{0.49\textwidth}
        \centering
        \includegraphics[width=\linewidth]{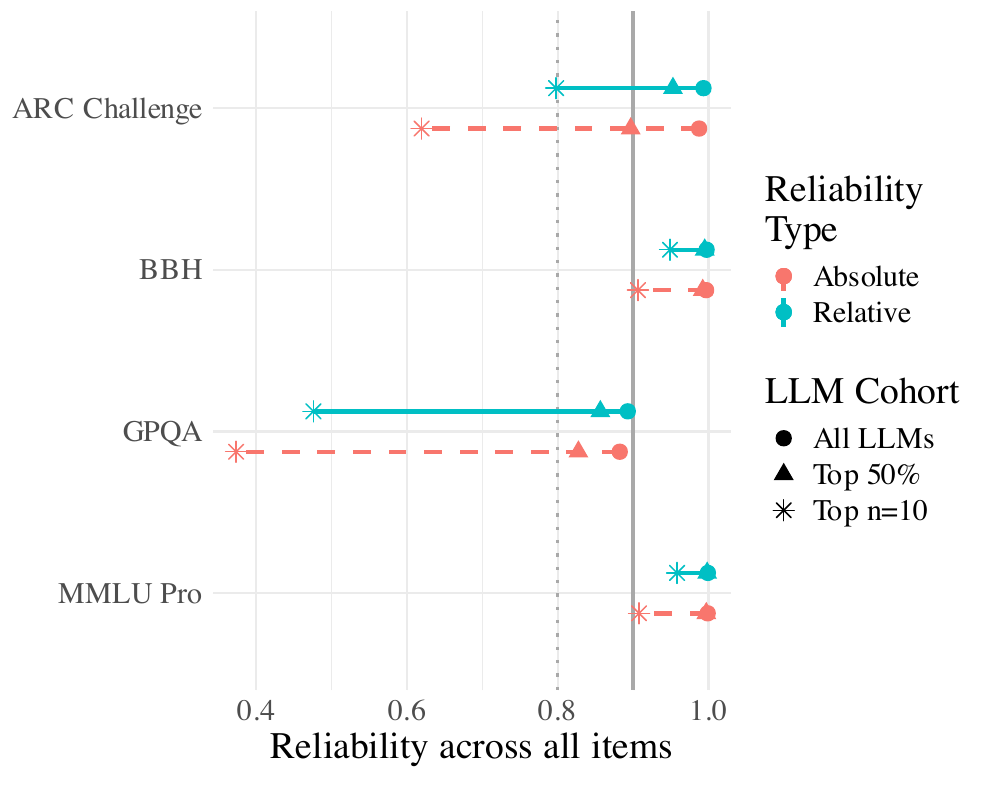}
        \caption{Relative and absolute reliability using all benchmark items.}
        \label{fig:reliability_all_items}
    \end{subfigure}

    \caption{\textbf{Reliability depends on evaluation design, model population, and intended conclusion.}
    Relative and absolute reliability can differ substantially (b), and restricting attention to higher-performing model populations can reduce the reliability of the same benchmark (a). Horizontal lines: $\mathrm{SNR}=9$ (dark red) and $\mathrm{SNR}=4$ (gray). Results for all evaluated benchmarks are in Appendix~\ref{app:full_results}.}
    \label{fig:reliability_population}
\end{figure*}

\paragraph{Reliability varies substantially across evaluations and item budgets.}
Figure~\ref{fig:reliability_curves} shows projected $G(n)$ as the number of evaluated items increases. Across the 18 Open LLM Leaderboard and HELM benchmarks for which we have detailed item-level responses, reliability curves differ substantially: additional items generally improve reliability by averaging over model--item variation, but some evaluations reach high reliability with far fewer items than others. Thus, benchmark size alone is not informative about measurement quality; what matters is the amount of between-model signal relative to residual variation.

\paragraph{Reliability does not necessarily transfer to stronger model populations.}
We re-estimate all variance components for the full model population, the higher-performing 50\%, and the top ten models. As Figure~\ref{fig:reliability_population} shows, restricting attention to a small set of top models---often the relevant comparison when new models are launched---can reduce between-model signal and substantially lower the reliability of the same evaluation. Across the 108 benchmarks with at least 20 models, only 44\% achieve $G\geq0.9$ when comparing the top ten models; median relative SNR is 5.7, corresponding to $G\approx0.85$, and only 16\% reach $G\geq0.99$. On 14 benchmarks, estimated between-model variance among the top ten is zero. A benchmark that reliably separates a broad model population may therefore provide much weaker evidence for comparisons among leading systems.

\subsection{Generalizing Benchmark Results to New, Similar Tasks}
\label{sec:results_newtasks}

We next ask whether a reliable benchmark result also predicts what will happen on the smaller number of tasks a model actually encounters in production. A benchmark with hundreds or thousands of items may reliably show that Model A performs better than Model B on average, yet provide much weaker evidence that A will also outperform B on the next customer-support ticket, ten escalation cases, or a few dozen coding tasks. Over such small workloads, differences between individual tasks matter much more because they have less opportunity to average out.

\begin{table*}[t]
  \centering
  \small
  \caption{\textbf{Proportion of  benchmarks that can reliably separate the top models.}
  Rel.\ and Abs.\ give the percentage of benchmarks whose signal-to-noise ratio \eqref{eq:snr_def}  reaches each landmark $R$ when the population is the five (123 benchmarks with at least 10 models) or ten (108 benchmarks with at least 20 models) highest-scoring models.
  % Values are the G-theory expectation for random item selection: the SNR of a benchmark of the same length drawn at random from the same item universe, from variance components estimated within the population.
  % Relative reliability, $\mathrm{SNR}_{\mathrm{rel}} = n\sigma^2_M/\sigma^2_R$, concerns the models' ordering; absolute reliability, $\mathrm{SNR}_{\mathrm{abs}} = n\sigma^2_M/(\sigma^2_I+\sigma^2_R)$, concerns their score levels and also counts item difficulty as noise.
  % $G = R/(1+R)$, and 
  % The standard error of measurement (SEM) is $\sigma_M/\sqrt{R}$; 
  Amplitude $k$ means a signal SD $k$ times the error SD ($R = k^2$).
  \emph{Adjacent order} is the probability that two adjacent models are ordered correctly when $\mathrm{SNR}_{\mathrm{rel}} = R$, $\Phi(d\sqrt{R/2})$ for a gap of $d\sigma_M$, if the $k$ models were evenly spaced. %($d = 0.63$ for $k = 5$ and $0.33$ for $k = 10$).
  No spacing with the same spread has a larger smallest gap, so in any top $k$ the closest pair is ordered correctly at most this often.
  \emph{Items needed} is the median, over benchmarks, of the length that would reach $\mathrm{SNR}_{\mathrm{rel}} = R$ by \eqref{eq:required-items}. %, $\lceil R\sigma^2_R/\sigma^2_M\rceil$, if SNR grows linearly with the number of items (two significant figures); absolute targets need 2.1 times as many. 
  The median benchmark has 1{,}000 items.
  Median observed SNRs are 4.3 (relative) and 2.3 (absolute) for the top five and 5.7 and 2.9 for the top ten.
  On 26 and 14 benchmarks, respectively, the model variance ($\hat\sigma^2_M=0$).
  % $R = 100$ and $400$ stand for the landmarks 99--100 and 399--400. 
  % Landmarks describe precision; whether one suffices depends on the decision (Appendix~\ref{app:snr-interpretation}, Table~\ref{tab:app-snr-landmarks}).
  % Variance components are exact REML for complete matrices and \texttt{lmer} on the observed cells otherwise (49 and 54 benchmarks).
  }
  \label{tab:snr-thresholds}
  \vspace{4pt}
  \footnotesize
  \setlength{\tabcolsep}{3pt}
  \begin{tabular}{@{}rr>{\raggedright\arraybackslash}p{3.95cm}rrrrrrrr@{}}
    \toprule
    & & & \multicolumn{4}{c}{Top 5 models} & \multicolumn{4}{c}{Top 10 models} \\
    \cmidrule(lr){4-7}\cmidrule(l){8-11}
    & & & Adjacent & Items & \multicolumn{2}{c}{Benchmarks} & Adjacent & Items & \multicolumn{2}{c}{Benchmarks} \\
    \cmidrule(lr){6-7}\cmidrule(l){10-11}
    \textbf{SNR} & $\boldsymbol{G}$ & \textbf{Interpretation} & order & needed & Rel. & Abs. & order & needed & Rel. & Abs. \\
    \midrule
    % 1 & 0.500 & Equal signal and error & 0.67 & 240 & 70\% & 62\% & 0.59 & 140 & 74\% & 69\% \\
    4 & 0.800 & Broad screening, not fine ranking; %like an $F$ test with only 80\% power %at $\alpha=0.05$ 
    & 0.81 & 960 & 51\% & 41\% & 0.68 & 570 & 57\% & 45\% \\
    9 & 0.900 & Broad discrimination; inspired by LOD in lab science, metrology  & 0.91 & 2{,}200 & 37\% & 29\% & 0.76 & 1{,}300 & 44\% & 36\% \\
    19 & 0.950 & High population-level precision, but pairwise
95\% half-width $\approx.64\sigma_M$ & 0.97 & 4{,}600 & 24\% & 19\% & 0.85 & 2{,}700 & 33\% & 23\% \\
    % 25 & 0.962 & Inspired by Rose imaging criterion; SEM is one-fifth of population SD. & 0.99 & 6{,}000 & 21\% & 16\% & 0.88 & 3{,}600 & 28\% & 23\% \\
    % 31.6 & 0.969 & 15~dB engineering reference & 0.99 & 7{,}600 & 19\% & 16\% & 0.91 & 4{,}500 & 25\% & 21\% \\
    % 49 & 0.980 & Suitable for tighter comparisons, subject to their required resolution and error tolerance. & $>$0.99 & 12{,}000 & 17\% & 13\% & 0.95 & 7{,}000 & 22\% & 19\% \\
    100 & 0.990 & Error is about 10\% of $\sqrt{\hat\sigma^2_M}$, not 10\% of %capability or of 
    every model gap & $>$0.99 & 24{,}000 & 11\% & 7\% & 0.99 & 14{,}000 & 16\% & 14\% \\
    % 400 & 0.998 & Single-model 95\% half-width is about $.10\sigma_M$; fine ordering still depends on actual gaps. & $>$0.99 & 96{,}000 & 3\% & 1\% & $>$0.99 & 57{,}000 & 4\% & 2\% \\
    \bottomrule
  \end{tabular}
\end{table*}

\paragraph{Dependability depends on workload size and the claim being made.}
If the claim is that Model A will continue to outperform Model B on $k$ new, comparable tasks not part of the original test set, its dependability is captured by $G(k)$. If the claim concerns a model's absolute performance---for example, whether an observed success rate will recur over $k$ new tasks---the relevant quantity is $\Phi(k)$, which additionally treats variation in average task difficulty as error. Absolute claims are therefore at least as demanding as relative ones, $\Phi(k)\leq G(k)$ (see Table~\ref{tab:snr-thresholds}).

\begin{figure*}[h!]
\centering
\includegraphics[width=0.8\textwidth]{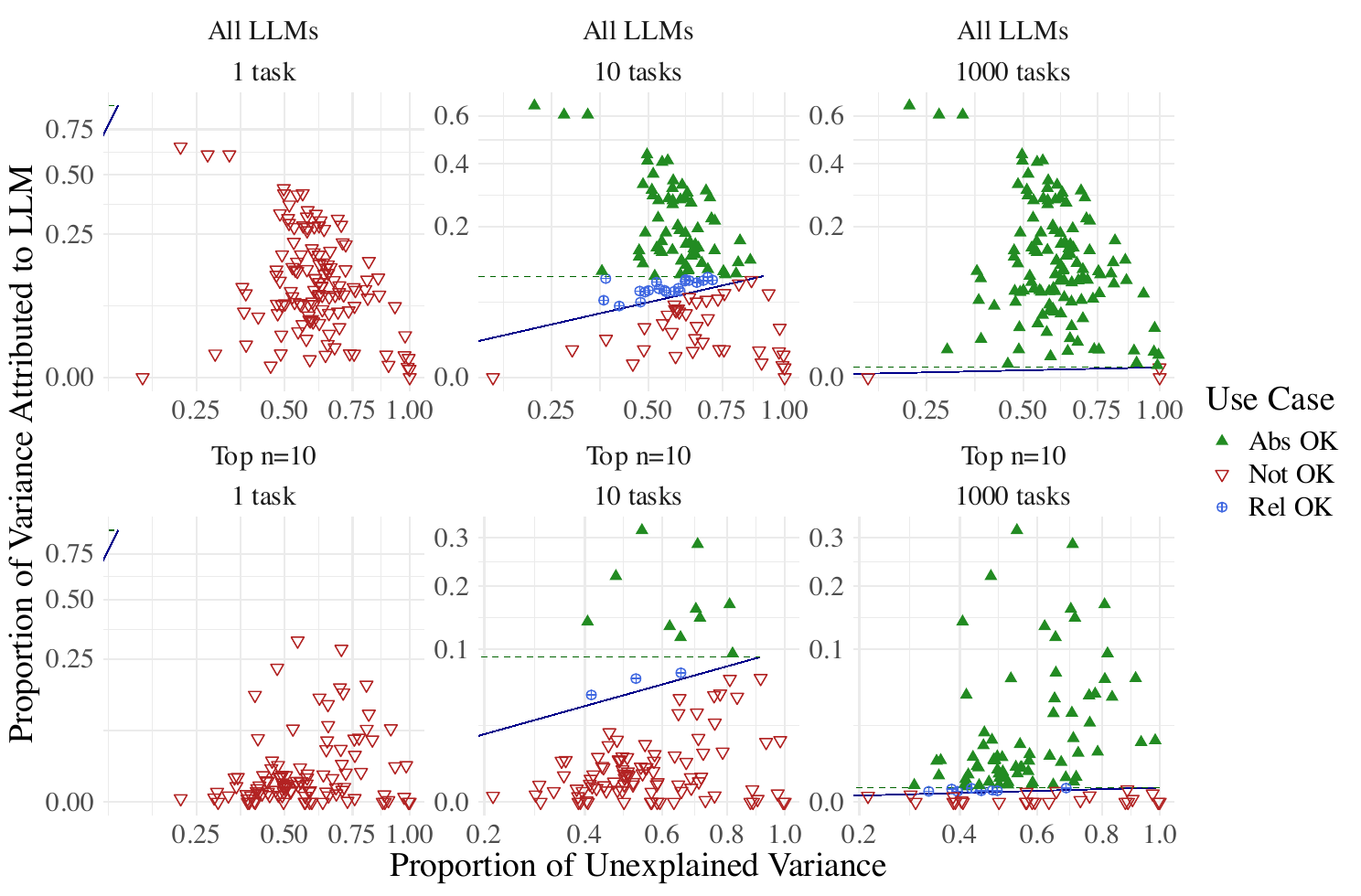}
\caption{\textbf{The strength of a benchmark-implied claim depends on how many new tasks it covers.}
Each point is a public benchmark: 127 for the full model population and 108 with sufficient models for the top-ten population. The y-axis is the proportion of total score variance attributable to models, $\sigma^2_M/V$, and the x-axis the proportion of residual variance, $\sigma^2_R/V$. Columns consider claims over 1, 10, and 1,000 new, comparable tasks. Lines show the $\mathrm{SNR}\geq100$ threshold (reliability $\geq0.99$) for relative and absolute claims. As the number of tasks increases, task-specific variation averages out and both claims become more dependable.}
\label{fig:triangle_snr100}
\end{figure*}

Figure~\ref{fig:triangle_snr100} shows that a reliable result over a large benchmark can provide much weaker evidence about performance on a small future workload. A model that reliably performs better on average across hundreds or thousands of benchmark tasks may not reliably outperform another model over only one or ten new tasks, where differences between individual tasks matter more. Claims about absolute performance are more demanding still because the difficulty of the sampled tasks can also shift the observed score. 

\paragraph{Benchmark--deployment mismatch creates an additional validity problem.}
These estimates assume that future tasks are drawn from the same universe as the benchmark. 
These estimates are conditional on the benchmark representing the target task universe. They do not bound reliability under a different deployment distribution; deployment-specific validation is required. Deployment may differ in task composition, users, environments, or prompts, creating an additional validity problem not captured by our reliability coefficients \citep{salaudeen_measurement_2025}. Our estimates could therefore be interpreted as a best-case upper bound on downstream validity: they characterize what could be expected if the benchmark adequately represented the deployment task universe, which is often not the case in practice \citep{hardy2025more}.

%% file: sections/8impactstatement.tex
\section{Diagnosing and Improving Reliability}
\label{sec:improving-reliability}

When an evaluation is not sufficiently reliable, the next question is what to change. The answer depends on why reliability is low and what conclusion the evaluation is meant to support. This section shows how to identify the limiting source of uncertainty and choose an intervention accordingly. Table~\ref{tab:reliability-interventions} summarizes common diagnostic patterns and possible responses.

\paragraph{Specify the claim and target population.}
Reliability is meaningful only relative to a specified claim, model population, task universe, workload size, and evaluation conditions. The benchmark must also support the intended claim in the first place: high reliability cannot compensate for poor validity \citep{salaudeen_measurement_2025}. Relative and absolute claims require different coefficients, and prompts, judges, tools, environments, or other conditions should be included in the generalization target when they are expected to vary in use.

\paragraph{Diagnose weak signal before adding more evaluation.}
Low reliability may reflect insufficient model signal rather than too little data. If the relevant models have similar expected performance, adding more of the same measurements may be inefficient. Weak signal can reflect genuinely similar models, benchmark saturation, or missing dimensions along which models differ; if models are genuinely similar, the appropriate conclusion may simply be that the evaluation does not support a meaningful ordering and that multiple models are defensible choices in production. Reliability should therefore be estimated for the model population actually being compared. Strong separation across a broad population does not imply reliable comparisons among frontier systems or between a particular pair of nearly tied models. Adding arbitrary difficulty merely to increase score dispersion can improve reliability while reducing validity.

\begin{figure*}
\centering
\includegraphics[width=1\linewidth]{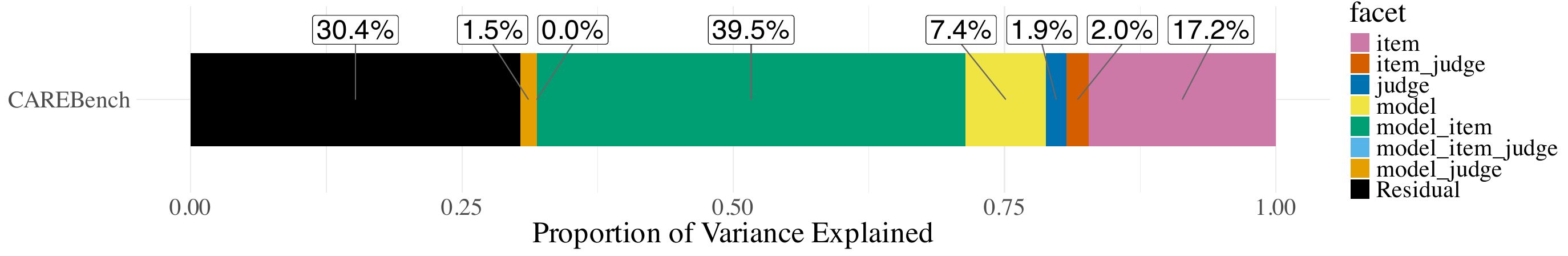}
\caption{\textbf{Different sources of variation require different evaluation interventions.} The proportion of variation explained in CAREBench (see \S~\ref{app:carebench}) \citep{krishna-kumar_carebench_2026} for each facet in a $M\times I\times J$ (model, item, and judge fully crossed with repeated runs).  Richer repeated-measurement designs separate model--task or model--task--judge interaction from execution stochasticity, judge variation, and evaluation configuration. Decision studies combine these components with the evaluation design and marginal costs to estimate the benefit of additional tasks, judges, or runs. %Larger variance components indicate which additional measurements would reduce the noise most efficiently.
}
\label{fig:variance_diagnostic}
\end{figure*}

\paragraph{Match the intervention to the dominant source of error.}
When sufficient model signal exists, the variance decomposition indicates where additional evaluation effort is most useful. Large model--item variation favors more independent, representative tasks; run-to-run variation favors repeated evaluations; prompt effects favor fixing a justified protocol or sampling representative prompts; and judge variation may call for clearer rubrics, audits, or additional raters. Richer designs can separate these components when repeated measurements are available along the relevant facets, as illustrated by the CAREBench decomposition in Figure~\ref{fig:variance_diagnostic}; otherwise, some sources remain confounded in the residual variance $\sigma_R^2$. Evaluation effort should therefore target the facet limiting reliability rather than defaulting to more items. Reliability-aware item selection can also reduce cost, but selected subsets should be checked to preserve task coverage \citep{salaudeen_measurement_2025}.

\paragraph{Re-estimate after intervention.}
Changes to the task set, model population, or other evaluation conditions can alter the variance structure, so reliability should be re-estimated rather than assumed to transfer. Decision-study projections can be checked against held-out evaluation forms or dependency-preserving resampling; slower-than-predicted gains may indicate task dependence or unmodeled error. Uncertainty in variance components and projected evaluation budgets should also be reported, particularly when there are few independent models or other facet levels.

\begin{table*}[]
\centering
\caption{\textbf{Reliability diagnostics and interventions.}
First establish that the benchmark supports the intended claim and model
population; then diagnose the limiting source of uncertainty; then change the dimension of the evaluation that reduces that component.
$G$ and $\Phi$ denote relative and absolute reliability, respectively.
Recommended interventions are conditional on critical assumptions.}
\label{tab:reliability-interventions}
\begingroup
\scriptsize
\setlength{\tabcolsep}{3pt}
\renewcommand{\arraystretch}{1.10}
% Shrink only if necessary; reserve space for the caption.
\begin{adjustbox}{max totalsize={\textwidth}{0.9\textheight},center}
\begin{tabularx}{\textwidth}{
    >{\raggedright\arraybackslash\hsize=0.83\hsize}X
    >{\raggedright\arraybackslash\hsize=0.96\hsize}X
    >{\raggedright\arraybackslash\hsize=1.16\hsize}X
    >{\raggedright\arraybackslash\hsize=1.05\hsize}X
}
\toprule
\textbf{Diagnostic pattern} &
\textbf{Interpretation} &
\textbf{Practical remediation} &
\textbf{Critical assumptions} \\
\midrule

\multicolumn{4}{@{}l}{\textit{\textbf{Validity gate: establish benchmark--claim alignment and the construct represented by the task set \citep{salaudeen_measurement_2025}}}} \\
\addlinespace[2pt]

\textbf{Unspecified claim, population, or task universe} &
Reliability has no unambiguous target; signal and error depend on what must generalize. &
Specify the decision, model cohort, task distribution, variable conditions,
workload size, and meaningful difference. &
Fixed conditions define conditional claims; variable deployment conditions
must enter the generalization target. \\
\addlinespace[3pt]

\textbf{Low reliability at large sample sizes} &
Weak separation, saturation, construct mismatch, or an excessively fine-grained claim. &
Inspect score distributions and coverage; revise tasks or the claim.
Report equivalence only with supporting evidence. &
Low signal may reflect genuinely similar models. Increasing score dispersion
does not necessarily improve validity. \\
\addlinespace[3pt]

\textbf{High reliability, weak deployment relevance} &
The benchmark consistently measures an incomplete or inappropriate target. &
Validate on representative operational outcomes; audit coverage, scoring,
contamination, and consequential failures. &
Reliability does not establish validity; stable rankings need not identify
operationally meaningful improvements. \\
\midrule

\multicolumn{4}{@{}l}{\textit{\textbf{Population and conclusion: match the statistic to the decision}}} \\
\addlinespace[2pt]

\textbf{High reliability overall, low within the shortlist} &
Broad model differences conceal uncertainty among similar candidates. &
Re-estimate components for the decision-relevant cohort; report both
population-wide and cohort-specific results. &
Selecting the cohort using the same noisy scores introduces selection
uncertainty; independent screening is preferable. \\
\addlinespace[3pt]

\textbf{Performance ceiling below max possible, unusual item patterns} &
Bad items or scoring reduce reliability and performance. &
Identify and remove noisy or ambiguous items~\citep{hardy_efficient_2026,truong2025fantastic} &
Bad item detection relies on the assumptions of the tools used, e.g, monotonicity of capability. \\
\addlinespace[3pt]

\textbf{High $G$, low $\Phi$} &
Ordering is stable, but task difficulty shifts absolute performance. &
Use relative evidence for selection; quantify representative-task uncertainty
for threshold or absolute-score claims. &
Common difficulty effects cancel only in appropriately paired comparisons
under comparable conditions. \\
\addlinespace[3pt]

\textbf{High overall reliability, nearly tied leaders} &
A population-level coefficient does not resolve a particular pair. &
Analyze paired differences with uncertainty intervals and a practical margin;
report ties or insufficient evidence where appropriate. &
Preserve dependencies in inference. Nonsignificance alone does not
demonstrate equivalence. \\
\addlinespace[3pt]

\textbf{Stable average winner, frequent short-workload losses} &
Model-by-task variation remains substantial over small future workloads. &
Report predictive uncertainty at realistic workload sizes; consider
domain-specific selection or routing. &
Future tasks must match the target universe. More evaluation reduces
estimation error, not intrinsic future-task variation. \\
\midrule

\multicolumn{4}{@{}l}{\textit{\textbf{Evaluation facets: intervene on the dominant error source (Appendix \ref{app:multifacet-reliability})}}} \\
\addlinespace[2pt]

\textbf{Large model-by-item variation} &
Models have heterogeneous strengths; sampled tasks strongly affect comparisons. &
Add independent representative tasks, stratify by deployment relevance,
and report domain profiles. \S \ref{app:more_evals} &
Specialization is error for an aggregate ranking but potentially useful
signal for routing. \\
\addlinespace[3pt]

\textbf{Large prompt effects or model-by-prompt interactions} &
Performance or ordering depends on prompt choice. &
Fix a justified production protocol or evaluate representative prompts;
select prompts on separate data. &
Fixed-prompt and variable-prompt evaluations answer different questions. \\
\addlinespace[3pt]

\textbf{Large run or seed variation} &
Stochastic execution obscures comparative performance. &
Repeat runs on representative tasks; compare the cost-adjusted gains from
more runs versus more items. &
Repetition does not replace task diversity. Match production sampling settings. \\
\addlinespace[3pt]

\textbf{Large judge effects or model-by-judge interactions} &
Scoring inconsistency or judge preferences affect conclusions. &
Clarify rubrics, blind identities, audit against experts, and add independent
raters where useful. &
Averaging does not remove shared bias; similar automated judges may have
correlated errors. \\
\addlinespace[3pt]

\textbf{Large tool, environment, or time effects} &
External conditions materially affect measured performance. &
Version and log conditions; block comparisons by time; separately report
operational failures. &
Control conditions only if deployment does likewise; otherwise include their
variability in the target. \\
\midrule

\multicolumn{4}{@{}l}{\textit{\textbf{Model checks: verify that reliability projections remain credible}}} \\
\addlinespace[2pt]

\textbf{More items help less than predicted} &
Dependence or an unchanged error component invalidates simple
inverse-sample-size extrapolation. &
Model clusters; resample independent units; add new sources or reduce the
nonshrinking error component. &
Nominal item count is not effective sample size; projections require a
design-appropriate variance model. \\
\addlinespace[3pt]

\textbf{Ranking stability disagrees with SNR predictions} &
The assumed mapping from variance ratios to rank stability may fail.\S
\ref{app:snr-tau-diagnostics} &
Inspect dependence, ties, population mixtures, and heterogeneous error;
validate stability on held-out forms. &
A variance ratio does not uniquely determine rank agreement; discrepancies
do not identify a unique cause. \\
\addlinespace[3pt]

\textbf{Reliability changes across task mixtures or time} &
Signal and error depend on the model population and evaluation distribution. &
Re-estimate components after shifts; stress-test plausible mixtures and
report distribution-conditional conclusions. &
Reweighting requires task coverage; extreme weights reduce effective
information and cannot recover missing domains. \\
\addlinespace[3pt]

\textbf{Unstable components or sample-size projections} &
Too few independent facet levels or weak identification undermine precision. &
Report uncertainty and sensitivity; collect data along the underidentified
dimension; avoid precise unsupported budgets. &
Many observations cannot compensate for too few independent models,
clusters, runs, or raters. \\
\bottomrule
\end{tabularx}
\end{adjustbox}
\endgroup
\end{table*}

%% file: checklist.tex
\clearpage

\section*{NeurIPS Paper Checklist}

\begin{enumerate}

\item {\bf Claims}
    \item[] Question: Do the main claims made in the abstract and introduction accurately reflect the paper's contributions and scope?
    \item[] Answer: \answerYes{} % Replace by \answerYes{}, \answerNo{}, or \answerNA{}.
    \item[] Justification: The abstract and introduction accurately reflect the paper's three main contributions, which are delivered in the body.

\item {\bf Limitations}
    \item[] Question: Does the paper discuss the limitations of the work performed by the authors?
    \item[] Answer: \answerYes{} % Replace by \answerYes{}, \answerNo{}, or \answerNA{}.
    \item[] Justification: We report limitations in \Cref{app:limitations}.

\item {\bf Theory assumptions and proofs}
    \item[] Question: For each theoretical result, does the paper provide the full set of assumptions and a complete (and correct) proof?
    \item[] Answer: \answerYes{} % Replace by \answerYes{}, \answerNo{}, or \answerNA{}.
    \item[] Justification: The paper's theoretical results are stated with explicit assumptions and accompanied by proofs in the appendices.

    \item {\bf Experimental result reproducibility}
    \item[] Question: Does the paper fully disclose all the information needed to reproduce the main experimental results of the paper to the extent that it affects the main claims and/or conclusions of the paper (regardless of whether the code and data are provided or not)?
    \item[] Answer: \answerYes{} % Replace by \answerYes{}, \answerNo{}, or \answerNA{}.
    \item[] Justification: The paper provides all details needed to reproduce the experimental results in the main body and the appendices. 

\item {\bf Open access to data and code}
    \item[] Question: Does the paper provide open access to the data and code, with sufficient instructions to faithfully reproduce the main experimental results, as described in supplemental material?
    \item[] Answer: \answerYes{}% Replace by \answerYes{}, \answerNo{}, or \answerNA{}.
    \item[] Justification: All code, data, and details to reproduce the results shown in the main paper and the accompanying appendices are freely available online.

\item {\bf Experimental setting/details}
    \item[] Question: Does the paper specify all the training and test details (e.g., data splits, hyperparameters, how they were chosen, type of optimizer) necessary to understand the results?
    \item[] Answer: \answerYes{} % Replace by \answerYes{}, \answerNo{}, or \answerNA{}.
    \item[] Justification: The code and data online extend the paper specifications of the experimental settings needed to understand the results. %The paper does not train new models

\item {\bf Experiment statistical significance}
    \item[] Question: Does the paper report error bars suitably and correctly defined or other appropriate information about the statistical significance of the experiments?
    \item[] Answer: \answerYes{} % Replace by \answerYes{}, \answerNo{}, or \answerNA{}.
    \item[] Justification: The main item-selection and rank-stability results in Figures 1, 3, 4, 7, and 10 display shaded uncertainty bands around point estimates.

\item {\bf Experiments compute resources}
    \item[] Question: For each experiment, does the paper provide sufficient information on the computer resources (type of compute workers, memory, time of execution) needed to reproduce the experiments?
    \item[] Answer: \answerYes{} % Replace by \answerYes{}, \answerNo{}, or \answerNA{}.
    \item[] Justification: All experiments were run on a single CPU worker (Apple M1 Max, 64 GB RAM) with the most intensive single estimation taking approximately 4 hours. Additional details for new metrics are in the accompanying appendix. Bootstrapping of item sets were allowed to run for 6 hours and cumulative item-wise variance decompositions took 8 hours. Preliminary and exploratory runs not reported in the paper added a comparable amount of additional compute on the same single-CPU setup, and no GPU resources were required.
    
\item {\bf Code of ethics}
    \item[] Question: Does the research conducted in the paper conform, in every respect, with the NeurIPS Code of Ethics \url{https://neurips.cc/public/EthicsGuidelines}?
    \item[] Answer: \answerYes{} % Replace by \answerYes{}, \answerNo{}, or \answerNA{}.
    \item[] Justification: The research conforms with the NeurIPS Code of Ethics. The work is methodological and analyzes existing, publicly available model-item response data from the Open LLM Leaderboard and HELM; it does not involve human subjects, personally identifiable information, or the training of new models. Potential societal impacts, including the risk that reliability metrics may be misused as proxies for validity, are discussed in Appendix B.

\item {\bf Broader impacts}
    \item[] Question: Does the paper discuss both potential positive societal impacts and negative societal impacts of the work performed?
    \item[] Answer: \answerYes{} % Replace by \answerYes{}, \answerNo{}, or \answerNA{}.
    \item[] Justification: The paper includes an Impact Statement that discusses both positive and negative societal impacts in Appendix B.
    
\item {\bf Safeguards}
    \item[] Question: Does the paper describe safeguards that have been put in place for responsible release of data or models that have a high risk for misuse (e.g., pre-trained language models, image generators, or scraped datasets)?
    \item[] Answer: \answerNA{} % Replace by \answerYes{}, \answerNo{}, or \answerNA{}.
    \item[] Justification: The paper does not release pre-trained models, generative systems, or scraped datasets. The work is methodological and analyzes existing, publicly available model-item response matrices from the Open LLM Leaderboard and HELM, which pose no high risk for misuse.

\item {\bf Licenses for existing assets}
    \item[] Question: Are the creators or original owners of assets (e.g., code, data, models), used in the paper, properly credited and are the license and terms of use explicitly mentioned and properly respected?
    \item[] Answer: \answerYes{} % Replace by \answerYes{}, \answerNo{}, or \answerNA{}.
    \item[] Justification: All benchmark datasets used in the paper are credited to their original creators with citations. Model–item response data are drawn from the Hugging Face Open LLM Leaderboard and the HELM leaderboard, both of which release evaluation results publicly under terms permitting research use. The paper uses these assets for secondary analysis consistent with their intended research purpose and does not redistribute the underlying datasets.

\item {\bf New assets}
    \item[] Question: Are new assets introduced in the paper well documented and is the documentation provided alongside the assets?
    \item[] Answer: \answerNA{} % Replace by \answerYes{}, \answerNo{}, or \answerNA{}.
    \item[] Justification: No assets are being released.

\item {\bf Crowdsourcing and research with human subjects}
    \item[] Question: For crowdsourcing experiments and research with human subjects, does the paper include the full text of instructions given to participants and screenshots, if applicable, as well as details about compensation (if any)? 
    \item[] Answer: \answerNA{} % Replace by \answerYes{}, \answerNo{}, or \answerNA{}.
    \item[] Justification: The paper does not involve crowdsourcing or research with human subjects. All analyses operate on existing, publicly available model–item response matrices from the Open LLM Leaderboard and HELM.

\item {\bf Institutional review board (IRB) approvals or equivalent for research with human subjects}
    \item[] Question: Does the paper describe potential risks incurred by study participants, whether such risks were disclosed to the subjects, and whether Institutional Review Board (IRB) approvals (or an equivalent approval/review based on the requirements of your country or institution) were obtained?
    \item[] Answer: \answerNA{} % Replace by \answerYes{}, \answerNo{}, or \answerNA{}.
    \item[] Justification: The paper does not involve research with human subjects. All analyses operate on existing, publicly available model–item response matrices from the Open LLM Leaderboard and HELM.

\item {\bf Declaration of LLM usage}
    \item[] Question: Does the paper describe the usage of LLMs if it is an important, original, or non-standard component of the core methods in this research? Note that if the LLM is used only for writing, editing, or formatting purposes and does \emph{not} impact the core methodology, scientific rigor, or originality of the research, declaration is not required.
    %this research? 
    \item[] Answer: \answerYes{} % Replace by \answerYes{}, \answerNo{}, or \answerNA{}.
    \item[] Justification: LLMs are the subject of analysis in this paper (model–item response matrices from LLM benchmark evaluations are the empirical data), but they are not used as a methodological component. All of the code that was run for the paper was human-written, and refactored for readability and reproducibility using Claude Code. Several appendices used AI for writing, editing, and figure design.

\end{enumerate}

%% file: apx/limitations.tex
\section{Limitations \& Future Work}\label{app:limitations}

Our analysis relies on a crossed random-effects variance decomposition and corresponding SNR interpretation of reliability . While this framework is well-motivated and empirically supported in our setting, it assumes exchangeability of items within facets and focuses on relative (ranking) decisions. Extensions to richer multi-facet designs for more granular variance decomposition (e.g., variance induced by prompt formats, graders, domains) and to absolute decision reliability warrant further study. Second, the SNR–Kendall $\tau$ mapping (App.~\ref{app:reliability_rank_connection}) relies on a Gaussian copula approximation for aggregated scores. Although aggregation over many items supports this assumption, deviations from normality, heteroskedasticity, or structured model subpopulations may affect the tightness of the theoretical link. Third, $\lambda^\bigstar_6$ is designed for high-dimensional ($M \ll I$) regimes and preserves inter-item dependence, but it remains a proxy estimator. Its performance depends on sufficient connectivity in the activated design and on the presence of shared model signal. In regimes where between-model variance is intrinsically small, no selection procedure can recover discriminability. We further do not claim that $\lambda^\bigstar_6$ is the globally optimal item-level reliability metric in all cases, see additional discussion and analysis in App.~\ref{app:lambda_star}. We leave finding the optimal item-level reliability across different settings for future work. Finally, our empirical study covers a diverse but finite set of benchmarks and model cohorts. Reliability estimates are population-dependent; different model mixtures or future capability regimes may yield different variance structures. Systematic longitudinal evaluation across successive model generations would strengthen conclusions about reliability under sustained distribution shift. These limitations suggest that reliability diagnostics should be interpreted as population- and design-specific, and motivate further work on adaptive, multi-facet, and validity-aware extensions of benchmark measurement.

This research represents a step towards treating AI benchmarks not as static collections of problems, but as dynamic measurement instruments subject to scientific scrutiny and continuous improvement. By importing and adapting rigorous methods from measurement theory, we can move beyond leaderboards based on simple accuracy scores and toward a more nuanced, reliable, and valid science of AI capacity measurement. Broadly, this approach opens several avenues for future work. First, item-level metrics could be integrated into dynamic evaluation frameworks, such as adaptive testing for AI models, where items are selected in real-time to maximize measurement precision for a given model. Finally, these methods provide a quantitative foundation for policymakers and stakeholders to assess the quality of benchmarks used for high-stakes evaluations, ensuring that claims about AI capabilities are supported by robust and reliable evidence.

\section{Impact \& Resource Use}\label{app:impact}

\textbf{Impact.} Potential positive impacts of our work include more transparent reporting of uncertainty, improved benchmarking efficiency under resource constraints, and reduced risk of over-interpreting unstable rankings in high-stakes settings such as procurement, safety assessment, or policy decisions. Treating benchmarks as measurement instruments may also encourage more systematic maintenance and lifecycle management as model capabilities evolve. Potential risks include misuse of reliability metrics as proxies for validity: a highly reliable benchmark may still measure a narrow or misaligned construct. Our framework addresses stability, not normative questions about what should be measured. We therefore emphasize that reliability diagnostics should complement, not replace, substantive evaluation of benchmark content and societal implications.

\textbf{Resources Used.} All experiments were run on a single CPU worker (Apple M1 Max, 64 GB RAM) with the most intensive single estimation taking approximately 4 hours. Preliminary and exploratory runs not reported in the paper added a comparable amount of additional compute on the same single-CPU setup, and no GPU resources were required.

%% file: apx/equations/correlation_attenuation_notes.tex
\section{Theoretical Link Between Reliability Measurement and Rank Order}\label{app:reliability_rank_connection}
\subsection{Connecting G-theory SNR to Kendall's \texorpdfstring{$\tau$}{tau}}\label{sec:snr_tau_connection}

Benchmark practitioners typically validate stability by comparing induced rankings between two evaluations (e.g., two test sets, or a subset and the full benchmark). This produces a rank concordance statistic such as Kendall's $\tau$. The key theoretical question is: \emph{how should we interpret an observed rank concordance in terms of the underlying signal and noise of the benchmark?}

We connect variance-component SNR to expected rank concordance in three steps:
(i) express the correlation between two evaluations of the same models as a function of their reliabilities, which depends on the comparison design (Table~\ref{tab:tau_mapping});
(ii) relate Pearson correlation to population Kendall's $\tau$ for bivariate-normal or elliptical scores, a classical result \citep{kruskal_ordinal_1958}; % lindskog_kendalls_2003
(iii) combine the two.

\paragraph{Notation.} Throughout, $\tau$ denotes population Kendall's
$\tau$ (defined below) and
\[
R^2_\tau \;:=\; \sin^2\!\Big(\frac{\pi}{2}\tau\Big),
\]
which equals $\rho^2$ under the conditions of
Theorem~\ref{thm:snr_tau2}. All figures that plot ``$R^2_\tau$'' use
this transform; it should not be confused with $\tau^2$.

\subsubsection{Setup: two evaluations of the same models}
Consider two evaluations of the same measurement design for each model $m$:
\begin{align}
\bar Y^{(1)}_m &= \mu + U_m + \varepsilon^{(1)}_m,
&
\bar Y^{(2)}_m &= \mu + U_m + \varepsilon^{(2)}_m,
\end{align}
where $\varepsilon^{(1)}_m,\varepsilon^{(2)}_m$ are independent (across replications and independent of $U_m$) with
\[
\mathrm{Var}(\varepsilon^{(k)}_m)=\sigma^2_\varepsilon=\sigma_R^2/n
\]
for two forms of $n$ items each. This representation is the relative-decision reduction of~\eqref{eq:gt_model} and generalizes to multi-facet designs by letting $\sigma^2_\varepsilon$ denote the appropriate \emph{relative error variance}. Other comparison designs, including the nested subset-versus-full-benchmark comparison used in our item-selection figures, are covered by Table~\ref{tab:tau_mapping}.

\begin{lemma}[Replication correlation as an SNR transform]\label{lem:corr_snr}
For two independent, equally reliable forms as above,
\begin{equation}\label{eq:rho_snr}
\rho := \mathrm{Corr}\!\big(\bar Y^{(1)}_m,\bar Y^{(2)}_m\big)
= \frac{\sigma^2_M}{\sigma^2_M+\sigma^2_\varepsilon}
= G(n)
= \frac{\mathrm{SNR}_{\mathrm{rel}}(n)}{1+\mathrm{SNR}_{\mathrm{rel}}(n)}.
\end{equation}
\end{lemma}

\begin{proof}
Using independence and $\mathrm{Var}(\bar Y^{(k)}_m)=\sigma^2_M+\sigma^2_\varepsilon$,
\[
\mathrm{Cov}(\bar Y^{(1)}_m,\bar Y^{(2)}_m)
=
% Correct the stray model index in the covariance proof.
\mathrm{Cov}(U_m+\varepsilon^{(1)}_m,\;U_m+\varepsilon^{(2)}_m)
=\mathrm{Var}(U_m)=\sigma^2_M.
\]
Divide by the product of standard deviations to obtain
$\rho = \sigma^2_M/(\sigma^2_M+\sigma^2_\varepsilon)$.
Substitute $\mathrm{SNR}_{\mathrm{rel}}(n)=\sigma^2_M/\sigma^2_\varepsilon$ to get~\eqref{eq:rho_snr}.
\end{proof}

% Mapping for each comparison design.
\paragraph{Comparison designs.}
The same argument gives the score correlation for other designs. Under
the common additive, homoscedastic, independent-item model, write
$G(n)=\sigma_M^2/(\sigma_M^2+\sigma_R^2/n)$, so that the variance of an
$n$-item mean across models is $\sigma_M^2/G(n)$. Table~\ref{tab:tau_mapping}
lists the correlations and the implied $R^2_\tau=\rho^2$ when the
conditions of Theorem~\ref{thm:snr_tau2} hold. For the nested design,
the full-benchmark mean shares the subset's responses, so
$\mathrm{Cov}=\sigma_M^2+\sigma_R^2/N=\sigma_M^2/G(N)$ and
$\rho=\sqrt{G(n)/G(N)}$.

\begin{table}[h]
\centering
\caption{Score correlation $\rho$ and $R^2_\tau=\sin^2(\pi\tau/2)$ implied by
G-theory reliabilities for different comparison designs, under the additive,
homoscedastic, independent-item model and bivariate-normal scores
(Theorem~\ref{thm:snr_tau2}).}
\label{tab:tau_mapping}
\small
\begin{tabular}{@{}lll@{}}
\toprule
Comparison & $\rho$ & $R^2_\tau=\rho^2$ \\
\midrule
Two independent forms, $n$ items each & $G(n)$ & $G(n)^2$ \\
An $n$-item form vs.\ the noise-free universe score & $\sqrt{G(n)}$ & $G(n)$ \\
Independent forms of $n$ and $N$ items & $\sqrt{G(n)G(N)}$ & $G(n)G(N)$ \\
Nested $n$-of-$N$ subset vs.\ the full $N$-item benchmark & $\sqrt{G(n)/G(N)}$ & $G(n)/G(N)$ \\
\bottomrule
\end{tabular}
\end{table}

The diagonal $R^2_\tau=G(n)$ drawn in our empirical figures is the
noise-free-reference row. For random subsets of a fixed benchmark,
the nested row applies and lies slightly above the diagonal when
$G(N)<1$. For subsets chosen by an item-selection criterion, the
selected items no longer form a random sample of the benchmark's item
universe, so they can change the measured target and the variance
structure; none of the rows then applies exactly, and agreement with
the full benchmark is reported descriptively.

\subsubsection{From Pearson correlation to Kendall's \texorpdfstring{$\tau$}{tau}}\label{app:gauss}
% Specify population vs sample tau, the tie convention, and the distributional assumption.
Let $(\bar Y^{(1)},\bar Y^{(2)})$ and $(\bar Y'^{(1)},\bar Y'^{(2)})$ be
independent draws for two models from the model population. Population
Kendall's $\tau$ is
\[
\tau=\Pr\{(\bar Y^{(1)}-\bar Y'^{(1)})(\bar Y^{(2)}-\bar Y'^{(2)})>0\}
-\Pr\{(\bar Y^{(1)}-\bar Y'^{(1)})(\bar Y^{(2)}-\bar Y'^{(2)})<0\}.
\]
For continuous distributions ties have probability zero, and the sample
$\tau_a$ computed over the $M$ evaluated models is an unbiased
U-statistic estimator of $\tau$ when models are sampled independently.
With discrete or tied scores, $\tau_b$ or $\tau_a$ no longer match this
population quantity exactly. If $(\bar Y^{(1)},\bar Y^{(2)})$ is
jointly bivariate normal with Pearson correlation $\rho$, then
\citep{kruskal_ordinal_1958}
\begin{equation}\label{eq:greiner}
\tau = \frac{2}{\pi}\arcsin(\rho),
\qquad\text{equivalently}\qquad
\rho = \sin\!\Big(\frac{\pi}{2}\tau\Big).
\end{equation}
The same identity holds for any continuous elliptical distribution with
finite second moments, with $\rho$ the ordinary Pearson correlation
\citep{lindskog_kendalls_2003}. Under a general Gaussian copula,
however, \eqref{eq:greiner} holds for the \emph{latent} Gaussian
correlation, which need not equal the Pearson correlation of the
observed scores \citep{han_statistical_2017}; substituting the
variance-ratio correlations of Table~\ref{tab:tau_mapping} then
requires that the two coincide.

Averaging many items can make conditional measurement errors
approximately normal, but it does not make the distribution of true
scores $U_m$ across models normal. We therefore treat
\eqref{eq:greiner} as an approximation whose adequacy must be checked
across the models being compared, particularly for small cohorts such
as the top ten models, skewed or ceiling-compressed scores, or tied
scores.

\subsubsection{Main result: an explicit \texorpdfstring{$\mathrm{SNR}\leftrightarrow R^2_\tau$}{SNR<->R2tau} mapping}
Combining Lemma~\ref{lem:corr_snr} with~\eqref{eq:greiner} gives an
explicit mapping from G-theory components to expected rank concordance
for two independent, equally reliable forms.

% REVIEW R08: State the theorem for jointly bivariate-normal (or elliptical) observed scores.
\begin{theorem}[G-theory SNR and population Kendall concordance]\label{thm:snr_tau2}
Assume the two-replication model above and that
$(\bar Y^{(1)}_m,\bar Y^{(2)}_m)$ is jointly bivariate normal across
models (equivalently, $U_m$ and the errors are jointly normal), or more
generally continuous elliptical with finite second moments, with
correlation $\rho$ as in Lemma~\ref{lem:corr_snr}. Then population
Kendall's $\tau$ satisfies
\begin{equation}\label{eq:snr_to_tau}
\tau
= \frac{2}{\pi}\arcsin\!\Big(\frac{\mathrm{SNR}_{\mathrm{rel}}(n)}{1+\mathrm{SNR}_{\mathrm{rel}}(n)}\Big),
\end{equation}
and therefore
\begin{equation}\label{eq:snr_to_tau2}
R^2_\tau
= G(n)^2
= \Big(\frac{\mathrm{SNR}_{\mathrm{rel}}(n)}{1+\mathrm{SNR}_{\mathrm{rel}}(n)}\Big)^2.
\end{equation}
Moreover, the inverse mapping is
\begin{equation}\label{eq:tau_to_snr}
\mathrm{SNR}_{\mathrm{rel}}(n)
=
\frac{\sin\!\big(\frac{\pi}{2}\tau\big)}{1-\sin\!\big(\frac{\pi}{2}\tau\big)}.
\end{equation}
For the other designs, replace $G(n)$ by the corresponding $\rho$ in
Table~\ref{tab:tau_mapping}.
\end{theorem}

\begin{proof}
By Lemma~\ref{lem:corr_snr}, $\rho = \mathrm{SNR}_{\mathrm{rel}}(n)/(1+\mathrm{SNR}_{\mathrm{rel}}(n))$. Substitute into~\eqref{eq:greiner} to obtain~\eqref{eq:snr_to_tau}; $R^2_\tau=\sin^2(\pi\tau/2)=\rho^2$ gives~\eqref{eq:snr_to_tau2}. For the inverse, rearrange $\rho=\sin(\frac{\pi}{2}\tau)$ and then solve $\rho=\mathrm{SNR}_{\mathrm{rel}}(n)/(1+\mathrm{SNR}_{\mathrm{rel}}(n))$ for $\mathrm{SNR}_{\mathrm{rel}}(n)$, giving~\eqref{eq:tau_to_snr}.
\end{proof}

\paragraph{Three quantities that differ.}
The theorem concerns the population $\tau$, which is the expectation
of the sample $\tau_a$. It is not a statement about
$\mathbb{E}[\tau_a^2]$, which exceeds $\tau^2$ by
$\mathrm{Var}(\tau_a)$, nor about transforming an average of sample
$\tau$ values, since $\sin^2(\pi\bar\tau/2)$ and the average of
$\sin^2(\pi\tau_a/2)$ differ by terms of order $\mathrm{Var}(\tau_a)$.
In our figures, $R^2_\tau$ is computed from each random order's sample
$\tau$ (negative values set to zero) and then averaged over orders. With
few models $\mathrm{Var}(\tau_a)$ is not negligible, so these
differences can matter.

\paragraph{Interpretation.}
Theorem~\ref{thm:snr_tau2} provides a concrete, checkable implication:
\emph{if the benchmark's variance components imply an SNR, and the
distributional conditions hold, then the population rank concordance
for a given comparison design is determined.}
This justifies plotting empirical $R^2_\tau$ against the
design-appropriate reliability transform: deviations are diagnostic of
distribution shift, heteroskedasticity, non-exchangeable items, or
latent subgroup structure among models.

\subsection{Why Comparing These Relationships is Practically Useful and Statistically Sound}\label{sec:motivation_diagnostics}
The SNR--concordance mapping above enables a reliability workflow that is both interpretable to ML audiences and faithful to measurement theory.

\subsubsection{Reliability as a \texorpdfstring{$1/n$}{1/n} law (and when it breaks)}
%Use the evaluation-size notation of the main text.
From~\eqref{eq:snr_def}, $\mathrm{SNR}_{\mathrm{rel}}(n) = n\sigma^2_M/\sigma_R^2$ predicts an approximately linear improvement in SNR with more items. Through Theorem~\ref{thm:snr_tau2} and the design-appropriate row of Table~\ref{tab:tau_mapping}, this implies an expected improvement curve for $\tau$ (and thus for ranking stability) as $n$ increases. If empirical curves saturate too early or improve too slowly, the culprit is not ``too few items'' alone; it is typically that $\sigma_R^2$ is large because of benchmark-model interactions (e.g., narrow domains, prompt brittleness, or hidden leakage), or that $\sigma^2_M$ is small because the evaluated model cohort is near-tied.

\subsubsection{Distribution shift changes variance components, not just means}
A core advantage of the variance-component view is that distribution shift affects \emph{estimability} via changes in $(\sigma^2_M,\sigma_R^2)$:
\begin{itemize}
\item If a new test distribution compresses model differences (smaller $\sigma^2_M$), then even a ``good'' benchmark becomes less rank-reliable: $\mathrm{SNR}_{\mathrm{rel}}(n)$ drops and so must $\tau$.
\item If shift introduces new item types that interact idiosyncratically with models (larger $\sigma_R^2$), $\mathrm{SNR}_{\mathrm{rel}}(n)$ drops even if mean scores remain similar.
\end{itemize}
Thus, comparing observed $R^2_\tau$ to the SNR-predicted curve operationalizes a key point for AI measurement: \emph{generalization is not only about expected performance; it is also about preserving discriminability and stability.}

\subsubsection{Why \texorpdfstring{$R^2_\tau$}{R2tau} is a natural diagnostic analogue of \texorpdfstring{$R^2$}{R2}}
% REVIEW R07: The plotted quantity is R_tau^2 = sin^2(pi tau / 2), not tau^2.
In ML practice, $R^2$ is often treated as a normalized signal measure via $\mathrm{SNR} = R^2/(1-R^2)$. Our setting differs because the target is \emph{rank} rather than metric accuracy, making Kendall's $\tau$ the canonical observable. Under the conditions of Theorem~\ref{thm:snr_tau2}, Kendall concordance is a deterministic transform of the score correlation governed by G-theory SNR, and $R^2_\tau=\sin^2(\pi\tau/2)$ recovers $\rho^2$ on an explained-variance scale (monotone in SNR, bounded in $[0,1]$). This supports the empirical use of $R^2_\tau$-versus-reliability plots as benchmark ``health'' diagnostics, provided the reference curve matches the comparison design (Table~\ref{tab:tau_mapping}).

\subsubsection{Benchmark-specific estimation in the many-item, few-model regime}
Modern AI benchmarking is frequently in the regime ``many items, few models'' (large $I$, few or moderate $M$), and often with the additional complication that the currently observed cohort may be unusually strong or unusually weak relative to the intended target population. In such regimes:
\begin{enumerate}[leftmargin=0.6cm,nosep]
\item naive plug-in variance estimates can be unstable or biased;
\item rank stability can be dominated by a small set of influential items;
\item the relevant $\sigma^2_M$ is population-dependent (who the benchmark is meant to discriminate among).
\end{enumerate}
% The selector does not estimate or recover sigma_M^2.
These considerations motivate the item-selection score $L^\star_6(i)$ of App.~\ref{sec:lambda6_star}, which is designed for $I\gg M$. It is a selection criterion, not an estimator of $\sigma^2_M$ or of reliability: it changes the classical $\lambda_6$ estimand, and selected subsets are evaluated by re-estimating the variance components in the measured population. The theoretical role of Theorem~\ref{thm:snr_tau2} remains: once variance components yield an SNR estimate, they imply an expected rank-stability level for a given comparison design, and discrepancies between predicted and observed stability flag model misspecification or distribution shift.

\paragraph{Takeaway.}
Variance decomposition supplies the causal accounting of uncertainty (what variability comes from model differences vs.\ benchmark interactions), while $\tau$ supplies an external, decision-aligned observable (do we preserve ordering?). The SNR$\leftrightarrow R^2_\tau$ mapping makes these two views commensurate, enabling principled diagnostics and confidence in benchmark-based claims about AI capability.

\subsection{Diagnosing deviations from the SNR--concordance mapping}
\label{app:snr-tau-diagnostics}

Theorem~\ref{thm:snr_tau2} gives a checkable prediction: given
the variance components of the crossed random-effects decomposition,
population rank concordance for a given comparison design is fixed up
to the bivariate-normal approximation (App.~\ref{app:gauss}). In
practice, empirical $R^2_\tau$ can depart from the SNR-predicted curve
(as it does to varying degrees in %Fig.~\ref{fig:shift_panel}B and
Figures~\ref{fig:r2_snr} and \ref{fig:fig2-appendix-popsABF}), and that departure is itself informative:
SNR is a second-moment (variance) statement about a particular
random-effects model, whereas rank concordance is about pairwise order
stability, which is sensitive to features---ties, heavy tails, clusters,
model--item interactions---that a variance decomposition summarizes but
does not fully characterize. We give practitioners a way to read the
\emph{direction} of a deviation as a diagnostic for which assumption is
under strain.

\paragraph{Item exchangeability.} Exchangeability is an assumption about
the estimand---that the benchmark's items are a sample from a population
of admissible items under a shared generative process---not a claim that
any two items are interchangeable in content. It is most defensible for
benchmarks built by sampling from a large, homogeneous item pool, and
least defensible for benchmarks assembled from heterogeneous sources or
hand-curated domains.

\emph{When it is violated:} prompt brittleness, hidden leakage for some
model/item pairs, format sensitivity, redundant or near-duplicate items,
adversarial pockets, or multi-skill benchmarks on which different models
specialize in different sub-domains.

\emph{Mechanism:} the SNR--$R^2_\tau$ mapping implicitly treats the residual
as exchangeable, ``well-behaved'' noise. If some items instead
systematically favor particular models (e.g., a model family excels on
one template but not another), then two different item subsets can
induce materially different relative orderings even when the aggregate
variance decomposition looks similar. This destabilizes rank
concordance more than it destabilizes the variance-component fit
itself.
% Remove the reversed conservativeness claim.
Such departures can make the SNR-based prediction overstate observed
rank agreement; they do not by themselves establish the direction of
bias in $G$.

\emph{What you would observe in the data when violated:} empirical SNR
``$>$'' rank-$\tau$ relative to the theoretical curve---i.e., the
benchmark shows substantial between-model variance (signal), but
\emph{who} wins shifts across item resamples more than the SNR alone
would predict.

\paragraph{Gaussianity of the replication distribution.} The
SNR$\leftrightarrow$Kendall's $\tau$ mapping (Eq.~\ref{eq:snr_to_tau2})
uses a bivariate-normal (or elliptical) approximation to convert a
score correlation $\rho$ into a population rank concordance. If the model
population contains hidden clusters (e.g., distinct model families with
qualitatively different capability profiles), or if scores are heavily
skewed or ceiling-compressed, the single-population bivariate-normal
assumption is violated, and observed rank concordance can lie either
above or below the naive prediction depending on how the population
departs from ellipticity.

\emph{When it is violated:} the model population is multi-modal (e.g.,
distinct model families or training regimes), exhibits strong ceiling
effects, or contains strong outliers or skew.

\emph{Mechanism:} the step from replication correlation $\rho$
(Lemma~\ref{lem:corr_snr}) to expected Kendall's $\tau$
(Theorem~\ref{thm:snr_tau2}) relies on the joint replicate-score
distribution being well approximated by a bivariate normal (or elliptical) distribution. If the true
joint distribution is far from elliptical, the same $\rho$ (equivalently,
the same SNR) can correspond to a different realized $\tau$, because
rank statistics are more sensitive to distributional shape than a
correlation coefficient is.

\emph{What you would observe in the data, and in which direction:}
\begin{itemize}[leftmargin=0.6cm,nosep]
  \item Heavy tails or outliers tend to \emph{inflate} rank agreement
  (extreme models are stable in rank even under noisy scoring) relative
  to what SNR alone predicts, so empirical rank-$\tau$ exceeds the
  SNR-predicted curve.
  \item Strong discreteness or ceiling effects create many near-ties and
  unstable ordering among the compressed mass of near-saturated models,
  so empirical rank-$\tau$ falls \emph{below} the SNR-predicted curve---
  consistent with the reliability erosion under positive distribution
  shift documented in Sec.~\ref{app:distribution_shift}.
\end{itemize}

\paragraph{Using these diagnostics in practice.} We do not treat deviations
from the SNR--$\tau$ mapping as a flaw to be corrected before trusting a
reliability estimate; we treat them as a diagnostic. A benchmark whose
empirical $R^2_\tau$ tracks the SNR-predicted curve closely is well-described by the exchangeable,
approximately-Gaussian regime the mapping assumes, and its variance
decomposition can be trusted as a summary of ranking stability. A
benchmark with a persistent, signed deviation is telling you something
specific about which assumption to relax---non-exchangeable items versus
non-Gaussian population structure---which in turn suggests whether to
address it via item redesign (App.~\ref{app:limitations}, local
dependence) or via population-conditional reporting
(Sec.~\ref{app:reliability_shift}).

%% file: apx/full_results.tex
\section{Full Results}\label{app:full_results}

% REVIEW E022: Remove unnecessary words.
This section presents results for all benchmarks used in this study. We only presented a random subset of benchmarks in the main paper due to space constraints.

% % \begin{figure}[h!]
% %     \centering
% %     \includegraphics[width=\linewidth]{figures/apx_figs/cumulative_snr_apx.pdf}
% %     \caption{Empirical Dependability SNR vs. Number of Items.}
% %     \label{fig:SNR_items_allbenchmarks}
% % \end{figure}

\begin{figure}[h!]
    \centering
    \includegraphics[width=\linewidth]{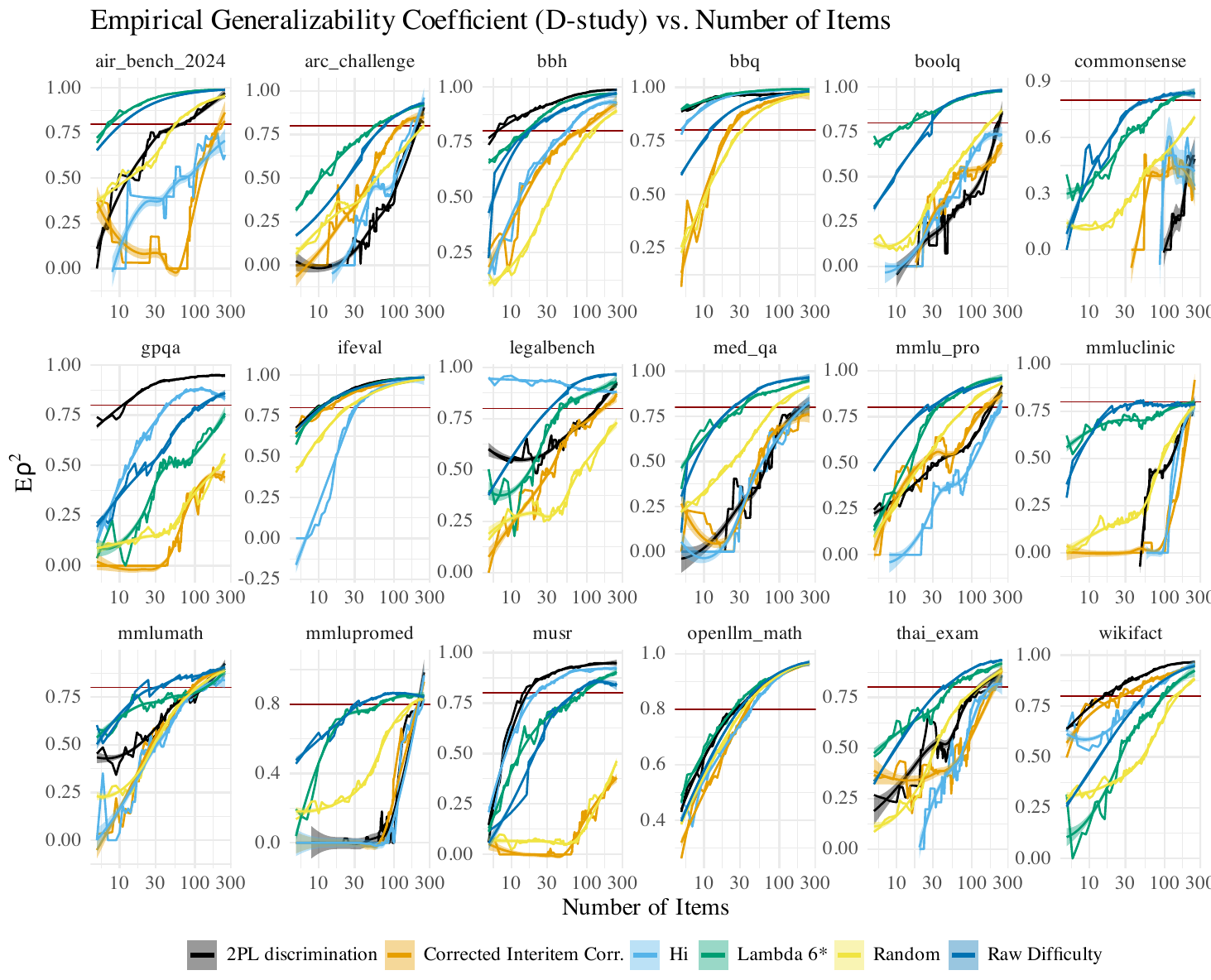}
% TODO(author, R16): confirm whether this bootstrapped figure used psych r.cor or the item--rest statistic of Eq. (item-corr).
    \caption{\textbf{Item selection under positive capability shift} Empirical Bootstrapped Generalizability Coefficient across estimation methods,  bottom 50\% $\to$ top 50\%: relative reliability $G(n)$ as items are added. Items are scored on the bottom 50\% of models, and $G(n)$ is measured on the top 50\%: every point re-estimates the variance components of the selected items in the measured models. Each criterion ($\lambda^{\star}_6$, raw difficulty, 2PL discrimination, the corrected inter-item comparator (legend: Corrected Interitem Corr.), Loevinger's $H_i$ and random order) adds items in its own order; Random is the mean of 10 random orders at each $n$. Lines are smoothed using LOESS/GAM on the $\log_{10} n$ scale, with standard-error bands. Grey reference lines: $\mathrm{SNR}=9$ (solid, .9); $\mathrm{SNR}=4$ (dotted, .8) at $G^{\ast}=\mathrm{SNR}/(1+\mathrm{SNR})$.}
    \label{fig:gcoeff_items_allbenchmarks}
\end{figure}

% \begin{figure}[h!]
%     \centering
%     \includegraphics[width=\linewidth]{figures/apx_figs/empirical_kcor_apx.pdf}
%     \caption{Empirical Rank Correlation vs. Number of Items.}
%     \label{fig:rankcorr_items_allbenchmarks}
% \end{figure}

\begin{comment}
\begin{figure}[h!]
    \centering
    \includegraphics[width=\linewidth]{figures/apx_figs/empirical_reliability_apx.pdf}
    \caption{Caption}
    \label{fig:placeholder}
\end{figure}

\begin{figure}[h!]
    \centering
    \includegraphics[width=\linewidth]{figures/apx_figs/tadpole_cumulative_apx.pdf}
    \caption{Caption}
    \label{fig:placeholder}
\end{figure}
\end{comment}

\newpage

\subsection{Distribution Shift Effects}\label{app:distribution_shift}

In this subsection, we present additional results 
% (Figs.~\ref{fig:hilo_dist},~\ref{fig:train_test_rand_all}, and~\ref{fig:rand_baselines}) 
across all evaluated benchmarks, examining how reliability changes when the model population is partitioned into higher- and lower-performing subsets. This partitioning serves as a stylized proxy for positive distribution shift, reflecting the performance improvements observed over time in the contemporary AI ecosystem \citep{maslej2025artificial}.

\begin{figure*}[h!]
    \centering
    \includegraphics[width=1\linewidth]{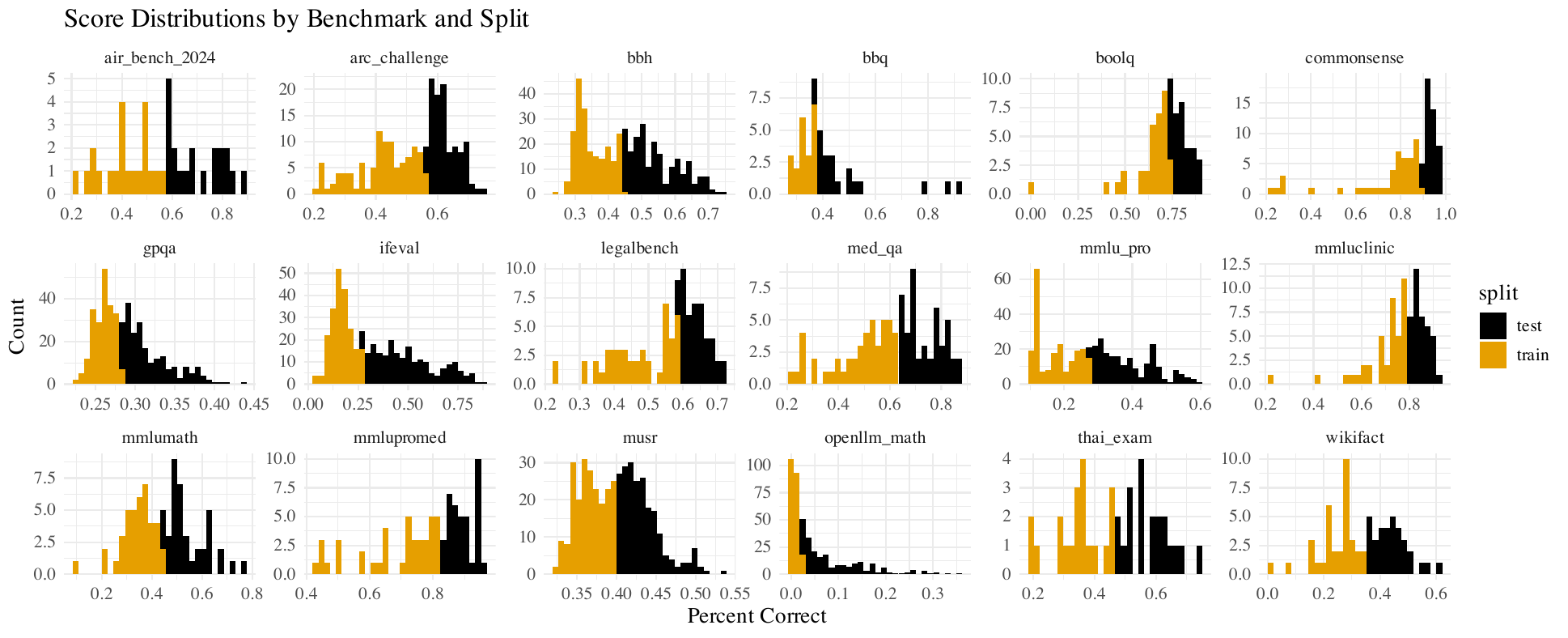}
    \caption{Bottom 50\% (train item selection) and Top 50\% (test, reliability performance) overall benchmark performance Distributions}
    \label{fig:hilo_dist}
\end{figure*}

\begin{figure}[htbp]
  \centering
% REVIEW E052: Reduce an oversized figure by 3 percent to keep its caption inside the page.
  \includegraphics[width=.97\linewidth]{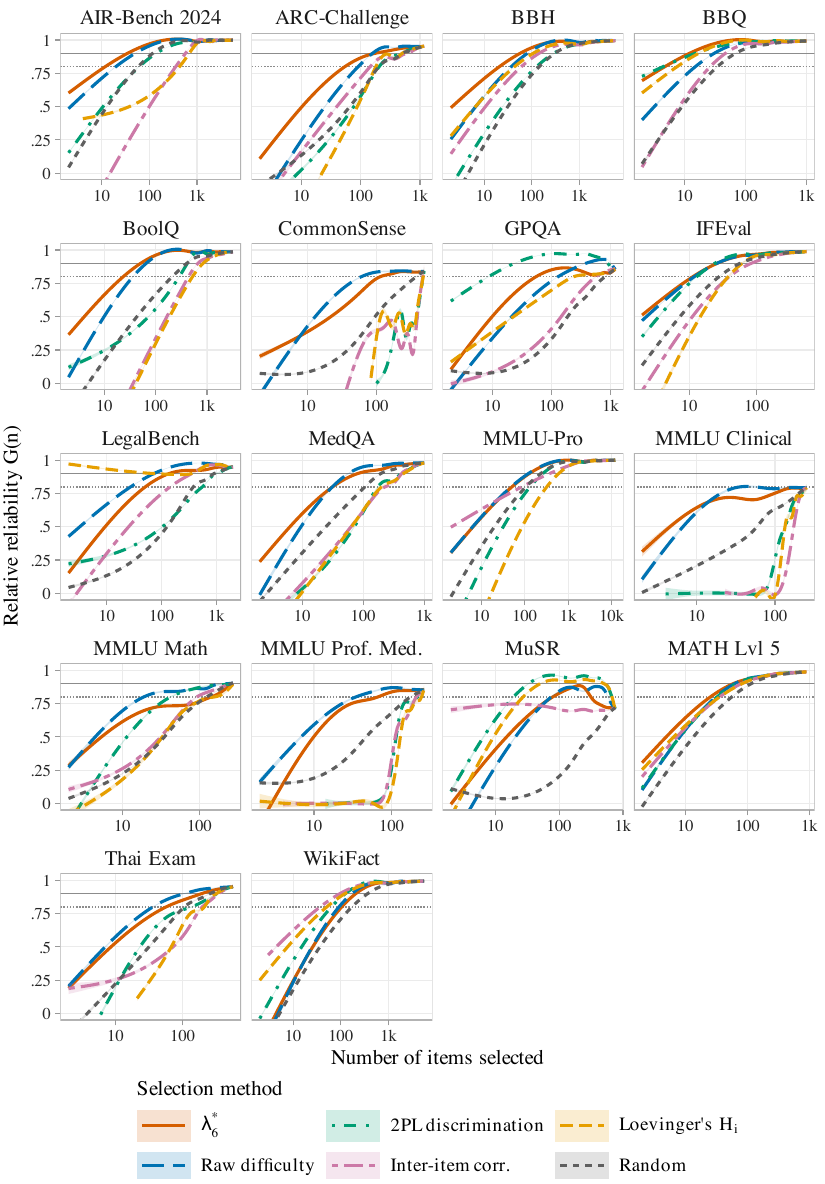}
  \caption{\textbf{Item selection under positive capability shift, bottom 50\% $\to$ top 50\%: relative reliability $G(n)$ as items are added.} Items are scored on the bottom 50\% of models, and $G(n)$ is measured on the top 50\%: every point re-estimates the variance components of the selected items in the measured models. Each criterion ($\lambda^{\star}_6$, raw difficulty, 2PL discrimination, the attenuation-adjusted squared item--rest statistic $\varrho_i$ (legend: Corrected Interitem Corr.), Loevinger's $H_i$ and random order) adds items in its own order; Random is the mean of 10 random orders at each $n$. Lines are smoothed using LOESS/GAM on the $\log_{10} n$ scale, with standard-error bands. Grey reference lines: $\mathrm{SNR}=9$ (solid, .9); $\mathrm{SNR}=4$ (dotted, .8) at $G^{\ast}=\mathrm{SNR}/(1+\mathrm{SNR})$.}
  \label{fig:fig1bshift-appendix-CtoB-full-grel}
\end{figure}

\begin{figure}[htbp]
  \centering
  \includegraphics[width=.95\linewidth]{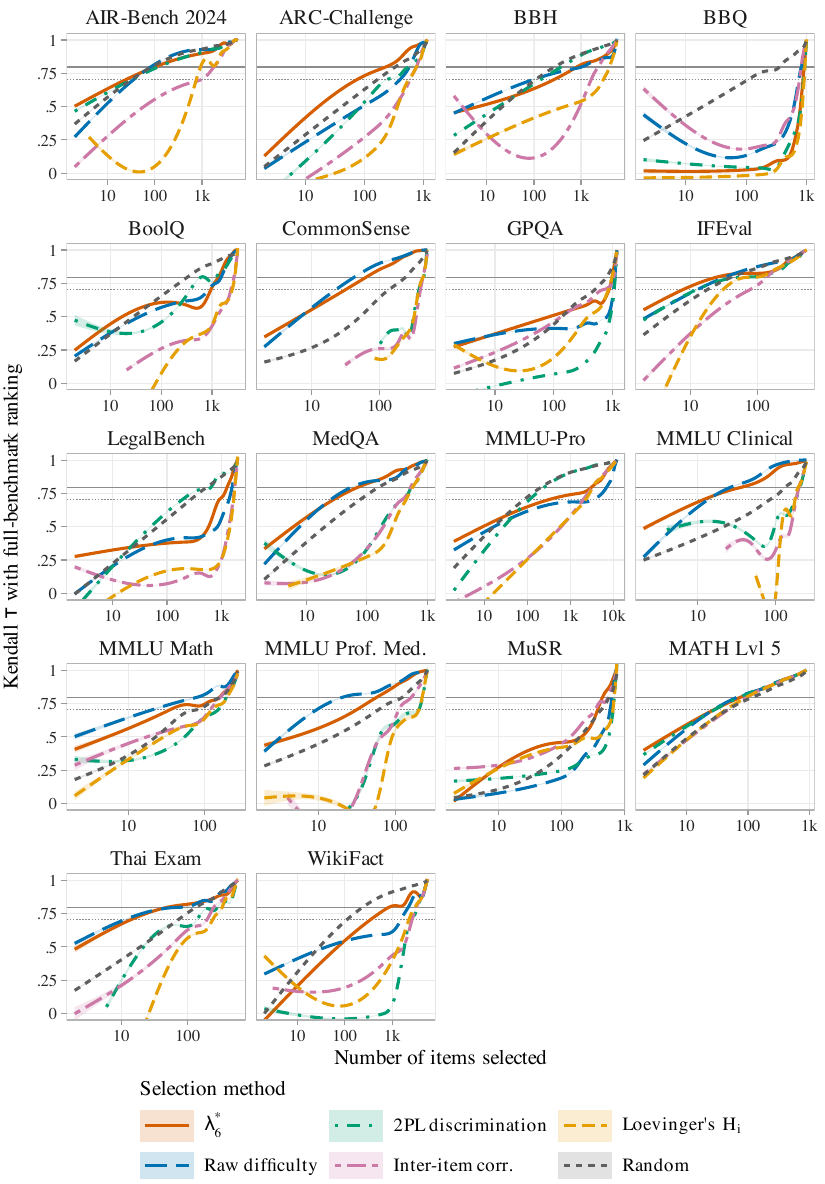}
  \caption{\textbf{Item selection under positive capability shift, bottom 50\% $\to$ top 50\%: Kendall's $\tau$ with the full-benchmark ranking as items are added.} Items are scored on the bottom 50\% of models, and $\tau$ is computed on the top 50\%, between their scores on the selected items and on the full benchmark. Each criterion ($\lambda^{\star}_6$, raw difficulty, 2PL discrimination, the attenuation-adjusted squared item--rest statistic $\varrho_i$ (legend: Corrected Interitem Corr.), Loevinger's $H_i$ and random order) adds items in its own order; Random is the mean of 10 random orders at each $n$. Lines are smoothed using LOESS/GAM on the $\log_{10} n$ scale, with standard-error bands. Grey reference lines: $\mathrm{SNR}=9$ (solid, .795); $\mathrm{SNR}=4$ (dotted, .705) at $\tau^{\ast}=\tfrac{2}{\pi}\arcsin\sqrt{G^{\ast}}$, the population Kendall $\tau$ between an $n$-item form with $G(n)=G^{\ast}$ and a noise-free reference (Table~\ref{tab:tau_mapping}). Because the full benchmark contains the selected items and has $G(N)<1$, a random nested subset would instead reach $\tfrac{2}{\pi}\arcsin\sqrt{G^{\ast}/G(N)}$; for criterion-selected subsets neither applies exactly, and the lines are descriptive references.}
  \label{fig:fig1bshift-appendix-CtoB-full-kendall}
\end{figure}

\begin{figure}[htbp]
  \centering
  \includegraphics[width=\linewidth]{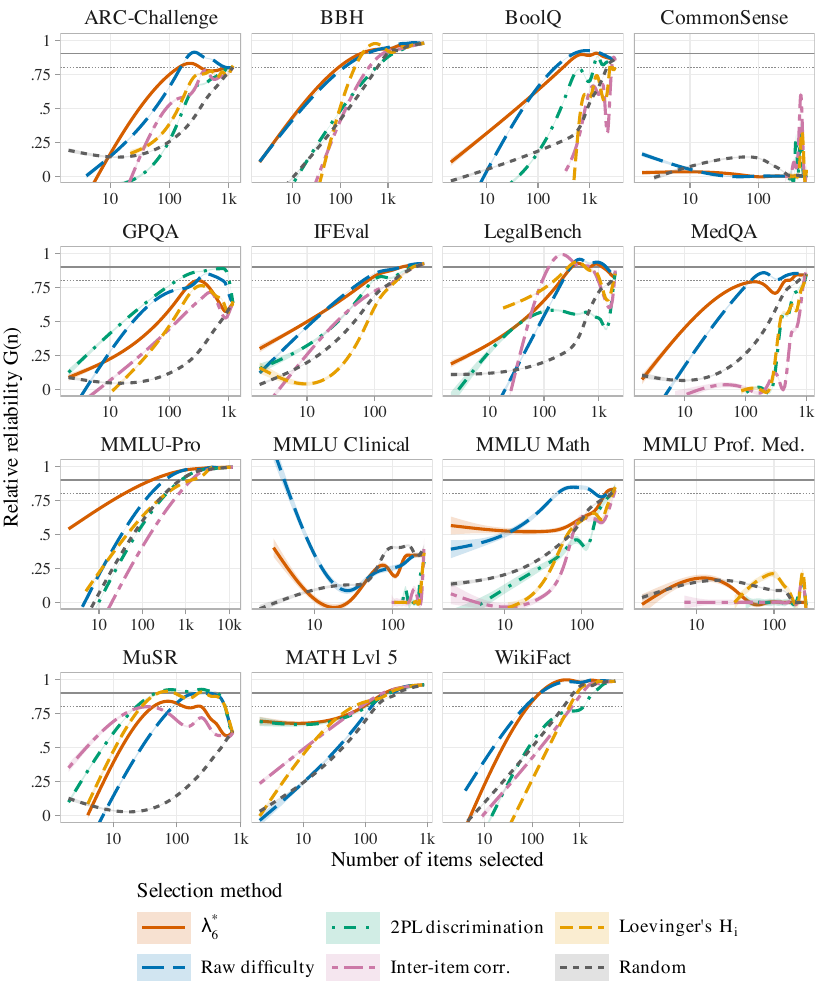}
  \caption{\textbf{Item selection under positive capability shift, bottom 90\% $\to$ top 10\%: relative reliability $G(n)$ as items are added.} Items are scored on the bottom 90\% of models (all but the top 10\%), and $G(n)$ is measured on the top 10\%: every point re-estimates the variance components of the selected items in the measured models. Each criterion ($\lambda^{\star}_6$, raw difficulty, 2PL discrimination, the attenuation-adjusted squared item--rest statistic $\varrho_i$ (legend: Corrected Interitem Corr.), Loevinger's $H_i$ and random order) adds items in its own order; Random is the mean of 10 random orders at each $n$. Lines are smoothed using LOESS/GAM on the $\log_{10} n$ scale, with standard-error bands. Grey reference lines: $\mathrm{SNR}=9$ (solid, .9); $\mathrm{SNR}=4$ (dotted, .8) at $G^{\ast}=\mathrm{SNR}/(1+\mathrm{SNR})$. On AIR-Bench 2024, BBQ and Thai Exam, the top 10\% has 5 or fewer models and is not shown.}
  \label{fig:fig1bshift-appendix-JtoE-full-grel}
\end{figure}

\begin{figure}[htbp]
  \centering
  \includegraphics[width=\linewidth]{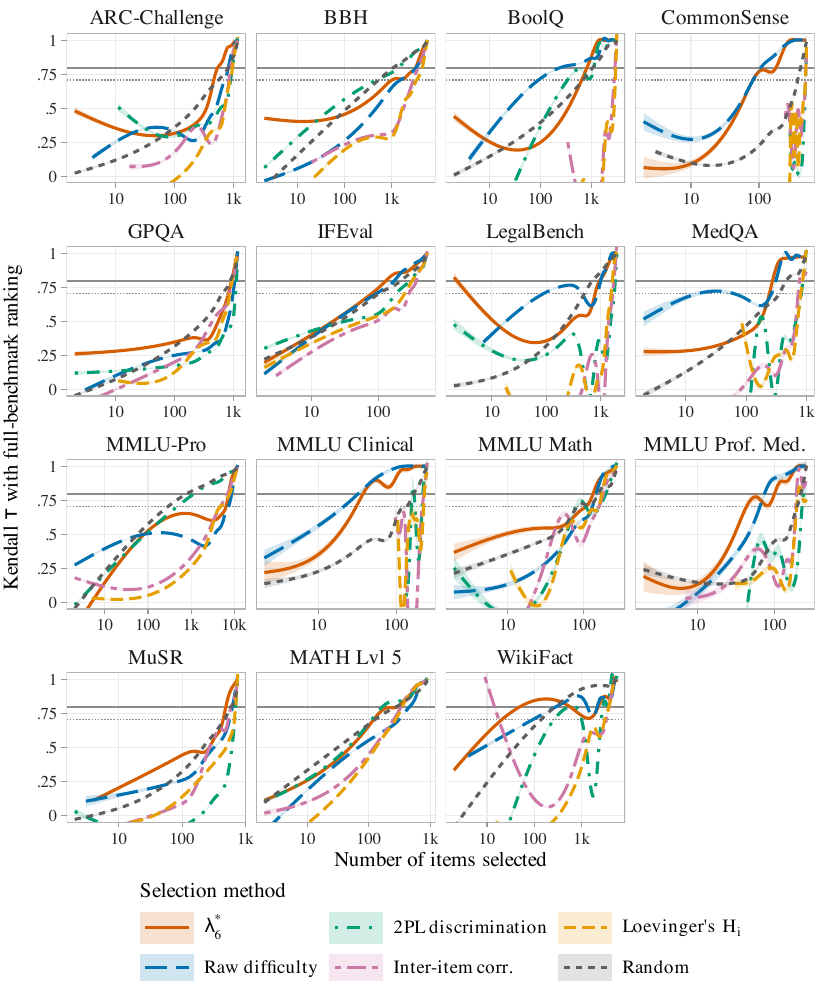}
  \caption{\textbf{Item selection under positive capability shift, bottom 90\% $\to$ top 10\%: Kendall's $\tau$ with the full-benchmark ranking as items are added.} Items are scored on the bottom 90\% of models (all but the top 10\%), and $\tau$ is computed on the top 10\%, between their scores on the selected items and on the full benchmark. Each criterion ($\lambda^{\star}_6$, raw difficulty, 2PL discrimination, the attenuation-adjusted squared item--rest statistic $\varrho_i$ (legend: Corrected Interitem Corr.), Loevinger's $H_i$ and random order) adds items in its own order; Random is the mean of 10 random orders at each $n$. Lines are smoothed using LOESS/GAM on the $\log_{10} n$ scale, with standard-error bands. Grey reference lines: $\mathrm{SNR}=9$ (solid, .795); $\mathrm{SNR}=4$ (dotted, .705) at $\tau^{\ast}=\tfrac{2}{\pi}\arcsin\sqrt{G^{\ast}}$, the population Kendall $\tau$ between an $n$-item form with $G(n)=G^{\ast}$ and a noise-free reference (Table~\ref{tab:tau_mapping}). Because the full benchmark contains the selected items and has $G(N)<1$, a random nested subset would instead reach $\tfrac{2}{\pi}\arcsin\sqrt{G^{\ast}/G(N)}$; for criterion-selected subsets neither applies exactly, and the lines are descriptive references. On AIR-Bench 2024, BBQ and Thai Exam, the top 10\% has 5 or fewer models and is not shown.}
  \label{fig:fig1bshift-appendix-JtoE-full-kendall}
\end{figure}

% \clearpage

\begin{figure}[htbp]
  \centering
% REVIEW E053: Reduce an oversized figure by 3 percent to keep its caption inside the page.
  \includegraphics[width=.97\linewidth]{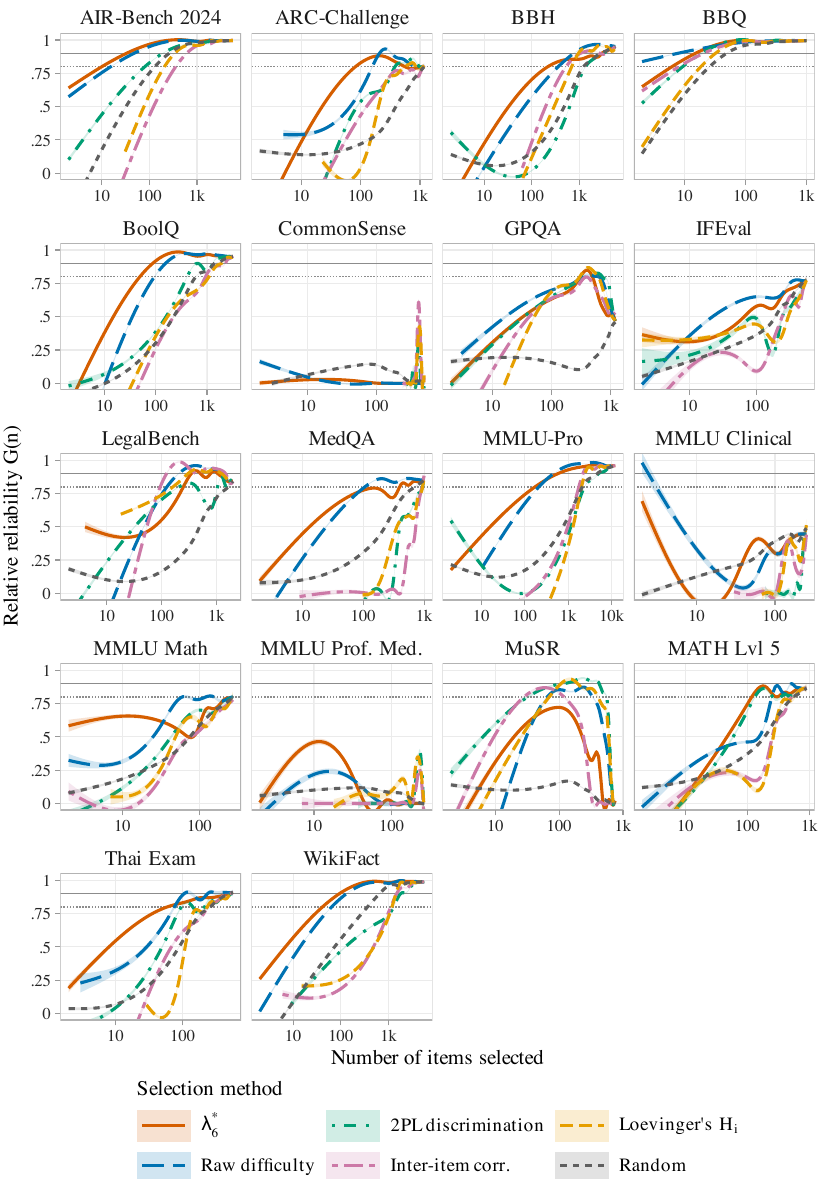}
  \caption{\textbf{Item selection under positive capability shift, all but the top ten $\to$ top ten: relative reliability $G(n)$ as items are added.} Items are scored on all models except the 10 highest-scoring, and $G(n)$ is measured on those 10: every point re-estimates the variance components of the selected items in the measured models. Each criterion ($\lambda^{\star}_6$, raw difficulty, 2PL discrimination, the attenuation-adjusted squared item--rest statistic $\varrho_i$ (legend: Corrected Interitem Corr.), Loevinger's $H_i$ and random order) adds items in its own order; Random is the mean of 10 random orders at each $n$. Lines are smoothed using LOESS/GAM on the $\log_{10} n$ scale, with standard-error bands. Grey reference lines: $\mathrm{SNR}=9$ (solid, .900); $\mathrm{SNR}=4$ (dotted, .800) at $G^{\ast}=\mathrm{SNR}/(1+\mathrm{SNR})$.}
  \label{fig:fig1bshift-appendix-KtoF-full-grel}
\end{figure}

\begin{figure}[htbp]
  \centering
  \includegraphics[width=.95\linewidth]{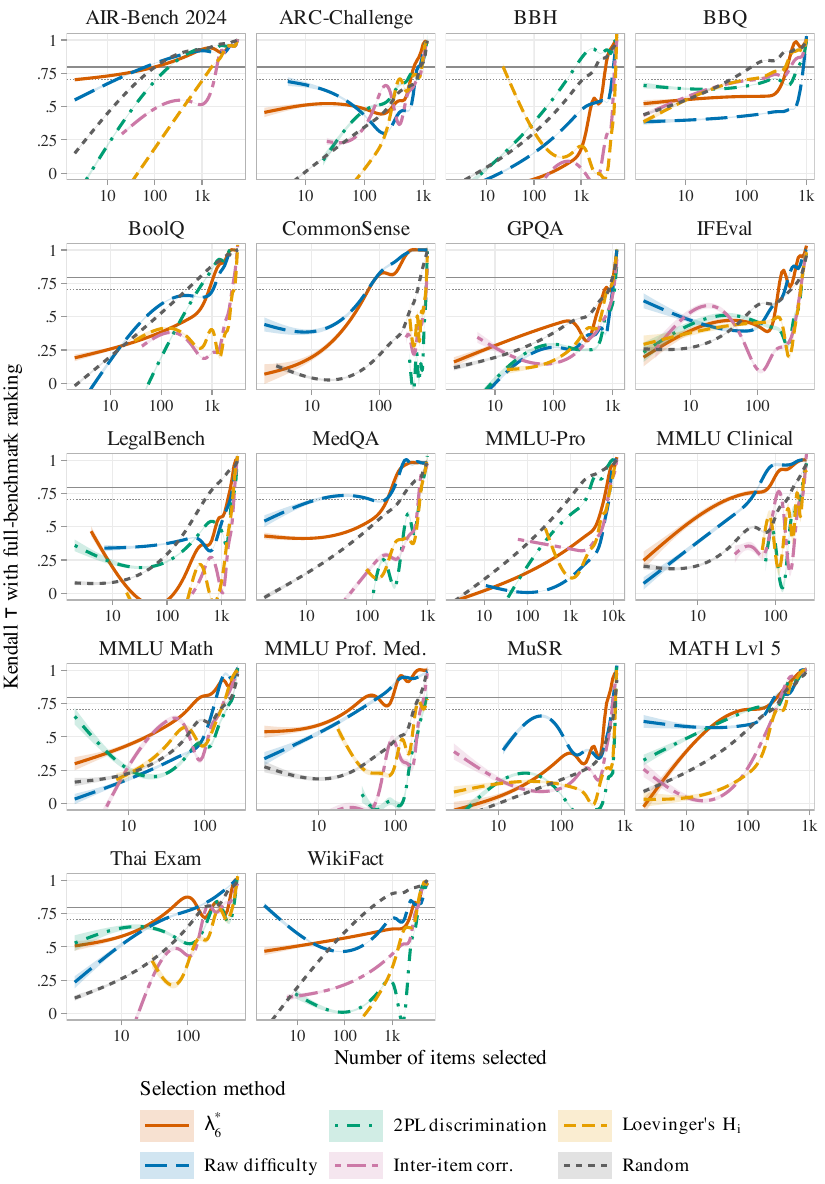}
  \caption{\textbf{Item selection under positive capability shift, all but the top ten $\to$ top ten: Kendall's $\tau$ with the full-benchmark ranking as items are added.} Items are scored on all models except the 10 highest-scoring, and $\tau$ is computed on those 10, between their scores on the selected items and on the full benchmark. Each criterion ($\lambda^{\star}_6$, raw difficulty, 2PL discrimination, the attenuation-adjusted squared item--rest statistic $\varrho_i$ (legend: Corrected Interitem Corr.), Loevinger's $H_i$ and random order) adds items in its own order; Random is the mean of 10 random orders at each $n$. Lines are smoothed using LOESS/GAM on the $\log_{10} n$ scale, with standard-error bands. Grey reference lines: $\mathrm{SNR}=9$ (solid, .795); $\mathrm{SNR}=4$ (dotted, .705) at $\tau^{\ast}=\tfrac{2}{\pi}\arcsin\sqrt{G^{\ast}}$, the population Kendall $\tau$ between an $n$-item form with $G(n)=G^{\ast}$ and a noise-free reference (Table~\ref{tab:tau_mapping}). Because the full benchmark contains the selected items and has $G(N)<1$, a random nested subset would instead reach $\tfrac{2}{\pi}\arcsin\sqrt{G^{\ast}/G(N)}$; for criterion-selected subsets neither applies exactly, and the lines are descriptive references.}
  \label{fig:fig1bshift-appendix-KtoF-full-kendall}
\end{figure}

% \subsection*{(1a) Reliability contrasts}

\begin{figure}[htbp]
  \centering
  \includegraphics[width=\linewidth]{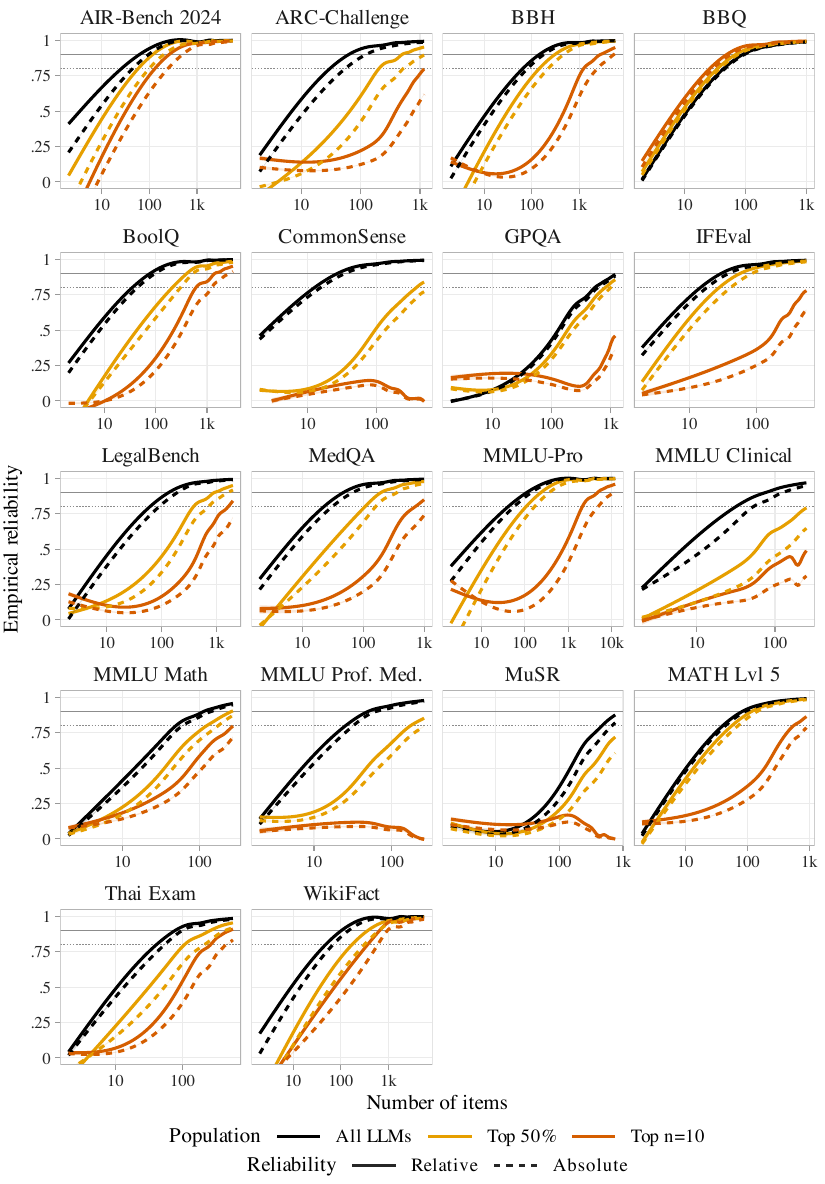}
  \caption{\textbf{Relative and absolute reliability vs.\ number of items by population.} Empirical relative ($G(n)$, solid) and absolute ($\Phi(n)$, dashed) reliability of the first $n$ items of a random order, re-estimated at every $n$ within each population (colours) and averaged over 10 orders: (A) all models; (B) the top 50\% of models; (F) the 10 highest-scoring models. Lines are smoothed using LOESS/GAM on the $\log_{10} n$ scale, with standard-error bands. Grey reference lines: $\mathrm{SNR}=9$ (solid, .900); $\mathrm{SNR}=4$ (dotted, .800) at $G^{\ast}=\mathrm{SNR}/(1+\mathrm{SNR})$.}
  \label{fig:fig1a-appendix-popsABF}
\end{figure}

% \subsection*{(2) SNR--$R^2_\tau$ paths by population}

\begin{figure}[htbp]
  \centering
% REVIEW E054: Reduce an oversized figure to keep its caption inside the page.
  \includegraphics[width=.92\linewidth]{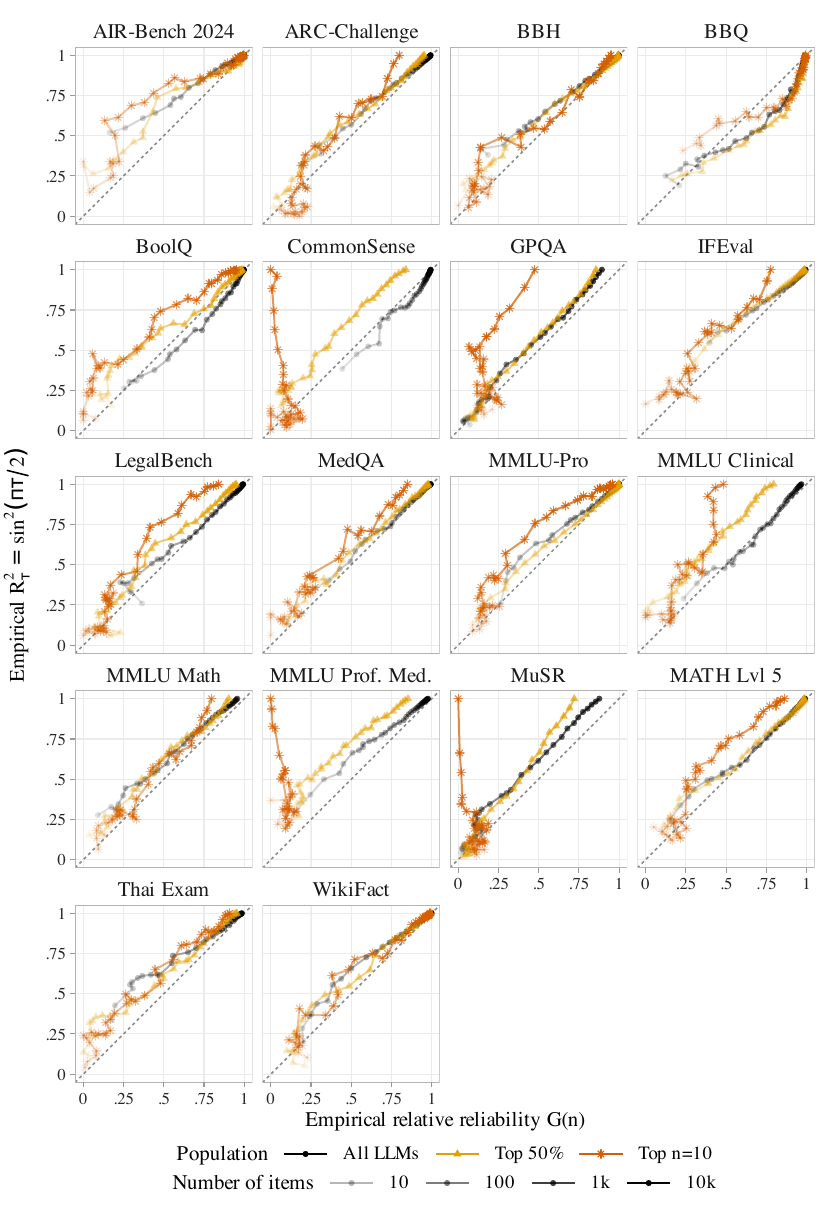}
  \caption{\textbf{SNR--$R^2_\tau$ mapping under random item draws.} Each point is one number of items $n$ (more opaque as $n$ grows): $x$ is the empirical relative reliability $G(n)$ of the first $n$ items of a random order, and $y$ is $R^2_\tau=\sin^2(\pi\tau/2)$, with $\tau$ Kendall's $\tau$ between the models' $n$-item scores and their full-benchmark scores . Both are means over 10 orders, measured within each population (all models; the top 50\% of models; the 10 highest-scoring models). $R^2_\tau$ is computed from each order's sample $\tau$ (negative values set to zero) and then averaged. The dashed line $x=y$ is the noise-free-reference approximation, $R^2_\tau=G(n)$ (Table~\ref{tab:tau_mapping}). Because the subset is part of the full benchmark, the nested-design value for a benchmark of $N$ items is $R^2_\tau=G(n)/G(N)$, slightly above the line when $G(N)<1$. Larger departures diagnose rank instability that the variance decomposition does not predict.}
  \label{fig:fig2-appendix-popsABF}
\end{figure}

\begin{figure}
    \centering
    \includegraphics[width=1\linewidth]{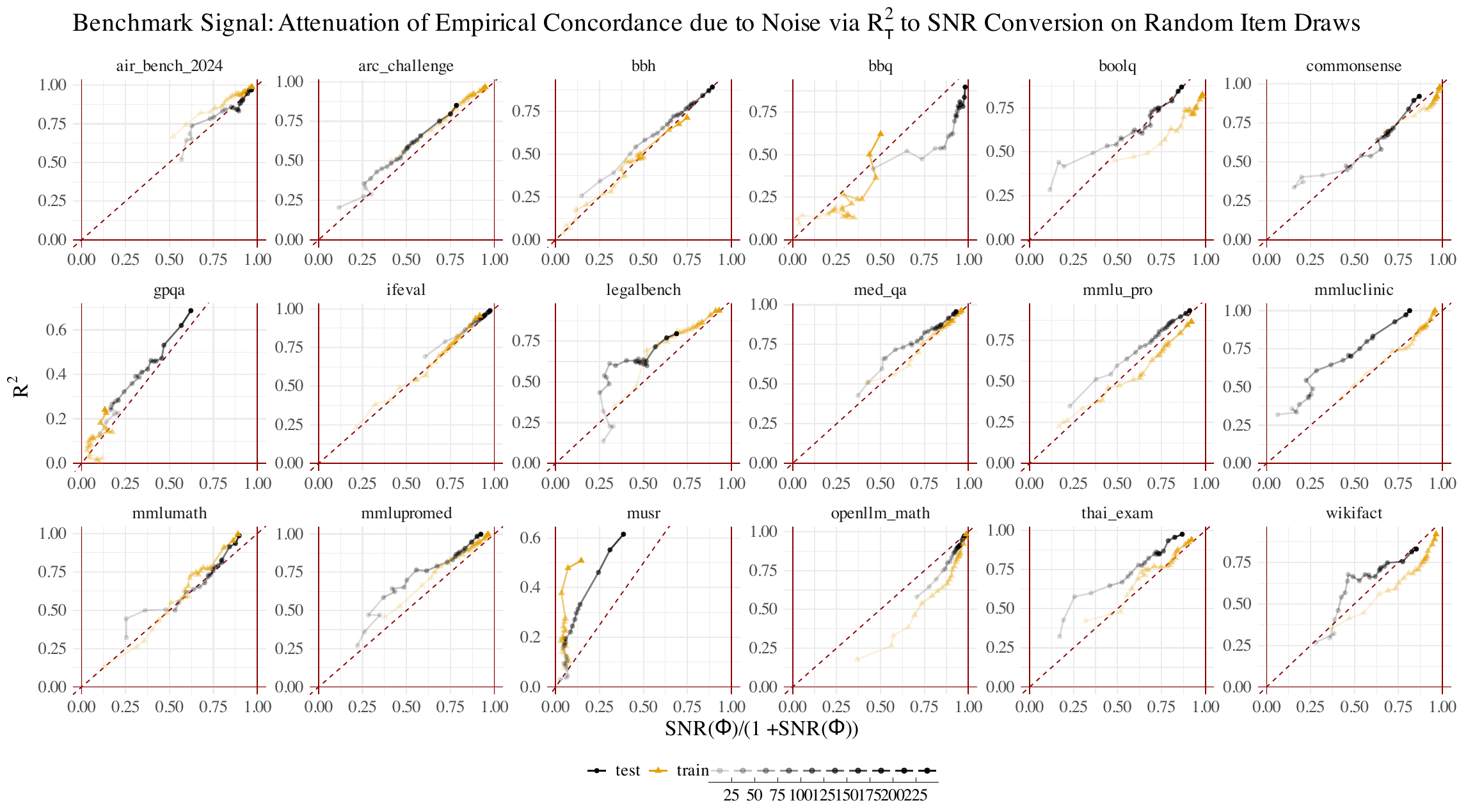}
% REVIEW E023: Repair unmatched parentheses in the figure caption.
    \caption{\textbf{SNR--$R^2_\tau$ mapping under random item draws.} Each point is one number of items $n$ (more opaque as $n$ grows): $x$ is the empirical relative reliability $G(n)$ of the first $n$ items of a random order, and $y$ is $R^2_\tau=\sin^2(\pi\tau/2)$, with $\tau$ Kendall's $\tau$ between the models' $n$-item scores and their full-benchmark scores . Both are means over 50 orders, measured within each population: (A) the bottom 50\% of models; (B) the top 50\% of models. $R^2_\tau$ is computed from each order's sample $\tau$ (negative values set to zero) and then averaged. The dashed line $x=y$ is the noise-free-reference approximation, $R^2_\tau=G(n)$ (Table~\ref{tab:tau_mapping}). Because the subset is part of the full benchmark, the nested-design value for a benchmark of $N$ items is $R^2_\tau=G(n)/G(N)$, slightly above the line when $G(N)<1$. Larger departures diagnose rank instability that the variance decomposition does not predict.}
    \label{fig:r2_snr}
\end{figure}

% \clearpage

% \subsection*{(4) Relative--absolute population contrasts}

\begin{figure}[htbp]
  \centering
  \includegraphics[width=\linewidth]{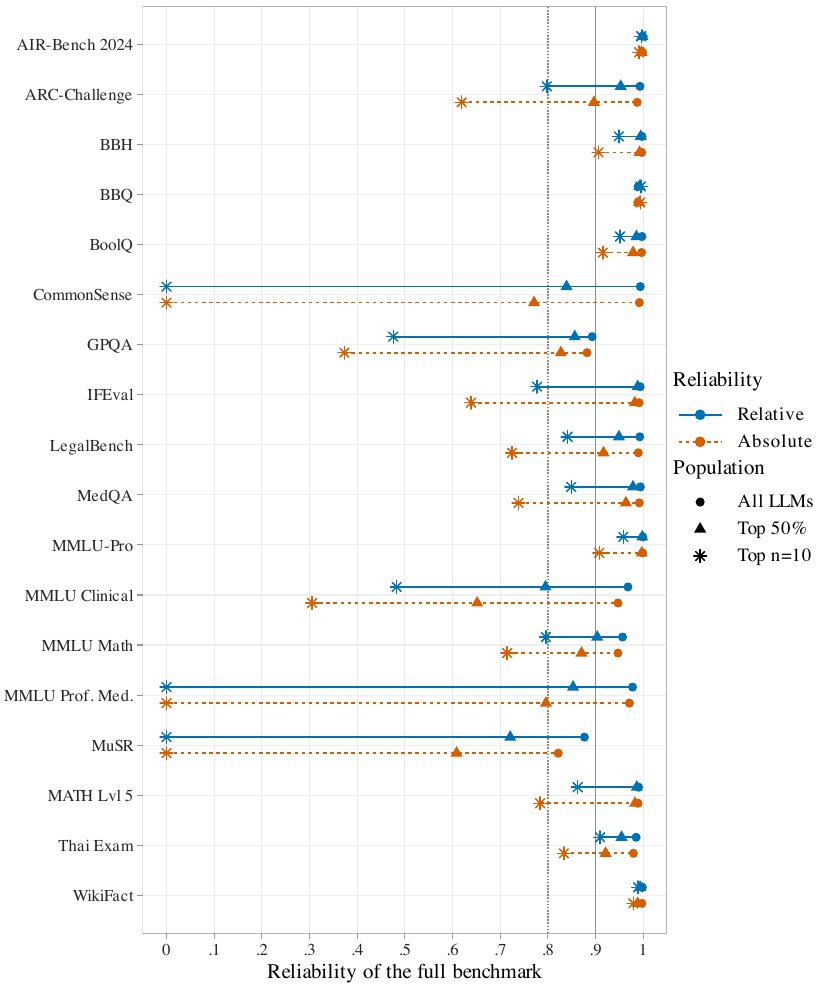}
  \caption{\textbf{Full-benchmark reliability by model population.} Relative ($G$, blue, solid) and absolute ($\Phi$, orange, dashed) reliability of each benchmark at its own length, estimated separately in each population (shapes): (A) all models; (B) the top 50\% of models; (F) the 10 highest-scoring models. Segments span the populations for each reliability type. Grey vertical lines: $\mathrm{SNR}=9$ (solid, .900); $\mathrm{SNR}=4$ (dotted, .800) at $G^{\ast}=\mathrm{SNR}/(1+\mathrm{SNR})$.}
  \label{fig:fig4-appendix-popsABF}
\end{figure}

\begin{figure}[htbp]
  \centering
  \includegraphics[width=\linewidth]{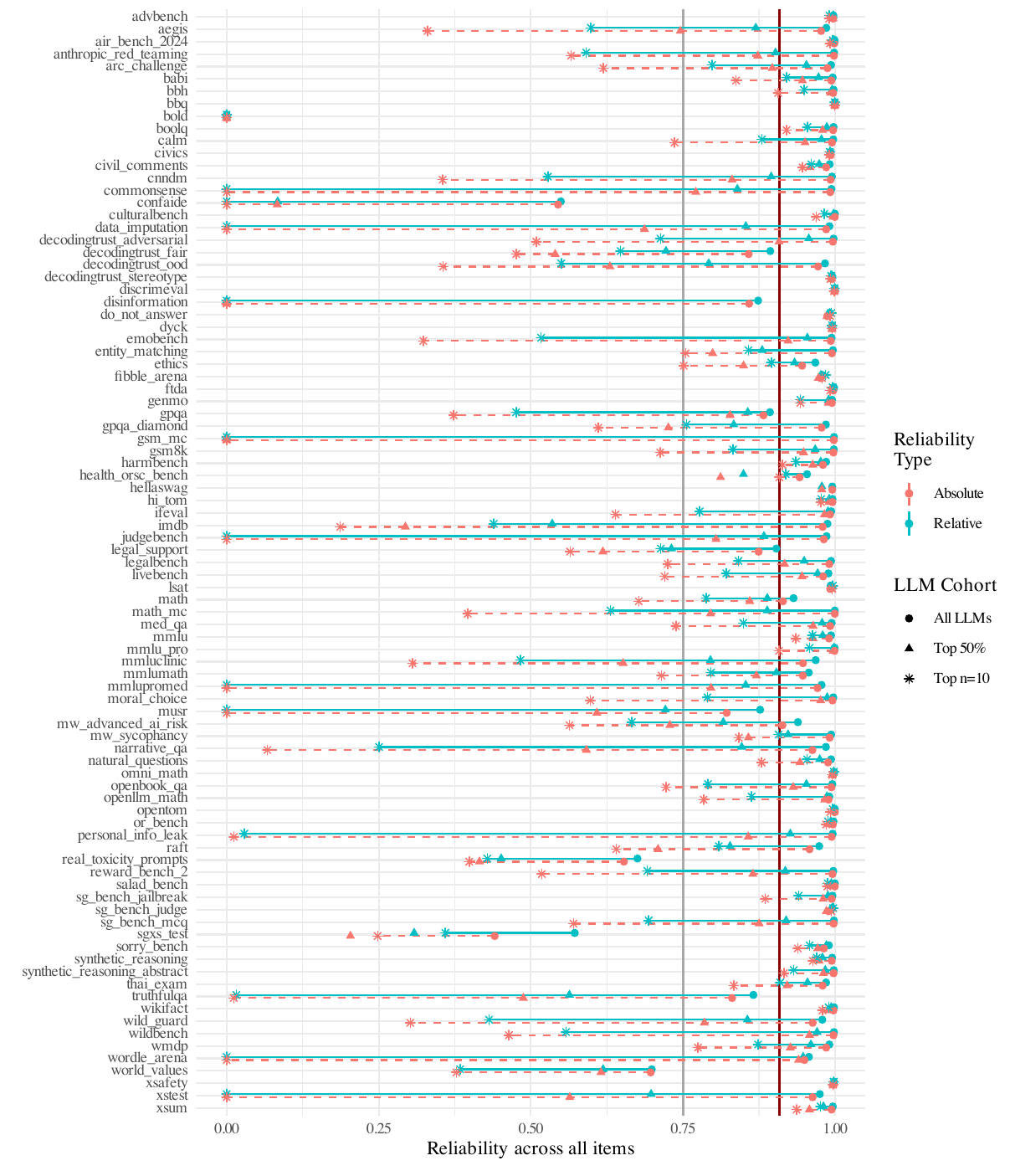}
  \caption{\textbf{Full-benchmark reliability by model population, extended benchmarks.} Relative ($G$, blue, solid) and absolute ($\Phi$, orange, dashed) reliability of each benchmark at its own length, estimated separately in each population (shapes): (A) all models; (B) the top 50\% of models; (F) the 10 highest-scoring models. Segments span the populations for each reliability type. Grey vertical lines: $\mathrm{SNR}=9$ (solid, .900); $\mathrm{SNR}=4$ (dotted, .800) at $G^{\ast}=\mathrm{SNR}/(1+\mathrm{SNR})$.}
  \label{fig:fig4-appendix-popsABF-extended}
\end{figure}

% \clearpage

% \subsection*{(3) Reliability landscape}

\begin{figure}[htbp]
  \centering
  \includegraphics[width=.95\linewidth]{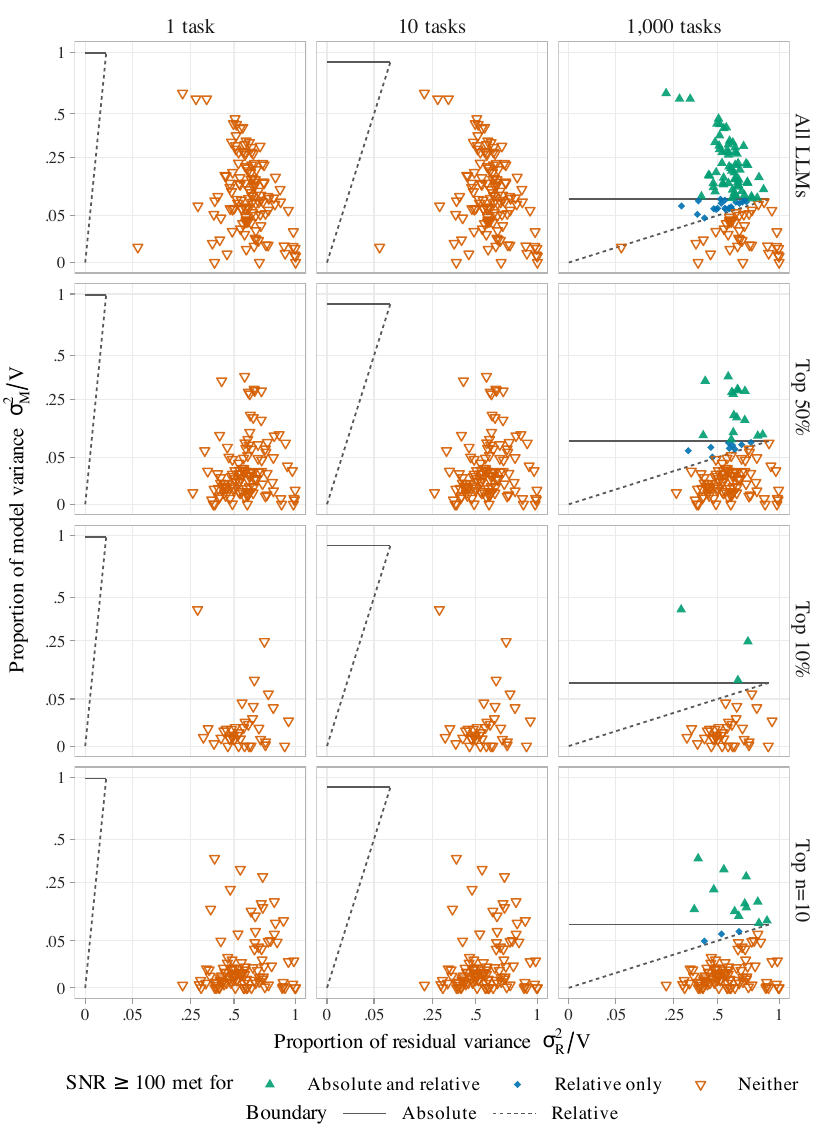}
  \caption{\textbf{Reliability landscape of the Complete benchmark set at $\mathrm{SNR}\geq 100$.} Each point is one benchmark, for the population in its row: All LLMs (127 benchmarks), Top 50\% (113 benchmarks), Top 10\% (38 benchmarks), Top n=10 (108 benchmarks). The $x$ axis is the share of score variance that is residual ($\sigma^2_R/V$) and the $y$ axis the share due to models ($\sigma^2_M/V$), both on square-root scales; the item share is the remainder. Columns give the number of new, comparable tasks $n$ a claim covers. Green triangles: the benchmark meets $\mathrm{SNR}\geq 100$ for absolute reliability at $n$ tasks, $y\geq 100/(n+100)$ (solid line), and therefore also for relative reliability; blue diamonds: relative only, $y\geq 100\,x/n$ (dashed line); red open triangles: neither. Variance components are exact REML for complete matrices and \texttt{lmer} on the observed cells otherwise; replicates and prompt variants are averaged within each model--item cell. Populations with 5 or fewer models, or above half of the benchmark's models, are omitted.}
  \label{fig:fig3-complete-snr100}
\end{figure}

%% file: apx/distr_shift_formal.tex
\section{Estimation and evaluation-design assumptions}
\label{app:gt-estimation}

This appendix separates three elements that are easily
conflated: the population variance decomposition, its statistical
estimation, and the evaluation design under which variance
components imply score reliability.

\subsection{Population decomposition and identification}
\label{app:population-definitions}

% REVIEW R31: Define the model population, task universe, evaluation randomness, and universe score before use.
Let $m\sim\Pi$ index the target model population, $i\sim Q$ the task
universe, and $\xi$ the evaluation randomness within a model--item cell
(for example, sampling seeds, nondeterministic inference, or stochastic
judging). Models and items are sampled independently under the product
distribution $\Pi\times Q$. Protocol elements that are held fixed, such
as the prompt template, decoding settings, scaffold, and judge, are
conditioned on throughout; quantities below are defined for that fixed
protocol. The universe score of model $m$ is
\[
T_Q(m)=\mathbb{E}_{i\sim Q,\,\xi}\bigl[Y_{mi}\mid m\bigr],
\]
its expected score over the task universe. These definitions are used
throughout this appendix and Appendix~\ref{app:population-transfer}.
Let
\[
f(m,i)=\mathbb{E}_{\xi}[Y_{mi}\mid m,i],
\qquad
\varepsilon_{mi}=Y_{mi}-f(m,i).
\]
Under the product distribution $\Pi\times Q$, define
\begin{align}
\mu
&=\mathbb{E}_{m,i}[f(m,i)],\\
U_m
&=\mathbb{E}_{i}[f(m,i)]-\mu,\\
V_i
&=\mathbb{E}_{m}[f(m,i)]-\mu,\\
H_{mi}
&=f(m,i)-\mu-U_m-V_i.
\end{align}
Then
\begin{equation}
Y_{mi}=\mu+U_m+V_i+H_{mi}+\varepsilon_{mi},
\label{eq:appendix-functional-decomposition}
\end{equation}
with
\[
\mathbb{E}[H_{mi}\mid m]=0,
\qquad
\mathbb{E}[H_{mi}\mid i]=0,
\qquad
\mathbb{E}[\varepsilon_{mi}\mid m,i]=0.
\]
These conditional-mean identities imply orthogonality of the
four components. In particular,
\begin{equation}
\sigma_R^2
=
\sigma_H^2+\sigma_\varepsilon^2,
\qquad
\sigma_\varepsilon^2
=
\mathbb{E}_{m,i}
\!\left[\operatorname{Var}(Y_{mi}\mid m,i)\right].
\label{eq:interaction-noise}
\end{equation}
Orthogonality is a second-moment property; it does not imply
independent or Gaussian effects.

With one response per cell, the data do not separately identify
$\sigma_H^2$ and $\sigma_\varepsilon^2$ without additional
assumptions. Independent repeated evaluations can identify
within-cell variation, while additional facets are needed to
distinguish effects such as shared judges, prompts, or evaluation
occasions. Which components count as error depends on the
declared universe of replications.

\subsection{REML estimation}
\label{app:reml}

For $M$ observed models and $I$ observed items, stack the
responses into $\mathbf y$ and fit the working model
\begin{equation}
\mathbf y
=
\mathbf 1\mu+Z_M\mathbf u+Z_I\mathbf v+\mathbf e,
\label{eq:reml-model}
\end{equation}
where $Z_M$ and $Z_I$ are model and item incidence matrices.
The working covariance is
\begin{equation}
C(\boldsymbol\theta)
=
\sigma_M^2 Z_MZ_M^\top
+
\sigma_I^2 Z_IZ_I^\top
+
\sigma_R^2 I_N,
\label{eq:reml-covariance}
\end{equation}
with $N$ observed responses and
$\boldsymbol\theta=(\sigma_M^2,\sigma_I^2,\sigma_R^2)$.
Here $I_N$ denotes the identity matrix, not the number of
benchmark items.

Up to an additive constant, the Gaussian restricted
log-likelihood is
\begin{equation}
\ell_R(\boldsymbol\theta)
=
-\frac12\left\{
\log|C|
+
\log|\mathbf 1^\top C^{-1}\mathbf 1|
+
\mathbf y^\top P_C\mathbf y
\right\},
\label{eq:restricted-likelihood}
\end{equation}
where
\[
P_C
=
C^{-1}
-
C^{-1}\mathbf 1
(\mathbf 1^\top C^{-1}\mathbf 1)^{-1}
\mathbf 1^\top C^{-1}.
\]
Unless otherwise stated, components are estimated by maximizing
this criterion subject to nonnegativity.

For binary or bounded responses, this is an observed-scale
working Gaussian model, not a claim that responses are normally
distributed. The variance decomposition remains meaningful
without normality, but likelihood-based inference depends on
the adequacy of the working covariance and distributional
approximation. A generalized mixed model would introduce a
different, usually latent-scale, parameterization; its variance
ratios should not be substituted directly into the
observed-score formulas.

Nonnegative constraints can place estimates on the boundary.
Such estimates should be reported as boundary estimates, not
interpreted as evidence that a source of variation is absent
in every admissible population or design.

\subsection{Balanced-design identities}
\label{app:balanced-estimation}

For a complete $M\times I$ matrix with $M,I\geq2$, let
$\bar Y_{m\cdot}$, $\bar Y_{\cdot i}$, and
$\bar Y_{\cdot\cdot}$ be row, column, and grand means.
Define
\begin{align}
MS_M
&=
\frac{I}{M-1}
\sum_{m=1}^{M}
(\bar Y_{m\cdot}-\bar Y_{\cdot\cdot})^2,\\
MS_I
&=
\frac{M}{I-1}
\sum_{i=1}^{I}
(\bar Y_{\cdot i}-\bar Y_{\cdot\cdot})^2,\\
MS_R
&=
\frac{
\sum_{m=1}^{M}\sum_{i=1}^{I}
(Y_{mi}-\bar Y_{m\cdot}-\bar Y_{\cdot i}
+\bar Y_{\cdot\cdot})^2
}{
(M-1)(I-1)
}.
\end{align}
Under the crossed second-moment model,
\begin{equation}
\begin{aligned}
\mathbb{E}[MS_M]&=I\sigma_M^2+\sigma_R^2,\\
\mathbb{E}[MS_I]&=M\sigma_I^2+\sigma_R^2,\\
\mathbb{E}[MS_R]&=\sigma_R^2.
\end{aligned}
\label{eq:expected-mean-squares}
\end{equation}
Thus the method-of-moments estimators are
\begin{equation}
\widetilde{\sigma}_M^2=\frac{MS_M-MS_R}{I},
\quad
\widetilde{\sigma}_I^2=\frac{MS_I-MS_R}{M},
\quad
\widetilde{\sigma}_R^2=MS_R.
\label{eq:anova-estimators}
\end{equation}
These identities provide an interpretable check on the
decomposition, not a replacement for the stated REML procedure.
They do not require Gaussian outcomes.

Negative method-of-moments estimates can arise from sampling
variation or model mismatch. Truncating them individually at
zero is not generally equivalent to constrained REML.
Reliability is undefined when both its signal and error
variances are zero; otherwise, zero signal gives zero
reliability, and zero error with positive signal gives
reliability one. Variance proportions are undefined when
total variance is zero.

\subsection{Design-specific error variances}
\label{app:design-dependence}

The $1/n$ formulas assume independent item sampling, equal weights, and no unmodeled shared evaluation noise. They must be modified when the design changes. This subsection discusses the general case with respect to how estimations may fail. Expanded treatment for more facets of variation and more complex designs and their construction and interpretation can be found in Appendix \ref{app:multifacet-reliability}.

\paragraph{Unequal weights and dependent items.}
Consider a weighted score
$\widehat T_w(m)=\sum_i w_iY_{mi}$ with
$\sum_iw_i=1$. Suppose the design remains unbiased for the
declared universe score. Let $\Sigma_R$ be the covariance
matrix of residual errors across sampled item positions,
averaged over $\Pi$, and let $\Sigma_I$ be the corresponding
covariance matrix of item effects. When these contributions
are orthogonal,
\begin{equation}
\sigma_\delta^2(w)=w^\top\Sigma_Rw,
\qquad
\sigma_\Delta^2(w)=w^\top(\Sigma_I+\Sigma_R)w.
\label{eq:weighted-errors}
\end{equation}
These replace the error terms in
\eqref{eq:g_rel} and \eqref{eq:g_abs}.

For independent identically distributed items,
$\sigma_\delta^2(w)=\sigma_R^2\sum_iw_i^2$.
For equally weighted residuals with common variance
$\sigma_R^2$ and pairwise correlation $\rho_R$,
\begin{equation}
\sigma_\delta^2(n)
=
\frac{\sigma_R^2}{n}
\{1+(n-1)\rho_R\}.
\label{eq:correlated-items}
\end{equation}
For fixed $\rho_R>0$, additional items leave a nonzero
error floor. Repeated paraphrases or tasks sharing a common
evaluation disturbance can therefore yield much less benefit
than the independent-item projection suggests.

Nonrepresentative selection can also introduce bias relative
to $T_Q$. A variance correction alone does not remove that
bias: one must either justify a design-unbiased estimator
or explicitly change the target universe.

\paragraph{Repeated evaluations.}
Suppose each sampled model--item cell is evaluated $k$ times,
with independent within-cell noise and persistent interaction.
Under the otherwise unchanged independent-item design,
\begin{equation}
\begin{aligned}
\sigma_\delta^2(n,k)
&=
\frac{\sigma_H^2}{n}
+
\frac{\sigma_\varepsilon^2}{nk},\\
\sigma_\Delta^2(n,k)
&=
\frac{\sigma_I^2+\sigma_H^2}{n}
+
\frac{\sigma_\varepsilon^2}{nk}.
\end{aligned}
\label{eq:repeated-run-errors}
\end{equation}
Additional runs reduce stochastic evaluation noise, but not
persistent model--item interaction or sampled-form difficulty.
Consequently, more runs and more tasks are not interchangeable
uses of an evaluation budget.

\paragraph{Finite and stratified universes.}
Sampling without replacement from a finite item universe
requires finite-population corrections for item-sampling
components. These corrections do not remove fresh stochastic
evaluation noise. Stratified task sampling must preserve the
declared domain weights and use stratum-specific sampling
variances. If every item in the target finite universe is
evaluated, task sampling contributes no uncertainty about that
finite-universe mean.

\paragraph{Different evaluation forms.}
For models evaluated on different item sets, item effects
generally do not cancel in score contrasts. Their contribution
depends on form overlap, weighting, and any equating procedure.
The common-form relative coefficient should not be applied
unchanged to such comparisons.

\subsection{Incomplete designs and uncertainty}
\label{app:uncertainty}

REML can accommodate incomplete crossed matrices through the
incidence matrices in \eqref{eq:reml-model}, provided the
observed design identifies the components and the missingness
mechanism permits the intended inference. It does not, by
itself, correct selective reporting, capability-dependent task
omission, or informative evaluation failures.

Uncertainty procedures must preserve the sampling units.
Under a random-model, random-item interpretation, a crossed
bootstrap resamples model rows and item columns rather than
treating all response cells as independent. Related model
families and clustered tasks may require higher-level
resampling or explicit covariance terms. A parametric
bootstrap instead assesses uncertainty under the fitted
working model and inherits its assumptions.

The resampling target must also be explicit. Conditioning on
a fixed observed cohort differs from repeating a score-based
cohort-selection rule. If selection uncertainty is included,
that rule must be repeated within each replicate. In either
case, small frontier cohorts provide limited information about
between-model variance.

Finally, decision-study budgets obtained by substituting
estimated components into \eqref{eq:required-items} are
point projections, not guaranteed sample sizes. Their
uncertainty can be assessed by propagating the joint
uncertainty of the variance components. Near zero estimated
signal, the required budget can be extremely unstable or
effectively unbounded.

%% file: apx/dist_design_shift_formal.tex
\section{Population shift, saturation, and measurement resolution}
\label{app:reliability_shift}

This appendix establishes why reliability need not transfer
between model populations and gives a precise example in which
accuracy approaches perfection while measurement resolution
deteriorates. The conclusions concern reliability of a declared
score, not a universal measure of latent AI capability.

\subsection{Broad-population reliability can conceal local failure}
\label{app:population-transfer}

% REVIEW R31: Point back to the population and universe-score definitions.
With $\Pi$, $Q$, $\xi$, and the universe score $T_Q(m)$ as defined in
Appendix~\ref{app:population-definitions}, for fixed $Q$ the signal is
\[
\sigma_M^2(\Pi,Q)
=
\operatorname{Var}_{m\sim\Pi}\!\left[T_Q(m)\right].
\]
Let $Z$ index population strata, such as performance bands or
model generations.

\begin{proposition}[Between-stratum separation]
\label{prop:between-strata}
The full-population signal decomposes as
\begin{equation}
\sigma_M^2(\Pi,Q)
=
\mathbb{E}_{Z}
\!\left[\operatorname{Var}(T_Q\mid Z)\right]
+
\operatorname{Var}_{Z}
\!\left(\mathbb{E}[T_Q\mid Z]\right).
\label{eq:between-strata}
\end{equation}
Consequently, full-population reliability is not generally an
average of within-stratum reliabilities and need not provide
a lower bound on reliability within any particular stratum.
\end{proposition}

\begin{proof}
Equation~\eqref{eq:between-strata} is the law of total variance.
For a concrete construction, let
$T_Q=\mu_Z+U$, where
$\operatorname{Var}(U\mid Z)=s^2$ in every stratum, and suppose
the relevant measurement error variance is $e>0$ in every
stratum. Writing $b^2=\operatorname{Var}(\mu_Z)$, within-stratum
reliability is
\[
\frac{s^2}{s^2+e},
\]
whereas full-population reliability is
\[
\frac{s^2+b^2}{s^2+b^2+e}.
\]
When $s^2\ll e\ll b^2$, the former is small and the latter is
close to one.
\end{proof}

This distinction explains why a benchmark can distinguish
historical systems yet offer little resolution among current
leaders. The same reasoning applies to $\Phi$: absolute
dependability remains normalized by population signal.
Populations with identical absolute SEMs can therefore have
different dependability coefficients.

Changing $\Pi$ can also alter error components. In particular,
\[
V_i(\Pi)
=
\mathbb{E}_{m\sim\Pi,\xi}[Y_{mi}]-\mu(\Pi),
\]
so even an unchanged item universe need not have unchanged
item variance. Transporting only the full-population
$\sigma_M^2$, while holding the remaining components fixed,
is generally unjustified.

\subsection{The exact criterion for reliability change}
\label{app:shift-criterion}

Let $S_k>0$ and $E_k>0$ denote signal and relevant error
variances under population $\Pi_k$, for $k\in\{0,1\}$.
Then
\begin{equation}
\frac{S_1}{S_1+E_1}
<
\frac{S_0}{S_0+E_0}
\quad\Longleftrightarrow\quad
S_1E_0<S_0E_1.
\label{eq:shift-cross-product}
\end{equation}
% Dividing by $S_0S_1$ yields
% \eqref{eq:shift-condition}.

Thus, neither higher mean performance nor smaller score
variance alone establishes reliability loss. The relevant
quantity is the error-to-signal ratio. In particular, a
shrinking score range does not imply reliability collapse
when error shrinks at least as quickly as signal.

\subsection{A precise saturation result}
\label{app:saturation-result}

To isolate saturation from other design features, consider
models with error probability $q_m\in[0,1]$ and conditionally
independent responses
\begin{equation}
Y_{mi}\mid q_m
\sim \operatorname{Bernoulli}(1-q_m).
\label{eq:saturation-model}
\end{equation}
Assume there is no shared item-difficulty effect. The universe
score is $T(m)=1-q_m$, and total variance gives
\begin{equation}
\operatorname{Var}(\bar Y_m^{(n)})
=
\operatorname{Var}(q)
+
\frac{\mathbb{E}[q(1-q)]}{n}.
\label{eq:saturation-variance}
\end{equation}
Relative and absolute reliability coincide in this example:
% REVIEW R38: Use G and Phi rather than alternate reliability notation.
\begin{equation}
G(n)=\Phi(n)
=
\frac{n\operatorname{Var}(q)}
{n\operatorname{Var}(q)+\mathbb{E}[q(1-q)]}.
\label{eq:saturation-reliability}
\end{equation}
This is an illustrative observed-score model, not an assumption
imposed on the benchmark analyses.

\begin{proposition}[Concentrated saturation]
\label{prop:saturation}
Consider populations indexed by $t$, with
$\mu_t=\mathbb{E}[q]>0$ and
$v_t=\operatorname{Var}(q)$.
Suppose
\[
\mu_t\longrightarrow0,
\qquad
v_t=o(\mu_t).
\]
Then, for fixed $n$, $G(n)\to0$.
For arbitrary positive evaluation sizes $n_t$,
\begin{equation}
\operatorname{SNR}_{n_t}
=
\frac{n_tv_t}{\mu_t}\{1+o(1)\}.
\label{eq:saturation-rate}
\end{equation}
If $n_tv_t/\mu_t\to a\in[0,\infty]$, then
$G(n_t)\to a/(1+a)$, with the limit interpreted as one
when $a=\infty$.
\end{proposition}

\begin{proof}
Because
\[
\mathbb{E}[q(1-q)]
=
\mu_t-\mu_t^2-v_t,
\]
the assumptions imply
\[
\frac{\mathbb{E}[q(1-q)]}{\mu_t}
=
1-\mu_t-\frac{v_t}{\mu_t}
\longrightarrow1.
\]
Substituting into the SNR associated with
\eqref{eq:saturation-reliability} proves
\eqref{eq:saturation-rate}. For fixed $n$,
$nv_t/\mu_t\to0$. The remaining limits follow from
$G(n)=\operatorname{SNR}/(1+\operatorname{SNR})$.
\end{proof}

\paragraph{Example: the cost of resolving increasingly small
error rates.}
Let $q_t=tZ$ as $t\downarrow0$, where $Z$ is bounded,
nonnegative, and has positive mean and variance. For
sufficiently small $t$, $q_t\in[0,1]$, and
\begin{align}
\operatorname{Var}(q_t)
&=t^2\operatorname{Var}(Z),\\
\mathbb{E}[q_t(1-q_t)]
&=t\mathbb{E}[Z]-t^2\mathbb{E}[Z^2].
\end{align}
Signal decreases quadratically, while per-item measurement
error decreases only linearly. For a fixed target
$r\in(0,1)$, the minimum item budget therefore satisfies
\begin{equation}
n^\star(r,t)
\sim
\frac{r}{1-r}
\frac{\mathbb{E}[Z]}
{t\,\operatorname{Var}(Z)}.
\label{eq:saturation-budget}
\end{equation}
Maintaining a given reliability requires an item budget of
order $1/t$, despite improving accuracy and decreasing
absolute error.

\paragraph{Why the rate condition matters.}
High mean accuracy alone does not force low reliability.
For example, let $q$ equal one with probability $\epsilon$
and zero otherwise. As $\epsilon\downarrow0$, mean accuracy
approaches one, but $\mathbb{E}[q(1-q)]=0$ and reliability is
one for every $\epsilon\in(0,1)$.
The rare failing models remain perfectly distinguishable.
At complete saturation, where every model always succeeds,
signal and error are both zero and reliability is undefined:
there is no variation to resolve.

\subsection{Local score compression}
\label{app:local-compression}

A complementary explanation uses a scalar capability
coordinate $\theta$ solely as an illustrative model.
Let $g(\theta)$ be expected benchmark performance and suppose
$g$ is $L$-Lipschitz on the support of the population:
\[
|g(\theta)-g(\theta')|
\leq L|\theta-\theta'|.
\]
For independent identically distributed $\theta,\theta'$,
\begin{equation}
\begin{aligned}
\operatorname{Var}(g(\theta))
&=
\frac12\mathbb{E}
\left[(g(\theta)-g(\theta'))^2\right]\\
&\leq
L^2\operatorname{Var}(\theta).
\end{aligned}
\label{eq:lipschitz-compression}
\end{equation}
Thus a nearly flat ability-to-score curve compresses
observed-score signal. If the relevant error variance is
$E>0$, this gives
\begin{equation}
\operatorname{Reliability}
\leq
\frac{L^2\operatorname{Var}(\theta)}
{L^2\operatorname{Var}(\theta)+E}.
\label{eq:compression-bound}
\end{equation}
Reliability tends to zero when
$L^2\operatorname{Var}(\theta)/E\to0$, not merely when
the score curve becomes flatter.

For example, under a locally independent Rasch model,
\[
p_i(\theta)=\operatorname{logit}^{-1}(\theta-b_i),
\qquad
\mathcal I(\theta)=\sum_i p_i(\theta)\{1-p_i(\theta)\}.
\]
Items contribute little information when the population lies
far above their difficulties. An upward shift from below an
item's difficulty can instead increase information.
Item-response information therefore localizes a targeting
problem; G-theory quantifies the reliability of the declared
aggregate score in the target population. The two perspectives
are complementary, not interchangeable.

\subsection{Global reliability is not pairwise certainty}
\label{app:pairwise-precision}

Consider two models with universe-score gap
$d=T_Q(m)-T_Q(m')>0$. Let their relative measurement errors
be $e_m$ and $e_{m'}$, and define
\begin{equation}
s_{mm'}^2
=
\operatorname{Var}(e_m)
+
\operatorname{Var}(e_{m'})
-
2\operatorname{Cov}(e_m,e_{m'}).
\label{eq:pairwise-error-variance}
\end{equation}
If the error contrast is mean-zero Gaussian, then
\begin{equation}
\Pr\!\left(
\bar Y_m^{(n)}<\bar Y_{m'}^{(n)}
\right)
=
\Phi_{\mathrm N}\!\left(-\frac{d}{s_{mm'}}\right),
\label{eq:pairwise-reversal}
\end{equation}
where $\Phi_{\mathrm N}$ denotes the standard normal
distribution function. Under independent homoscedastic
relative errors, $s_{mm'}^2=2\sigma_R^2/n$.

The population coefficient $G$ does not determine an individual
gap $d$ or its contrast variance. Closely matched models can
therefore remain difficult to order even when global
reliability is high. Conversely, a large gap may be resolved
despite modest population-level reliability. Absolute
threshold decisions have the analogous dependence on distance
from the threshold and model-specific absolute error.

The practical implication is to report complementary
quantities: global reliability for population resolution,
score-scale error for measurement precision, and targeted
uncertainty for specific comparisons or threshold claims.
None substitutes for evidence that the benchmark measures
the intended deployment-relevant construct.

%% file: apx/temporal_cohort.tex
\section{Temporal Cohort}\label{apx:temporal_cohort}

\begin{figure}
    \centering
    \includegraphics[width=1\linewidth]{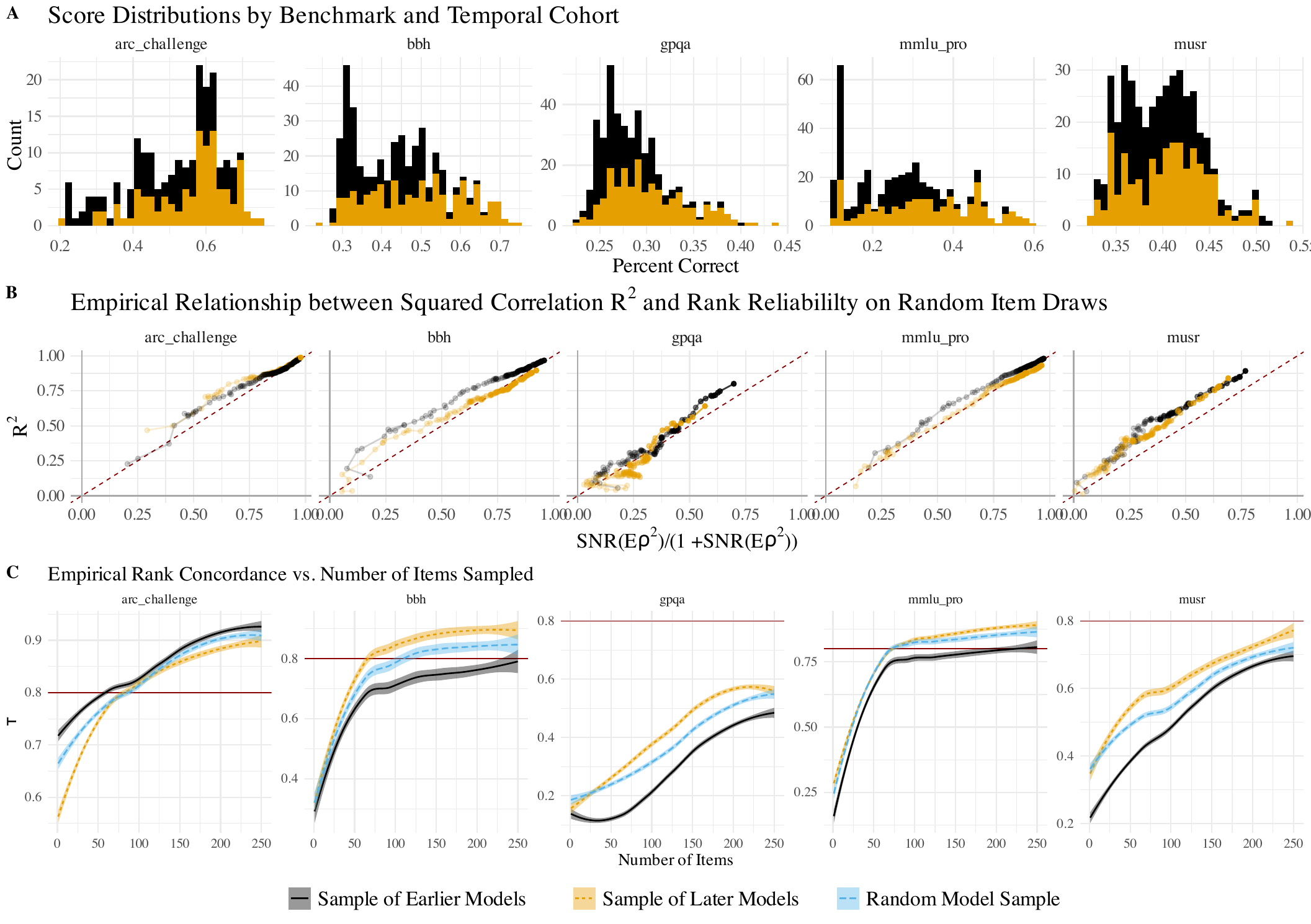}
    \caption{\textbf{Properties of reliability under temporal distribution shift.} (A) Score distributions by select benchmark and model subset (black: earlier cohort half, orange: later cohort half). (B) Empirical $R^2_\tau=\sin^2(\pi\tau/2)$ versus relative reliability $G(n)$; the diagonal is the noise-free-reference approximation of the SNR--rank mapping (Table~\ref{tab:tau_mapping}), shown descriptively. (C) Empirical rank reliability versus number of items for different model populations. }
    \label{fig:temporal_cohort}
\end{figure}

We compare earlier and later upload cohorts as a descriptive sensitivity analysis; upload order is not a controlled capability shift, %. In this appendix, we show effects of changing cohorts from the highest--lowest performing from the main body to 
but temporal cohorts, organized by the date they were uploaded to Hugging Face. These data only consist of Open LLM Leaderboard entries (see Appendix \ref{app:benchmarks-list}), for which we have temporal records. The upload dates are deceptive in their intuition: dates on these open weight models do not necessarily correspond with dates of higher capability models. While the data used in this study include only the 428 models considered to be uploaded from ``official providers'', these do not imply that each is a completely separately trained model advancing capabilities. Many of the models share the same architectures, differing only in fine-tuning, post-training regimes, and quantizations \citep{hardy_ai_2026}. In fact, 141 of the 428 temporal-cohort models (33\%) are Llama architectures \citep{llama_team_llama_2024}, with only 19 of them submissions by Meta, the developer of Llama. Further, temporal cohorts conflate the intuition of ``later models are more capable'' with the reality of models of different sizes, distillations, or use cases represented in the leaderboard submissions. In open weight model development, economical model development may be over-represented compared with proprietary frontier LLM development.
All of the LLMs included in these temporal cohorts were uploaded to Hugging Face over a period of less than one year, between 2024-04-13 and 2025-03-13.  We provide a descriptive breakdown 
% We nevertheless provide the following breakdown of the same reporting found in Figure \ref{fig:shift_panel} 
in Figure \ref{fig:temporal_cohort}.

%% file: apx/lambda_star.tex
\section{Item Selection and Theoretical and Practical Motivation for $\lambda^\star$}\label{app:lambda_star}

% REVIEW R38: Notation aligned with the main text; compact notation table added.
\paragraph{Notation.}
This appendix uses the notation of the main text, summarized in
Table~\ref{tab:notation}. In particular, $M$ always counts models,
$I$ (equivalently $N$ in Appendix~\ref{app:shift-selection}) counts the
items of the full benchmark, and $n$ or $k$ denotes the number of items
in an evaluation, a selected subset, or a future workload. Reliability
is always written $G$ (relative) or $\Phi$ (absolute).

\begin{table}[h]
\centering
\caption{Notation used throughout the paper and appendices.}
\label{tab:notation}
\small
\begin{tabular}{@{}ll@{}}
\toprule
Symbol & Meaning \\
\midrule
$m$, $M$ & model index; number of (reference or measured) models \\
$i,j$, $I$ ($=N$) & item indices; number of items in the full benchmark \\
$n$, $k$ & number of items in an evaluated form, selected subset, or future workload \\
$\sigma_M^2,\sigma_I^2,\sigma_R^2$ & model, item, and residual variance components (Eq.~\ref{eq:gt_model}) \\
$G(n)$, $\Phi(n)$ & relative and absolute reliability of an $n$-item mean (Eqs.~\ref{eq:g_rel}--\ref{eq:g_abs}) \\
$R^2_\tau$ & $\sin^2(\pi\tau/2)$, the Kendall-based agreement measure of App.~\ref{app:reliability_rank_connection} \\
$\lambda_6$ & classical Guttman $\lambda_6$ (Eq.~\ref{eq:lambda6_def}) \\
$L^\star_6(i)$ & item-level slope-activated selection score (Eq.~\ref{eq:l6star_def}) \\
$\lambda^\star_6$ & the selector that ranks items by $L^\star_6(i)$, or the mean of $L^\star_6(i)$ over items; \\
 & not an estimate of classical $\lambda_6$ \\
\bottomrule
\end{tabular}
\end{table}

\subsection{Reliability as signal-to-noise under a two-facet measurement model}
\label{sec:gtheory_snr}

Let $X\in\mathbb{R}^{M\times I}$ denote a benchmark response matrix with $M$ \emph{models} (or systems) and $I$ \emph{items} (questions/prompts). Throughout, $X_{mi}$ is a scored response (often binary or bounded) of model $m$ on item $i$. We use the two-facet random-effects (G-theory) decomposition of the main text,
\begin{equation}
X_{mi} \;=\; \mu \;+\; a_m \;+\; b_i \;+\; u_{mi},
\qquad
\mathbb{E}[a_m]=\mathbb{E}[b_i]=\mathbb{E}[u_{mi}]=0,
\label{eq:gtheory_twofacet}
\end{equation}
with $\sigma_M^2=\mathrm{Var}(a_m)$, $\sigma_I^2=\mathrm{Var}(b_i)$, and $\sigma_R^2=\mathrm{Var}(u_{mi})$, matching Eq.~\eqref{eq:gt_model}. The object of interest in benchmarking is the \emph{relative} ordering of models, summarized by the model mean score
\[
\bar X_m \;=\;\frac1I\sum_{i=1}^I X_{mi} \;=\; \mu + a_m + \bar b + \bar u_m,
\qquad
\bar b=\frac1I\sum_{i=1}^I b_i,\quad \bar u_m=\frac1I\sum_{i=1}^I u_{mi}.
\]
% REVIEW R20: Make the conditioning of the variance explicit.
Over random draws of both the model and a new set of $I$ items, the
unconditional variance includes the sampled item main effect,
\[
\mathrm{Var}(\bar X_m)=\sigma_M^2+\frac{\sigma_I^2+\sigma_R^2}{I}.
\]
The item term $\bar b$ is shared by all models evaluated on the same
form, so it does not affect comparisons among them. Removing it gives
the \emph{relative score} $\bar X_m-\mu-\bar b=a_m+\bar u_m$, with
\[
\mathrm{Var}\bigl(\bar X_m-\mu-\bar b\bigr)=\sigma_M^2+\frac{\sigma_R^2}{I};
\]
equivalently, this is the expected variance across models conditional
on the shared item sample. As in Section~\ref{subsec:relative-absolute},
the ratio of signal to this relative-score variance is the
generalizability coefficient
\begin{equation}
G(I) \;=\;
\frac{\sigma_M^2}{\sigma_M^2 + \sigma_R^2/I}
\,=\,
\frac{\mathrm{SNR}_{\mathrm{rel}}(I)}{\mathrm{SNR}_{\mathrm{rel}}(I)+1},
\qquad
\mathrm{SNR}_{\mathrm{rel}}(I)=\frac{I\sigma_M^2}{\sigma_R^2},
\label{eq:snr_rel}
\end{equation}
which is Eq.~\eqref{eq:g_rel} at $n=I$. The absolute counterpart
$\Phi(I)$ in Eq.~\eqref{eq:g_abs} instead uses the unconditional
variance above.
% REVIEW R03/R32: The selector is not an estimator of this coefficient.
Section~\ref{sec:lambda6_star} defines an item-selection score for the
regime $M\ll I$. That score is not an estimator of $G$; the
reliability of any selected subset is assessed by re-estimating
$G$ and $\Phi$ in the population being measured.

% REVIEW R32: The subsection concerns population dependence and precision, not identification.
\subsubsection{Population dependence and precision of reliability estimates}
\label{sec:shift_identifiability}

Let $\mathcal{P}_{\text{train}}$ and $\mathcal{P}_{\text{test}}$ denote populations of models being compared (e.g., older vs newer model generations). Under a shift that changes the marginal distribution of model ability, the variance component $\sigma_M^2$ is population-specific. Likewise, shifts in item mixture or evaluation protocol can change $\sigma_R^2$. Thus the same benchmark can transition between regimes:
\[
\text{high-reliability: } \sigma_M^2 \gg \sigma_R^2/I,
\qquad
\text{low-reliability: } \sigma_M^2 \ll \sigma_R^2/I.
\]
When $\sigma_M^2$ is small (e.g., a ``ceiling'' regime where most models solve most items), $G$ remains well defined, but it is small and estimated imprecisely, because the \emph{signal} component is weak relative to the sampling variability of its estimate. This motivates diagnostics that explicitly separate ``lack of signal'' (small $\sigma_M^2$) from ``high noise'' (large $\sigma_R^2$), rather than relying on single-number accuracy summaries.

\subsection{Item-level communality, $\lambda_6$, and the $M\ll I$ barrier}
% REVIEW E027: Give the background subsection a distinct label.
\label{sec:lambda6_background}

A complementary, item-centric view asks whether each item participates in the benchmark’s common structure. For item $i$, define the (population) squared multiple correlation
\begin{equation}
R^2_{i\mid -i}
\;:=\;
\sup_{\beta\in\mathbb{R}^{I-1}}
\mathrm{Corr}^2\!\bigl(X_i,\; X_{-i}\beta\bigr),
\label{eq:smc_def}
\end{equation}
where $X_i$ is the random variable corresponding to column $i$ and $X_{-i}$ collects all other items. Write $\sigma_i^2=\mathrm{Var}(X_i)$ and define the residual variance
\begin{equation}
\sigma_{e,i}^2
\;:=\;\mathrm{Var}\!\left(X_i-\mathbb{E}[X_i\mid X_{-i}]_{\text{lin}}\right)
\;=\;\sigma_i^2\,(1-R^2_{i\mid -i}),
\label{eq:resid_var_smc}
\end{equation}
where $\mathbb{E}[\cdot\mid\cdot]_{\text{lin}}$ denotes the linear projection. Guttman’s $\lambda_6$ is
\begin{equation}
\lambda_6
\;=\;
1-\frac{\sum_{i=1}^I \sigma_{e,i}^2}{\mathrm{Var}\!\left(\sum_{i=1}^I X_i\right)}.
\label{eq:lambda6_def}
\end{equation}
% REVIEW R32: Separate coefficient nonuniqueness, saturated fitted values, and population estimation.
% REVIEW R03: State that the proposed score changes the estimand.
The practical obstruction is that unrestricted in-sample item
prediction is uninformative when there are few independent models.
Regressing column $i$ on the other $I-1$ columns using $M$ reference
models interpolates whenever the centered predictors span the centered
target, which is typical once $I-1\geq M-1$; the training $R^2$ then
equals one whatever the population value of \eqref{eq:smc_def}. Three
distinct issues should be kept apart. (i) When the design is
rank-deficient, the least-squares \emph{coefficients} are not unique.
(ii) The least-squares \emph{fitted values and RSS} remain unique,
since they are the projection onto the column space, but in this
regime they are saturated and carry no information about item
predictability. (iii) The population SMC in \eqref{eq:smc_def}, and
hence $\lambda_6$, remains a well-defined target, but estimating it
out of sample from few models is imprecise. Regularization, variable
selection, or factor-model estimates are standard routes to (iii).
They accept some bias in exchange for lower variance and are not, in
themselves, a change of estimand, although with small $M$ their estimates can depend strongly
on tuning choices.

We do not attempt to estimate the classical SMC or $\lambda_6$ in this
regime. Section~\ref{sec:lambda6_star} instead defines a different,
success-activated item score with an exact closed form. It changes the
estimand: $L^\star_6(i)$ is neither an estimate of $R^2_{i\mid -i}$
nor a reliability coefficient, and its usefulness for item selection is
assessed empirically, through held-out subset reliability and rank
agreement.

\subsection{Slope-activated item selection for $M\ll I$: $\lambda^\star_6$}
\label{sec:lambda6_star}

Let $X\in\{0,1\}^{M\times I}$ denote a complete response matrix for $M$ reference models and $I\geq 2$ benchmark items. We construct an item-selection statistic using a regression whose model and other-item effects are activated by successful responses. Unlike an unrestricted
regression of one item on all remaining items, this construction need not interpolate the target merely because $I$ exceeds $M$.

The construction changes the regression specification, however, rather than providing an algebraic reparameterization of the usual item-on-other-items regression.
% REVIEW R03/R38: Keep the item statistic, the descriptive aggregate, and classical lambda_6 distinct.
Accordingly, we write $L^\star_6(i)$ for the item-level statistic and $\lambda^\star_6$ for the selector that ranks items by it (and, where reported, for the descriptive mean of $L^\star_6(i)$ over items). Neither is the classical $\lambda_6$ of \eqref{eq:lambda6_def} or an estimate of it. Neither the item-wise regression $R^2$ nor its benchmark-level average is, by itself, an estimate of the reliability of a selected subset. Reliability is evaluated separately in the population being measured.

\subsubsection{Construction and estimand}
\label{sec:lambda6_star_construction}

Fix a target item $i$. For each model $m\in\{1,\ldots,M\}$ and other item $j\neq i$, construct a long-form observation
\[
Y^{(i)}_{mj}=X_{mi},
\qquad
S_{mj}=X_{mj}.
\]
The target response is therefore repeated $I-1$ times within each model. Fit the unweighted least-squares specification
\begin{equation}
Y^{(i)}_{mj}
=
\alpha_i
+
S_{mj}\gamma^{(i)}_j
+
S_{mj}\delta^{(i)}_m
+
\eta^{(i)}_{mj}.
\label{eq:star_model}
\end{equation}
The other-item and model coefficients are \emph{varying slopes}, not ordinary group intercepts: both contributions vanish when $S_{mj}=0$.
% For example, the corresponding \texttt{fixest} formula is
% \begin{center}
% \verb|resp ~ 1 | itemx[[s]] + model[[s]]|
% \end{center}
% where double brackets specify slopes without the associated group intercepts. This distinction is essential. 
Adding ordinary model intercepts would fit the repeated target responses perfectly,
irrespective of their relationships with the other items.

Define
\begin{equation}
L^\star_6(i)
=
1-\frac{\operatorname{RSS}_i}{\operatorname{TSS}_i},
\qquad
\operatorname{TSS}_i
=
\sum_{m=1}^M\sum_{j\neq i}
\bigl(X_{mi}-\bar X_i\bigr)^2,
\label{eq:l6star_def}
\end{equation}
using the ordinary, centered, unadjusted $R^2$. Higher values are favored for item selection. A mean or trimmed mean of the item-wise values may additionally be reported as a descriptive benchmark-level summary $\lambda^\star_6$.

We exclude constant target items from the ranking, since their centered total sum of squares is zero. Such items may still be included as other-item predictors if this is part of the specified
benchmark universe.

\subsubsection{Exact equivalence to a closed-form computation}
\label{sec:lambda6_star_closed_form}

For binary responses, no iterative regression is required. Define the number of failures on items other than the target,
\begin{equation}
z_{mi}
=
\sum_{j\neq i}(1-X_{mj}),
\qquad
z_i=\sum_{m=1}^M z_{mi},
\label{eq:star_failure_counts}
\end{equation}
and let
\[
\pi_i=\frac{1}{M}\sum_{m=1}^M X_{mi}.
\]
Thus, $z_{mi}$ is the number of long-form observations for model $m$
on which both slope contributions are inactive.

\begin{proposition}[Closed-form residual sum of squares]
\label{prop:star_closed_form}
For complete binary data and the intercept-including specification
\eqref{eq:star_model}, if $z_i>0$, then
\begin{equation}
a_i
=
\frac{\sum_m z_{mi}X_{mi}}{z_i},
\qquad
\operatorname{RSS}_i
=
z_i a_i(1-a_i).
\label{eq:star_rss}
\end{equation}
If $z_i=0$, the minimum residual sum of squares is zero. Consequently,
for a nonconstant target item,
\begin{equation}
L^\star_6(i)
=
1-
\frac{z_i a_i(1-a_i)}
     {(I-1)M\pi_i(1-\pi_i)},
\label{eq:star_closed_r2}
\end{equation}
with a zero numerator when $z_i=0$.
\end{proposition}

\begin{proof}
Fix an arbitrary intercept $\alpha_i$. On an inactive observation,
$S_{mj}=0$, the fitted value must equal $\alpha_i$. Every fit therefore
has residual sum of squares at least
\[
\sum_m z_{mi}(X_{mi}-\alpha_i)^2.
\]
This lower bound is attainable: set
\[
\gamma^{(i)}_j=0,
\qquad
\delta^{(i)}_m=X_{mi}-\alpha_i.
\]
Every active observation then has fitted value $X_{mi}$ and zero
residual. Profiling out the slope coefficients gives the exact
criterion
\begin{equation}
\min_{\gamma^{(i)},\delta^{(i)}}
\sum_{m,j\neq i}
\left(
X_{mi}-\alpha_i
-X_{mj}\gamma^{(i)}_j
-X_{mj}\delta^{(i)}_m
\right)^2
=
\sum_m z_{mi}(X_{mi}-\alpha_i)^2.
\label{eq:star_profile}
\end{equation}
When $z_i>0$, its minimizer is the failure-weighted mean $a_i$.
Because $X_{mi}$ is binary, the minimized criterion is
$z_i a_i(1-a_i)$. When $z_i=0$, there are no inactive observations,
and all observations can be fitted exactly.

Finally, each target response occurs $I-1$ times in the long data, so
\[
\operatorname{TSS}_i
=
(I-1)\sum_m(X_{mi}-\pi_i)^2
=
(I-1)M\pi_i(1-\pi_i).
\]
Substitution proves \eqref{eq:star_closed_r2}.
\end{proof}

The proposition requires no independence assumptions across items or
models. It is an algebraic statement about least squares, not a
Gaussian likelihood argument. It also shows that, for this particular
repeated-response outcome, the other-item slopes cannot improve the
minimum RSS beyond what the model slopes already achieve.

An equivalent expression is useful for computation. Let
\[
A_i=\sum_m z_{mi}X_{mi},
\qquad
B_i=\sum_m z_{mi}(1-X_{mi}).
\]
Then $z_i=A_i+B_i$ and
\begin{equation}
\operatorname{RSS}_i
=
\begin{cases}
\dfrac{A_iB_i}{A_i+B_i}, & A_i+B_i>0,\\[6pt]
0, & A_i+B_i=0.
\end{cases}
\label{eq:star_rss_ab}
\end{equation}
This form avoids forming the undefined intermediate mean $a_i$ when
$z_i=0$.

All item statistics can be computed in $O(MI)$ operations. First
calculate each model's total failures,
\[
F_m=\sum_{j=1}^I(1-X_{mj}),
\]
and then use $z_{mi}=F_m-(1-X_{mi})$ to accumulate the required column
summaries. This avoids constructing $MI(I-1)$ long-form observations
across the $I$ regressions.

The closed form and a converged full regression must agree, up to
numerical precision, when they use the same observations, intercept,
slope-only terms, and unadjusted centered $R^2$. Weights, missing-data
deletion, different predictor sets, ordinary group intercepts, or
nonbinary activation scores change the problem and are not covered
by this equivalence.

\subsubsection{What is, and is not, resolved when $M\ll I$}
\label{sec:lambda6_star_geometry}

An unrestricted item-on-other-items regression can attain $R^2=1$
when the predictor matrix spans the centered target vector, a common
problem when $I$ is large relative to $M$. The slope-activated model
does not avoid this issue by creating additional independent
observations. The long-form rows repeat the same $M$ target responses;
they are a computational representation, not an enlarged sample of
models.

Instead, the construction imposes a particular restriction:
\emph{all inactive observations share one fitted value}. Its RSS is
therefore the remaining disagreement among those observations, as
shown in \eqref{eq:star_profile}. Increasing the number of other items
does not automatically eliminate that disagreement.

Nevertheless, perfect fits remain possible. For $z_i>0$ and a
nonconstant target,
\[
L^\star_6(i)=1
\quad\Longleftrightarrow\quad
A_iB_i=0.
\]
Thus, the statistic equals one when all target responses represented
among inactive observations are identical. This is a structural
property of the activation rule, not necessarily evidence of
near-perfect predictive relationships between distinct items.

The activated bipartite graph clarifies coefficient identification
but is not needed to compute the statistic. Restrict attention to
vertices incident to at least one active edge, and suppose this graph
has $C$ connected components. Conditional on an identified intercept,
the slope coefficients have one additive ambiguity per component:
adding a constant to the model slopes and subtracting it from the
other-item slopes leaves fitted values unchanged. Slopes for isolated
vertices have zero design columns and are unidentified.

If any inactive observations exist, their common fitted value
identifies the least-squares intercept. If every observation is
active, the intercept is additionally confounded with the slopes.
These coefficient ambiguities do not prevent identification of the
least-squares fitted values or RSS. In particular, graph connectivity
is not a prerequisite for \eqref{eq:star_closed_r2}.

Although the closed form eliminates numerical estimation error,
sampling uncertainty from a finite reference population remains.
Resampling reference models and repeating the entire ranking
procedure can assess selection stability; treating the replicated
long-form rows as independent would not.

\subsubsection{Interpretation as an asymmetric capability-alignment score}
\label{sec:lambda6_star_interpretation}

A useful interpretation follows by expressing the statistic in terms
of performance elsewhere on the benchmark. For target item $i$, define
\[
Q_{mi}=\frac{z_{mi}}{I-1},
\]
the fraction of other items failed by model $m$, and let
\[
q_{1i}
=
\mathbb{E}_{\mathrm{ref}}[Q_{mi}\mid X_{mi}=1],
\qquad
q_{0i}
=
\mathbb{E}_{\mathrm{ref}}[Q_{mi}\mid X_{mi}=0],
\]
where expectations are empirical averages over the reference models.
For a nonconstant target,
\[
A_i=M(I-1)\pi_iq_{1i},
\qquad
B_i=M(I-1)(1-\pi_i)q_{0i}.
\]
Whenever the mean failure fraction is positive, substitution gives
\begin{equation}
L^\star_6(i)
=
1-
\frac{q_{1i}q_{0i}}
{\pi_iq_{1i}+(1-\pi_i)q_{0i}}.
\label{eq:star_conditional_failures}
\end{equation}

On a benchmark with a substantial shared capability component,
models with small $Q_{mi}$ are broadly stronger. A small $q_{1i}$
therefore means that models solving the target tend to perform well
elsewhere. For a relatively difficult target, if
$\pi_iq_{1i}\ll(1-\pi_i)q_{0i}$, then
\[
L^\star_6(i)
\approx
1-\frac{q_{1i}}{1-\pi_i}
\approx
1-q_{1i}
\qquad\text{when }\pi_i\ll 1.
\]
In this regime, the ranking approximately rewards items whose rare
successes are concentrated among broadly capable reference models.
It can therefore identify \emph{difficult, capability-aligned} items,
rather than difficult items indiscriminately.

This interpretation has important qualifications. The statistic is
asymmetric in success and failure: successful other-item responses
activate a model-specific slope and can be fitted without residual
cost, whereas failures contribute to a common-intercept fit.
Recoding successes as failures generally changes the ranking.
Moreover, if $q_{1i}=q_{0i}=q>0$, then
\[
L^\star_6(i)=1-q,
\]
even though the target-success and target-failure groups have the same
mean failure rate elsewhere. Thus, this $R^2$ is not calibrated as a
conventional measure of item predictability or evidence against item
independence. High values can partly reflect the built-in flexibility
of the activated model.

Nor does the formula imply that every highly ranked item is difficult
or discriminating. Its usefulness for selection depends on the
empirical relationship between target success, overall capability,
and future item performance.

\subsubsection{Why positive distribution shift may improve subset reliability}
\label{sec:lambda6_star_shift}

We observe that selection by $L^\star_6(i)$ can improve reliability
for equal-budget subsets when the measured population contains
stronger models than the reference population, without a comparable
advantage when the two populations coincide. A plausible explanation
is \emph{prospective difficulty targeting}: the statistic can favor
items suited to the upper end of the reference population, which
subsequently become informative for a stronger population.

In the reference population, a difficult, capability-aligned item
may be solved by only a few strong models. Those models have few
failures elsewhere, giving small $q_{1i}$ and potentially high
$L^\star_6(i)$. Nevertheless, the item may provide little differentiation
among typical reference models because nearly all fail it. After
a positive capability shift, the same item may become partially
solvable and distinguish models throughout the new population.
Meanwhile, items well targeted to the reference population may
approach a ceiling.

The relevant mechanism is not difficulty alone. An item that remains
unsolvable, or whose successes are idiosyncratic, need not become a
useful measurement item. The proposed advantage requires that the
upper-tail success pattern in the reference population anticipate
stable performance differences in the future population.

\paragraph{Generalizability-theory interpretation.}
% Consider a standard crossed model-by-item decomposition for a measured
% population $\mathcal P$ and an item universe $\mathcal U$:
% \begin{equation}
% X_{mi}
% =
% \mu+M_m+I_i+R_{mi},
% \label{eq:star_gtheory}
% \end{equation}
% with variance components
% $\sigma_M^2$, $\sigma_I^2$, and $\sigma_R^2$. With one observation per
% model--item cell, $R_{mi}$ combines model-by-item interaction and
% unseparated residual error. Under the usual random-facet assumptions,
% the relative generalizability coefficient for an average of $k$
% items is
% \begin{equation}
% E\rho^2(k;\mathcal P,\mathcal U)
% =
% \frac{\sigma_M^2}
% {\sigma_M^2+\sigma_R^2/k}.
% \label{eq:star_relative_g}
% \end{equation}
% For absolute decisions, the corresponding dependability coefficient
% also includes item main-effect variance:
% \begin{equation}
% \Phi(k;\mathcal P,\mathcal U)
% =
% \frac{\sigma_M^2}
% {\sigma_M^2+(\sigma_I^2+\sigma_R^2)/k}.
% \label{eq:star_absolute_g}
% \end{equation}
% These expressions refer to the standard random-item design; other
% facet structures and fixed-item interpretations require the
% corresponding D-study error terms.
At equal budget $n$ from \eqref{eq:g_rel}, improved relative reliability requires a smaller
ratio $\sigma_R^2/\sigma_M^2$, not merely greater response variance or
higher item difficulty. A suitably targeted subset can preserve
systematic between-model differences while limiting
model-by-item-specific variation. By contrast, a ceiling-saturated
subset may compress stable score differences until the remaining
variation consists disproportionately of isolated errors and
item-specific strengths.

A positive shift therefore helps only if it moves the selected items
into a regime where their response variation tracks reproducible
differences among the measured models. Greater marginal item variance
alone is insufficient: noisy responses can increase
$\sigma_R^2$ without increasing $\sigma_M^2$. Likewise, a change in
mean item difficulty does not directly improve the relative
coefficient, because the item main effect is absent from
\eqref{eq:g_rel}. The benefit must operate through the
population- and subset-specific variance components.

\paragraph{Why the advantage may be absent without a shift.}
The selection statistic and the generalizability coefficient optimize
different quantities. A high $L^\star_6(i)$ can arise for an item with
almost no variation in the reference population, provided its few
successful models rarely fail elsewhere. Such an item need not
improve reference-population reliability. Competing selection methods
may already choose items well matched to that population.

After improvement, the selected difficult items may leave their
floor while competing items approach their ceiling. This changes
their relative contribution to reliable model differentiation.
The absence of an in-population advantage is therefore compatible
with an out-of-population advantage, although neither outcome follows
from the closed-form identity alone.

\paragraph{Conditions and limits.}
The explanation is most plausible when future development preserves
enough of the reference population's capability ordering and item
difficulty structure that its strongest models preview future
performance. It may fail under domain-specific improvements,
reversals in item difficulty, contamination, or changes in the
capabilities emphasized by the benchmark. A shift that is too small
may leave selected items at floor; a sufficiently large shift may
put them at ceiling as well. Items failed by every reference model
have undefined $R^2$ and cannot be identified as promising future
items by this method alone.

Importantly, an increase in average capability does not guarantee an
increase in reliability. A more homogeneous future population may
have smaller $\sigma_M^2$, even if its mean score is much higher.
The relevant empirical claim is therefore an advantage over
alternative subsets evaluated on the \emph{same} future population
at the \emph{same} budget, rather than a necessary increase in
reliability across populations.

\subsubsection{Empirical checks and scope of interpretation}
\label{sec:lambda6_star_validation}

Several analyses can distinguish prospective targeting from other
explanations of the observed advantage:
\begin{enumerate}
    \item Compare selected and competing subsets on reference
    difficulty and on $q_{1i}$. The proposed mechanism predicts that
    selected difficult items are disproportionately solved by
    broadly successful reference models.
    \item Track item success rates into the measured population.
    Selected items should move away from floor while competing
    subsets exhibit more ceiling saturation.
    \item Compare against difficulty-matched subsets. If the advantage
    disappears, difficulty targeting may explain most of the gain;
    persistence would support an additional role for capability
    alignment or other item characteristics.
    \item Report the G-theory variance components, not only their
    resulting coefficients. For relative reliability, the predicted
    improvement is a reduction in
    $\sigma_R^2/\sigma_M^2$; for absolute reliability, item variance
    also matters.
    \item Assess ranking and reliability stability across resampled
    reference populations and held-out model families or development
    periods. Uncertainty assessment should account for the item
    selection step.
\end{enumerate}

Finally, selection can change the effective item universe and hence
the construct represented by a subset. Higher internal
generalizability need not imply better coverage of the full benchmark
or more accurate estimation of its total score: a narrow set of
mutually consistent items can be highly reliable while omitting
important capabilities. Reliability comparisons should therefore be
accompanied by checks of content coverage and agreement with the
intended full-benchmark estimand.

In summary, the closed form establishes exactly what the
slope-activated regression measures. Its potential advantage under
positive distribution shift is a separate, testable measurement
hypothesis: upper-tail capability alignment in a weaker reference
population can identify items that later provide a favorable balance
of systematic model variation and generalization error.

\subsection{Computing the selection criteria}
\label{app:computation}

For binary responses, $L^\star_6(i)$, Loevinger's $H_i$ and the
attenuation-adjusted squared item--rest statistic $\varrho_i$
(App.~\ref{sec:itemcorrs}) have exact closed forms,
so scoring all $I$ items costs $O(MI)$ in total. For $L^\star_6(i)$, the
slope-activated regression of item $i$ on the other items is saturated on the
activated cells ($S_{mj}=1$), where $\delta_m = X_{mi}-\alpha_i$ fits exactly.
Only the cells a model fails leave a residual, and the intercept alone fits
them. With $\pi_i$ the pass rate of item $i$ (as in Section~\ref{sec:lambda6_star_closed_form}) and $z_{mi}$ the number of other
items that model $m$ fails,
\begin{equation}
  L^\star_6(i) \;=\; 1-\frac{\bigl(\sum_m z_{mi}\bigr)\,\hat\alpha_i(1-\hat\alpha_i)}{(I-1)\,M\,\pi_i(1-\pi_i)},
  \qquad
  \hat\alpha_i=\frac{\sum_m z_{mi}X_{mi}}{\sum_m z_{mi}} .
\end{equation}
$H_i$ needs only $\operatorname{Cov}(X_i,\,T-X_i)$ and
$\sum_{j\neq i}\min(\pi_i,\pi_j)$, where $T$ is a model's total score. The second
sum follows from the sorted pass rates. $\varrho_i$ follows from the item
variances, $\operatorname{Var}(T)$ and $\operatorname{Cov}(X_i,T)$. The closed forms reproduce the per-item fixed-effects
regression (\texttt{fixest}), \texttt{mokken::coefH}, and
$\texttt{r.drop}^2/\texttt{alpha.drop\$raw\_alpha}$ from \texttt{psych::alpha}
to within $3\times10^{-12}$ (\texttt{psych} on a 500-item AirBench subset, since it is infeasible on the full set); the last comparison is also a unit test in the released code. Every criterion is therefore computed once, exactly, on the
full item set of the reference population, and the bootstrap over item subsets
used in earlier versions is no longer needed. Earlier drafts instead used
\texttt{psych}'s \texttt{r.cor}, an item--total correlation corrected with
squared multiple correlations, which are not identified when $M<I$, as on
every benchmark here. On the 16 benchmarks
where both can be computed, the two orderings have a median Spearman
correlation of 0.98, but they diverge on MuSR ($\rho=0.78$) and GPQA
($\rho=-0.05$). The shift-selection results in Table~\ref{tab:shift-selection}
and Figures~\ref{fig:fig1bshift-appendix-CtoB-full-grel}--\ref{fig:fig1bshift-appendix-KtoF-full-kendall}
use $\varrho_i$; figure legends label it ``Corrected Interitem Corr.''

\begin{table}[t]
  \centering
  \caption{Wall-clock time in seconds to score every item of a benchmark,
  using one CPU core and the bottom 50\% of models as the reference
  population. AIR-Bench 2024 (21 models, 4{,}284 items with nonzero
  variance) has the most items per model. \emph{Package} is the implementation
  used in earlier versions of this paper: one \texttt{fixest} regression per
  item for $L^\star_6(i)$, \texttt{mokken::coefH} for $H_i$ and
  \texttt{psych::alpha} for $\varrho_i$. The last two columns cover all 18
  benchmarks.}
  \label{tab:computational-cost}
  \small
  \begin{tabular}{@{}lrrrr@{}}
    \toprule
    & \multicolumn{2}{c}{AIR-Bench 2024} & \multicolumn{2}{c}{All 18 benchmarks} \\
    \cmidrule(lr){2-3}\cmidrule(l){4-5}
    \textbf{Criterion} & \textbf{Package} & \textbf{Closed form} & \textbf{Median} & \textbf{Total} \\
    \midrule
    $\lambda^\star_6$                  & 80.8 & 0.0036 & 0.0024 & 0.11 \\
    Loevinger's $H_i$                  & 1.8 & 0.0012 & 0.00079 & 0.035 \\
    Adj.\ item--rest $r^2$ ($\varrho_i$) & 5--8 days$^{\dagger}$ & 0.00084 & 0.00078 & 0.041 \\
    2PL discrimination$^{*}$           & \multicolumn{2}{c}{5.5$^{\ddagger}$} & 33 & 818 \\
    \bottomrule
  \end{tabular}
  \vspace{2pt}
  \\ \raggedright \footnotesize $^{*}$Fitted with \texttt{mirt} in both
  versions. $^{\dagger}$Extrapolated: \texttt{psych::alpha} took 186~s on a
  500-item subset, and its cost grows roughly as $I^{3.6}$--$I^{3.9}$ because
  it refits $\alpha$, including a matrix inversion, for every dropped item.
  $^{\ddagger}$Stopped after one EM cycle with a non-finite log-likelihood
  (see text).
\end{table}

The 2PL is the only criterion that needs iterative estimation. We fit it with
\texttt{mirt} (EM with SQUAREM acceleration, at most 2{,}000 cycles,
$\theta\in[-9,9]$). It takes a median of 33~s per benchmark and 818~s for all
18, but on the full item set it rarely yields a usable fit. On all nine
benchmarks with 1{,}000 or more items, the marginal log-likelihood is
non-finite. On four of these (AIR-Bench 2024, BBH, LegalBench and MMLU-Pro) it
is non-finite from the first cycle, so every discrimination stays at its
starting value and the resulting order is arbitrary. Of the nine smaller
benchmarks, the fit converges only on MuSR and stops at the 2{,}000-cycle cap
on the other eight. With the bottom 90\% or all but the top ten as reference,
the large benchmarks fail in the same way, and three of the nine smaller ones
converge. Times for fits that did not converge are therefore lower bounds on
the cost of a usable 2PL ordering.

Scoring items is therefore negligible next to evaluating models. The cost that
item selection reduces is inference: every retained item still needs one query
per evaluated model. A $\lambda^\star_6$-informed subset that matches
full-benchmark rank reliability with a fraction of the items
(Fig.~\ref{fig:gcoeff_items_allbenchmarks}) cuts that cost in proportion. On
large benchmarks, where $M \ll I$, $\lambda^\star_6$'s practical advantage over
the 2PL is that it is exact and needs no iterative fit, more than that it is
fast.
All times are from an Apple M1 Max (64 GB RAM, Darwin 25.6.0) running R
4.4.1 on a single core with no GPU. Closed-form times are means over repeated
calls.

% \subsection{Computational Speed} 
% We further provide an empirical estimation and comparison of $\lambda_6^\bigstar$ and $\lambda_6$ for all benchmarks referenced in this paper in Fig.~\ref{fig:airbench}. In particular, we test on the benchmark in our dataset with the greatest $M\ll I$ disparity, AirBench, as found on HELM \citep{liang_holistic_2023}, which is an estimation for 3758 items with nonzero variance across 21 models in the training set. For this setup, we provide runtime details: 3579.66 sec elapsed on an Apple M1 Max with 64 GB of RAM, Darwin Kernel Version 25.2.0. 

\begin{figure}[h!]
    \centering
    \includegraphics[width=0.95\linewidth]{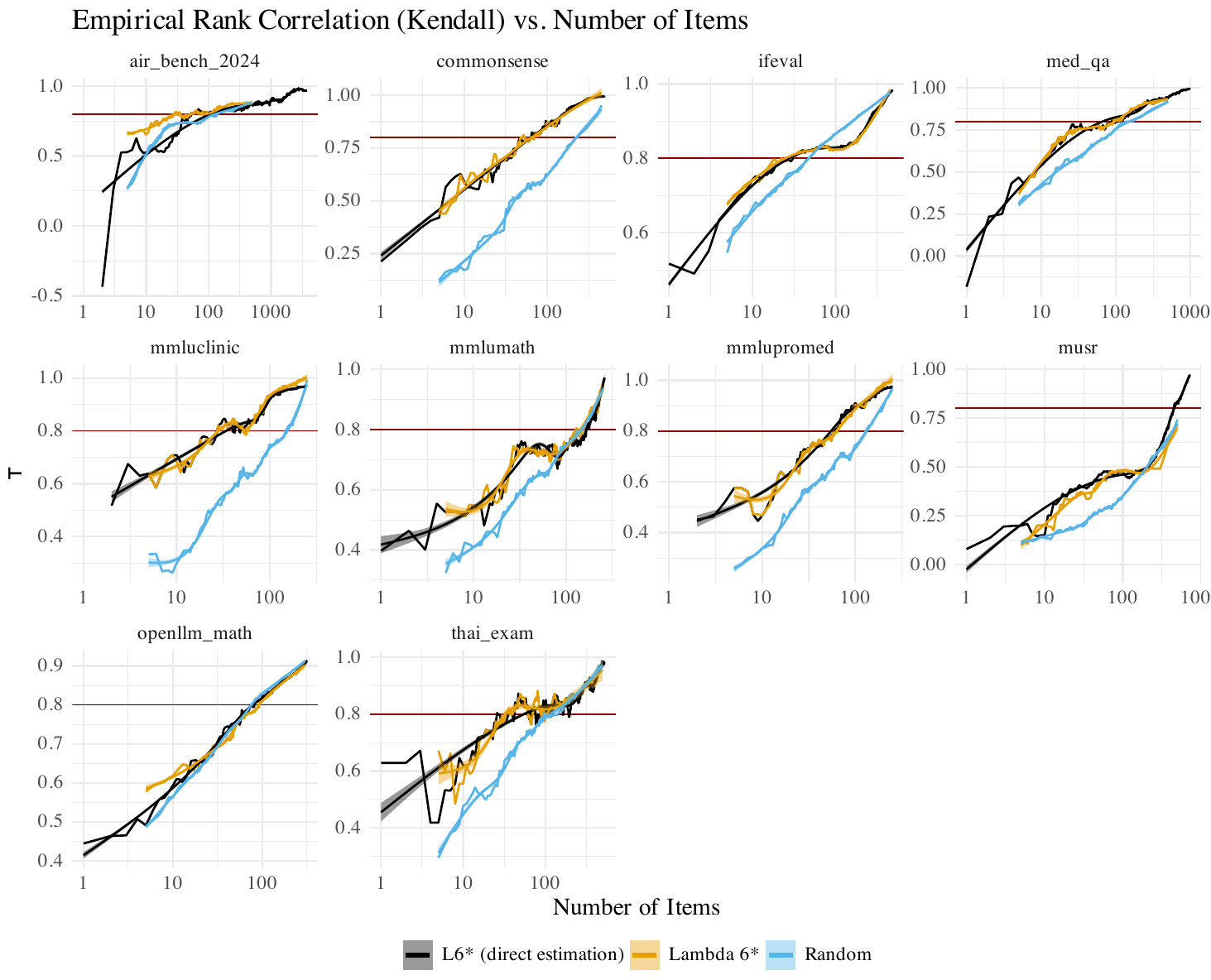}
% REVIEW E031: Correct a spelling error in the caption.
% REVIEW E032: Restore the selector subscript and superscript in the caption.
    \caption{Rank Concordance for $\lambda_6^\star$ with and without bootstrapping on the test distribution.}
    \label{fig:airbench}
\end{figure}

We display the compared bootstrapping results with respect to rank concordance in Figure~\ref{fig:airbench}. These results confirm the equivalence of the aggregation methods and analytic methods.

% and provide validity to our aggregation methods via bootstrapping and illustrate that performance does not suffer from this estimation procedure.

% REVIEW R03: Section H.3 is the authoritative definition; remove the communality/reliability-estimator interpretation.
\subsection{Interpretation: what $L_6^\star(i)$ measures and what it does not}
\label{sec:interpretation_l6star}

% \paragraph{Not a communality or reliability estimate.}
% Section~\ref{sec:lambda6_star} defines $L^\star_6(i)$ exactly. It is the
% centered $R^2$ of a slope-activated specification that changes the
% regression target, so it should not be read as an estimate of the
% classical squared multiple correlation \eqref{eq:smc_def}, of the
% communality of item $i$, or of $\lambda_6$. Section~\ref{sec:lambda6_star_interpretation}
% gives direct counterexamples to such readings: $L^\star_6(i)=1$
% whenever $A_iB_i=0$, and $L^\star_6(i)=1-q$ even when target success
% carries no information about failure rates elsewhere
% ($q_{1i}=q_{0i}=q$). Nor does $L^\star_6(i)$ recover the model variance
% $\sigma_M^2$. What the statistic does reflect is shown by
% \eqref{eq:star_conditional_failures}: for difficult items it rewards
% targets whose rare successes are concentrated among models that fail
% few other items.

\paragraph{Use as a selection and diagnostic score.}
We use $L^\star_6(i)$ only to order items for selection. Whether that
ordering is useful is an empirical question, answered by re-estimating
$G$ and $\Phi$ for the selected subset in the measured population and
by its rank agreement with the full benchmark
(App.~\ref{app:shift-selection}). Plotting $L^\star_6(i)$ against
difficulty in reference and measured populations can be a useful
descriptive check of which items the selector favors, but changes in
$L^\star_6$ across populations are not by themselves evidence of a
change in reliability; reliability claims rest on the re-estimated
variance components.

\subsection{Background: classical communality and signal-to-noise under a one-factor model}
\label{sec:r2_tracks_snr}

For context, we record why classical communality and SNR-type
reliability tend to move together under a one-factor model. The result
concerns the population SMC \eqref{eq:smc_def}; it does not apply to
$L^\star_6(i)$, for which no comparable link is established here.

\begin{theorem}[One-factor model: dependence of the SMC on loading and noise]
\label{thm:monotone_r2_snr}
Suppose $I\geq 2$ items follow the one-factor model
$X_{mi} = \ell_i Z_m + \varepsilon_{mi}$, with
$\mathbb{E}[Z_m]=0$, $\mathrm{Var}(Z_m)=1$,
$\mathbb{E}[\varepsilon_{mi}]=0$, $\mathrm{Var}(\varepsilon_{mi})=\psi_i$,
and $\varepsilon_{mi}$ independent across $i$ and of $Z_m$. Assume
$\psi_j>0$ for every $j\neq i$ and $\ell_j\neq0$ for at least one
$j\neq i$. Define
\[
c_i=\ell_{-i}^\top\Sigma_{-i,-i}^{-1}\ell_{-i}
=\frac{s_i}{1+s_i},
\qquad
s_i=\sum_{j\neq i}\frac{\ell_j^2}{\psi_j}>0,
\]
which does not depend on $(\ell_i,\psi_i)$ and lies in $(0,1)$. If
$\ell_i^2+\psi_i>0$, then
\begin{equation}
R^2_{i\mid -i}=c_i\,\frac{\ell_i^2}{\ell_i^2+\psi_i}.
\label{eq:smc_onefactor}
\end{equation}
Consequently, $R^2_{i\mid -i}$ is strictly decreasing in $\psi_i$ when
$\ell_i\neq0$ (and identically zero when $\ell_i=0$), and strictly
increasing in $\ell_i^2$ when $\psi_i>0$ (and constant, equal to $c_i$,
for $\ell_i\neq0$ when $\psi_i=0$). For homogeneous loadings and noise,
$\ell_j\equiv\ell\neq0$ and $\psi_j\equiv\psi>0$, with $t=\psi/\ell^2$,
\[
R^2_{i\mid -i}=\frac{I-1}{(1+t)(I-1+t)},
\]
which is strictly decreasing in $t$, an inverse per-item SNR.
\end{theorem}

\begin{proof}
The covariance matrix is $\Sigma=\ell\ell^\top+\Psi$ with
$\Psi=\mathrm{diag}(\psi_1,\ldots,\psi_I)$. Because $\psi_j>0$ for
$j\neq i$, $\Sigma_{-i,-i}=\ell_{-i}\ell_{-i}^\top+\Psi_{-i}$ is positive
definite and invertible. The population projection of $X_i$ on
$X_{-i}$ gives
$R^2_{i\mid -i}=\Sigma_{i,-i}\Sigma_{-i,-i}^{-1}\Sigma_{-i,i}/\Sigma_{ii}$
with $\Sigma_{-i,i}=\ell_i\ell_{-i}$ and $\Sigma_{ii}=\ell_i^2+\psi_i$,
which is \eqref{eq:smc_onefactor}. By the Sherman--Morrison formula,
$\ell_{-i}^\top\Sigma_{-i,-i}^{-1}\ell_{-i}=s_i-s_i^2/(1+s_i)=s_i/(1+s_i)$.
The monotonicity statements follow from the factor
$\ell_i^2/(\ell_i^2+\psi_i)$, and the homogeneous case from
$s_i=(I-1)/t$ and $\ell^2/(\ell^2+\psi)=1/(1+t)$.
\end{proof}

Theorem~\ref{thm:monotone_r2_snr} is background on classical
communality only. It explains why item-level explained variance and
SNR-based reliability \eqref{eq:snr_rel} respond in the same direction
to added idiosyncratic noise under an idealized one-factor model; it is
not a justification for interpreting $L^\star_6(i)$ as a communality.

\subsection{Summary of the contribution}
\label{sec:unique_contribution_summary}

We introduce a success-activated item-selection score, $L^\star_6(i)$,
with an exact $O(MI)$ computation for complete binary responses
(Proposition~\ref{prop:star_closed_form}). It changes the classical
$\lambda_6$ estimand, and its usefulness is assessed by held-out subset
reliability and rank agreement. Specifically:
\begin{itemize}
\item \textbf{Classical problem:} unrestricted in-sample estimates of
the item SMC (and thus of $\lambda_6$) are saturated when $M$ is small
relative to $I$, and out-of-sample estimation of the population SMC is
imprecise (Section~\ref{sec:lambda6_background}).
\item \textbf{Our construction:} a slope-activated regression whose
minimum RSS has the closed form \eqref{eq:star_rss}. Its least-squares
fitted values and RSS are identified whether or not the activated
bipartite graph is connected; connectivity matters only for the
interpretation of the individual slope coefficients
(Section~\ref{sec:lambda6_star_geometry}).
\item \textbf{Practical use:} ordering items for selection when items
are scored on a weaker reference population and applied to stronger
models, with reliability re-estimated on the measured population
(App.~\ref{app:shift-selection}). The item statistic $L^\star_6(i)$,
its descriptive mean over items, and classical $\lambda_6$ are distinct
quantities and should not be compared as if they estimated the same
target.
\end{itemize}

\subsection{Comparison to other potential item-level reliability and selection metrics}\label{app:lambda-star-comparison}

In this section, we compare $\lambda_6^\star$ to alternative item-level reliability metrics commonly used in the testing and psychometrics literature. Our goal is to situate $\lambda_6^\star$ within this broader methodological landscape and to assess how its behavior differs empirically across the benchmarks considered in this study.
Consistent with the results presented in the main text, we find that $\lambda_6^\star$ enables more sample-efficient benchmarking, often achieving higher model-ranking reliability at fixed item budgets relative to competing metrics. However, we do not claim that $\lambda_6^\star$ constitutes a universally optimal item-selection criterion. The optimality of any item-level reliability metric is inherently benchmark-dependent and may vary as a function of properties such as construct validity, latent dimensionality, item heterogeneity, and the overall signal-to-noise ratio of the benchmark. In particular, when the total between-model variance is limited (e.g., under ceiling effects or strong population compression) different selection criteria may induce different trade-offs between shared signal amplification and idiosyncratic noise retention.

A comprehensive theoretical analysis of optimal item-level selection under varying variance structures and distribution shifts lies beyond the scope of this work and is left for future research. In the remainder of this section, we (i) define the comparison metrics included in our study and (ii) provide an empirical overview of how resulting benchmark-level reliability differs across metrics for the evaluated benchmark suite in Figures~\ref{fig:fig1bshift-appendix-CtoB-full-grel}, \ref{fig:fig1bshift-appendix-JtoE-full-grel}, and \ref{fig:fig1bshift-appendix-KtoF-full-grel}.

\subsubsection{2PL item response discrimination modeling}\label{app:irt}
To obtain model-based (IRT) item diagnostics, we fit a two-parameter logistic (2PL) model on a training set of models and evaluate information and conditional reliability on a held-out set, ensuring that item diagnostics reflect generalization rather than overfitting to a particular sample of models.
% \paragraph{2PL model Item discrimination}
For binary-scored items, let $\theta_m\in\mathbb{R}$ denote the latent capability of model $m$. Each item $i$ has discrimination $a_i>0$ and difficulty $b_i\in\mathbb{R}$. The 2PL likelihood is
\[
\Pr(Y_{mi}=1\mid \theta_m)=\sigma\!\big(a_i(\theta_m-b_i)\big), 
\sigma(x)={(1+e^{-x})}^{-1} % \sigma(x)=\frac{1}{1+e^{-x}}
\]
We estimate $\{a_i,b_i\}_{i=1}^I$ on the training set (with standard regularization/priors as appropriate for identifiability), then treat the fitted item parameters as fixed when analyzing held-out models. The discrimination parameter $a_i$ quantifies how rapidly the success probability changes with capability:
\[
\frac{\partial}{\partial \theta}\Pr(Y_{mi}=1\mid\theta)= a_i\,\sigma\!\big(a_i(\theta-b_i)\big)\big(1-\sigma\!\big(a_i(\theta-b_i)\big)\big)
\]
Larger $a_i$ implies that the item more sharply separates models of slightly different capability near $\theta\approx b_i$, and typically increases the item’s contribution to measurement precision.

\subsubsection{Loevinger's H Coefficient}

Loevinger's $H$ coefficient is the standard scalability coefficient in nonparametric (Mokken) scale analysis \citep{loevinger_systematic_1947,sijtsma_introduction_2002}. $H=1$ indicates no Guttman errors, $H=0$ corresponds to the number of errors expected if items were independent, and negative values indicate more errors than that reference; $H$ is therefore not bounded below by zero.

At the item-pair level, the scalability coefficient can be formulated as:
$H_{ij} = 1 - \frac{F_{ij}}{E_{ij}}$
where $F_{ij}$ represents the observed frequency of Guttman errors between items $i$ and $j$, and $E_{ij}$ denotes the expected frequency under independence \citep{sijtsma_introduction_2002}. For binary items ordered by marginal endorsement (pass) rate, a Guttman error is success on the harder item combined with failure on the easier one. $H_{ij}$ thus compares observed errors with those expected under independence. Individual Guttman errors are compatible with a stochastic monotone homogeneity model, which permits response errors; observing a reversal does not by itself demonstrate a violation of monotonicity, and testing model assumptions requires dedicated checks \citep{mokken_theory_2011,van2007mokken}.

The item-level scalability coefficient aggregates across all item pairs:

$$H_i = \frac{\sum_{j \neq i} \text{Cov}(X_i, X_j)}{\sum_{j \neq i} \text{Cov}_{\max}(X_i, X_j)}$$

where $\text{Cov}_{\max}(X_i, X_j)$ represents the maximum possible covariance between items $i$ and $j$ given their marginal distributions; like $H$, $H_i$ can be negative. \citet{sijtsma_introduction_2002} extended Loevinger's framework by proposing standardized versions of scalability coefficients, implemented in the \texttt{R} package \texttt{mokken} \citep{van2007mokken}.

\subsubsection{Attenuation-adjusted squared item--rest statistic}\label{sec:itemcorrs}
For item $i$ let $R_{(i)m}=\sum_{j\neq i}Y_{mj}$ be model $m$'s rest score,
and let $r^{\mathrm{drop}}_i=\mathrm{Cor}(Y_{\cdot i},R_{(i)})$ be the
item--rest (corrected item--total) correlation, which is
\texttt{psych}'s \texttt{r.drop}. Let $\alpha_{(i)}$ be Cronbach's
alpha \citep{sijtsma_use_2009} of the remaining $I-1$ items,
\begin{equation}
    \alpha_{(i)} = \frac{I-1}{I-2} \left( 1 - \frac{\sum_{j\ne i} \sigma^2_{Y_j}}{\sigma^2_{R_{(i)}}} \right).
\end{equation}
Following the attenuation logic and item reliability formation of \citet{zijlmans_methods_2018}, the
comparator is
\begin{equation}
    \varrho_i = \frac{\bigl(r^{\mathrm{drop}}_i\bigr)^2}{\alpha_{(i)}}.
\label{eq:item-corr}
\end{equation}
$\varrho_i$ is not a correlation: it is a squared item--rest
correlation divided by the rest-score alpha, and we refer to it as the
\emph{attenuation-adjusted squared item--rest statistic} (``adj.\
item--rest $r^2$'' in tables). Variances and covariances use divisor
$M-1$ over the reference models. $\varrho_i$ is set to undefined, and
the item is ranked last, when $\alpha_{(i)}\leq0$ or when the result
is not finite (for example, a zero-variance item or rest score); values
are not clipped and can exceed one. The sign of $r^{\mathrm{drop}}_i$
is discarded. The implementation reproduces
$\texttt{r.drop}^2/\texttt{alpha.drop\$raw\_alpha}$ from
\texttt{psych::alpha} (App.~\ref{app:computation}). It differs from
\texttt{psych}'s \texttt{r.cor}, which corrects the item--total
correlation using squared multiple correlations.

% \subsubsection{Interpretation}
% Across all metrics, our guiding principle is that no single index fully characterizes item quality. We therefore aggregate evidence from (i) association-based indices (item--rest, inter-item), (ii) internal-consistency contributions (Guttman $\lambda_6$ residual variance), (iii) IRT-based discrimination and held-out information (precision as a function of capability), (iv) variance-component reliability (generalizability/dependability), and (v) residualized fixed-effect idiosyncrasy. Items that are simultaneously weak on association, low on discrimination/information, and high on residualized unexplained variance are prioritized for revision, down-weighting, or replacement, while items that are difficult but high-information near the frontier are flagged as especially valuable for measuring advanced model capability.

\subsubsection{$\lambda^\star_6$ and extant metrics for item reliability and selection}
% Across all metrics, our guiding principle is that no single index fully characterizes item quality. $\lambda^\star_6$ is not the only reasonable item-selection criterion,
% and it is worth being explicit about why it is not simply redundant with
% established alternatives. Classical CTT discrimination indices rank
% items by their correlation with total score, which is informative but
% not the quantity that governs rank concordance under our SNR mapping
% \eqref{eq:snr_def}; 2PL-IRT discrimination targets a related notion of
% information but requires estimating item difficulty and discrimination
% parameters under a parametric latent-trait model, which is itself
% ill-posed in the $M \ll I$ regime that motivates $\lambda^\star_6$ in
% the first place. % (App.~\ref{app:lambda_star}). 
% $\lambda^\star_6$ is instead derived to respond monotonically to the ratio of shared model
% signal to idiosyncratic noise that ~\eqref{eq:snr_def} identifies as the
% determinant of leaderboard stability, while remaining estimable without
% redefining the estimand. %(Prop.~\ref{prop:ident_connect}). 
% Empirically
% (App.~\ref{app:shift-selection}), this translates into
% $\lambda^\star_6$ being consistently top-tier---though not
% universally dominant---against 2PL discrimination, Loevinger's $H_i$,
% and attenuation-corrected inter-item correlation across our 18-benchmark
% panel.
Beyond item selection, our results speak to what makes an item good for
measurement in the first place. First, a good item contributes to the
shared model signal that the instrument is trying to isolate: an item
that is informative in isolation but idiosyncratic relative to the rest
of the benchmark contributes disproportionately to

$\sigma_R^2$ rather than to $\sigma_M^2$, and so degrades rather
than improves ranking reliability (Eq.~\ref{eq:snr_def}). Second, an item's
contribution is population-conditional, not fixed: because
$\sigma_M^2(\mathcal{M})$ and the item-response function move with the
evaluated population (Sec.~\ref{sec:methodology-shift},
App.~\ref{app:irt}), an item informative for an earlier model
cohort can carry near-zero information for a more capable one, so item
difficulty and discrimination should be periodically re-estimated on
the target cohort rather than treated as fixed properties of the
benchmark. Third, reliability is necessary but not sufficient for
validity: a highly reliable item set can still measure a narrow or
misaligned construct, so item-selection procedures like ours should be
understood as protecting against unreliability, not as a substitute for
substantive validity arguments about what the benchmark measures
(App.~\ref{app:impact}). We view quantifying how an item's shared-signal
contribution relates to its construct validity as an open and important
direction for future work.

\subsubsection{Residualized mean-item metric for aggregated bootstraps}
For increased stability for metrics whose estimates become unstable in the $M \ll I$ regime (e.g., 2PL), for Figure \ref{fig:gcoeff_items_allbenchmarks}, we compute the above item-wise fixed-effect metrics under bootstrap resampling of the observation table to quantify their stability. Let $b\in\{1,\dots,B\}$ index bootstrap samples, and let $Z_{ib}$ denote an aggregated item metric of interest (e.g., $R^2_i$, residual energy, or a composite) computed in bootstrap $b$. Because $Z_{ib}$ can be mechanically affected by design properties (how many models/items/observations appear in the bootstrap), we residualize these effects using:
\[
Z_{ib} = \kappa + \mathbf{x}_{ib}^\top \psi + w_b + \epsilon_{ib},
\quad w_b\sim\mathcal{N}(0,\sigma^2_w),
\]
where $\mathbf{x}_{ib}$ includes (i) number of models, (ii) number of items, and (iii) total observations in bootstrap $b$ (and, when relevant, item-specific counts within $b$). The residualized item metric is
\[
\widetilde{Z}_{ib} = Z_{ib} - \hat\kappa - \mathbf{x}_{ib}^\top \hat\psi - \hat w_b,
\]

using the observed design vector $\mathbf{x}_{ib}$. Let $\mathcal{B}_i$
be the bootstraps in which item $i$ appears and its metric is defined
(items that are constant in a bootstrap, or whose metric is otherwise
undefined, are omitted from that bootstrap), and $B_i=|\mathcal{B}_i|$.
We report
\[
\widetilde{Z}_i=\hat\kappa+\frac{1}{B_i}\sum_{b\in\mathcal{B}_i}\widetilde{Z}_{ib}
\]
as a design-adjusted item metric. Adding $\hat\kappa$ once has no effect
on the ordering of items and only recenters the metric. Each available
bootstrap receives equal weight, so items that appear in fewer
bootstraps have noisier averages. Under the specified linear adjustment,
this step removes the linear association of the metric with the
recorded design counts and with bootstrap-level shifts; it does not by
itself correct other consequences of missingness or of item-dependent
bootstrap composition.

\input{apx/equations/aggregated_metric_equations}

%% file: apx/equations/aggregated_metric_equations.tex
\subsection{Evidence for $\lambda^{\star}_6$ item selection under positive capability shift}
\label{app:shift-selection}

We show that at a budget of 10\% of each benchmark's items, $\lambda^{\star}_6$ is the most consistent criterion (Table~\ref{tab:shift-selection}). It beats random selection on relative and absolute reliability in 46 of 51 cells, and on Kendall's $\tau$ with the full-benchmark ranking in 27, more than any other criterion. It lifts the median $G$ of the top 50\% from .74 to .91 and of the top ten from .31 to .80. It also improves all three outcomes at once in more cells than any other criterion (22), and it has the most cells with no outcome more than 0.10 below random (35). Raw difficulty gives larger median gains in
$G$ and $\Phi$ ($+$.28 and $+$.32, against $+$.22 and $+$.23), but does not
improve rank concordance (median $\Delta\tau=-.01$). Criteria that reward
discrimination among the scoring models transfer poorly. 2PL discrimination,
the attenuation-adjusted squared item--rest statistic and Loevinger's $H_i$ beat random on $\tau$ in only
4--12 cells, and in 15--27 of 153 outcome cells they select items that every
higher-scoring model answers identically.

\paragraph{Design.}
Each shift scores items on a reference population of lower-scoring models and
measures the selected items on a disjoint population of higher-scoring models:
\begin{itemize}[nosep]
  \item bottom 50\% $\to$ top 50\%;
  \item bottom 90\% $\to$ top 10\%;
  \item all but the 10 highest-scoring models $\to$ those 10 (not top n=10 $\to$ top n=10).
\end{itemize}
Each of the five criteria orders a benchmark's items using the reference
models only. We then take the first $n_{10}=\operatorname{round}(0.1N)$ items,
where $N$ is the benchmark's length; $n_{10}$ ranges from 25 to 1{,}203 items.
On these items we re-estimate the variance components in the measured
population and report three outcomes:
\begin{itemize}[nosep]
  \item relative reliability $G$;
  \item absolute reliability $\Phi$;
  \item Kendall's $\tau$ between the measured models' scores on the selected
        items and on the full benchmark.
\end{itemize}
The baseline is random order, averaged over 10 seeded orders at the same
$n_{10}$.

The comparison covers the 18 main benchmarks under bottom 50\% $\to$ top 50\% and
all but the top $n=10$ models $\to$ the top $n=10$, and 15 under bottom 90\% $\to$ top 10\%: AIR-Bench 2024, BBQ and Thai Exam are
excluded because their top 10\% has only 4 models. That gives 51
benchmark--shift cells and 153 outcome cells per criterion.

Sometimes every measured model answers a criterion's selected items
identically, so the items carry no information about the measured models and
the variance decomposition has no regular fit. We count such a cell as not
beating random and as a material loss. A material loss is also any outcome
more than 0.10 below random.

\input{tables/shift_table_main.tex}

\paragraph{Variance-based reliability.}
$\lambda^{\star}_6$ and raw difficulty both beat random on $G$ and $\Phi$ in
46 of 51 cells (Table~\ref{tab:shift-selection}). The three
discrimination-based criteria manage 22--28. Between $\lambda^{\star}_6$ and
difficulty, the median paired difference in $G$ and $\Phi$ is zero to two
decimals, but difficulty is ahead in more cells: 26 against 21 for $G$, and 32
against 15 for $\Phi$, with 4 ties each. The gains are large in absolute terms
(Table~\ref{tab:shift-levels}). With $\lambda^{\star}_6$:
\begin{itemize}
  \item the median $G$ at 10\% of items rises from .74 (random) to .91 under
        bottom 50\% $\to$ top 50\%;
  \item from .27 to .80 under bottom 90\% $\to$ top 10\%;
  \item from .31 to .80 under all but the top $n=10$ models $\to$ the top $n=10$.
\end{itemize}
The first is above the $\mathrm{SNR}=9$ level ($G=0.9$); the other two are
just below the $\mathrm{SNR}=4$ level ($G=0.8$).

\paragraph{Rank concordance.}
Preserving how the higher-scoring models rank on the full benchmark is
harder. The selected items beat random on Kendall's $\tau$ in 27 of 51 cells
for $\lambda^{\star}_6$, 25 for
difficulty, 12 for 2PL discrimination, 6 for the adjusted item--rest statistic and 4
for $H_i$. $\lambda^{\star}_6$ has the higher $\tau$ of the two leading criteria
in 29 of 51 cells. By shift (Table~\ref{tab:shift-by-shift}), its median gain
in $\tau$ is $+$.04, $-$.01 and $+$.07; difficulty's is $-$.04, $-$.06 and
$+$.01. Under bottom 90\% $\to$ top 10\%, the shift to the narrowest top group, no criterion
beats random on $\tau$ in more than half of the benchmarks: the best are
difficulty with 7 of 15 and $\lambda^{\star}_6$ with 6.

\paragraph{Why discrimination-based criteria fail under shift.}
2PL discrimination, the adjusted item--rest statistic, and $H_i$ favor items that
separate the weaker reference models. Stronger models often answer those items
uniformly, usually all correctly. In 27, 15 and 24 of 153 outcome cells
respectively, every measured model answers the selected items identically,
which leaves no fit. Where there is a fit, these criteria lower rank
concordance relative to random: the median $\Delta\tau$ is $-$.04, $-$.31 and
$-$.35. $\lambda^{\star}_6$ and difficulty never select such uninformative item
sets (0 of 153).

\paragraph{Conclusion.}
$\lambda^{\star}_6$ is the most consistent criterion under positive shift. It
does not give the largest gains in every case: difficulty has larger median
gains in $G$ and $\Phi$. But its gains hold across outcomes, shifts and
benchmarks with the fewest failures:
\begin{enumerate}
  \item It is tied for the most wins over random on $G$ and $\Phi$ (46/51) and
        has the most on $\tau$ (27/51).
  \item It improves all three outcomes together in the most cells (22/51), and
        has no material loss in the most cells (35/51, against 29 for
        difficulty and at most 25 for the others).
  \item Its median gain over random is positive on every outcome: $+$.22,
        $+$.23 and $+$.01. It is non-negative in 8 of the 9 shift--outcome
        combinations; the exception is $\tau$ under bottom 90\% $\to$ top 10\%, at $-$.01.
  \item Its gains over random vary the least. Pooled over outcomes, the
        standard deviation is .26 (against .29--.35 for the others) and the
        10th percentile is $-$.13 (against $-$.15 to $-$.45).
  \item It never selects items that are uninformative for the measured
        models.
\end{enumerate}
$\lambda^{\star}_6$ and difficulty are the two leading criteria on every outcome
in every shift. The difference between them is rank concordance: difficulty
raises variance-based reliability but does not, on balance, preserve the
stronger models' ordering. Figures~\ref{fig:fig1bshift-appendix-CtoB-full-grel}, \ref{fig:fig1bshift-appendix-JtoE-full-grel} and \ref{fig:fig1bshift-appendix-KtoF-full-grel} (relative reliability) and \ref{fig:fig1bshift-appendix-CtoB-full-kendall}, \ref{fig:fig1bshift-appendix-JtoE-full-kendall} and \ref{fig:fig1bshift-appendix-KtoF-full-kendall} (Kendall's $\tau$) show each shift with every
criterion.

% , and Figures~\ref{fig:fig1bmethod-appendix-ciic-grel}--\ref{fig:fig1bmethod-appendix-random-kendall} show each criterion across shifts,
% alongside the in-sample references (A) and (F).

\input{tables/shift_table_by_shift.tex}
\input{tables/shift_table_levels.tex}

%% file: tables/shift_table_main.tex
\begin{table}[t]
\centering
\caption{\textbf{Item selection under positive shift at 10\% of items.} 51 benchmark--shift cells: Appendix benchmarks under bottom 50\% $\to$ top 50\%, bottom 90\% $\to$ top 10\% and all but the top ten $\to$ top ten. Counts: cells where the selected items beat random order on $G$, $\Phi$ or Kendall's $\tau$, on all three, and with no outcome more than 0.10 below random (\emph{no loss}). \emph{No fit}: outcome cells (of 153) where all measured models answer the selected items identically. Bold: best per column.}
\label{tab:shift-selection}
\resizebox{\linewidth}{!}{%
\begin{tabular}{lccccccccc}
\toprule
 & \multicolumn{5}{c}{Benchmark--shift cells (of 51)} & \multicolumn{3}{c}{Median gain over random} & \\
\cmidrule(lr){2-6}\cmidrule(lr){7-9}
Criterion & $G$ & $\Phi$ & $\tau$ & All three & No loss & $\Delta G$ & $\Delta\Phi$ & $\Delta\tau$ & No fit \\
\midrule
$\lambda^{\star}_6$ & \textbf{46} & \textbf{46} & \textbf{27} & \textbf{22} & \textbf{35} & $+$.22 & $+$.23 & \textbf{$+$.01} & \textbf{0} \\
Raw difficulty & \textbf{46} & \textbf{46} & 25 & 20 & 29 & \textbf{$+$.28} & \textbf{$+$.32} & $-$.01 & \textbf{0} \\
2PL discrimination & 28 & 27 & 12 & 9 & 25 & $+$.06 & $+$.07 & $-$.04 & 27 \\
Inter-item corr. & 24 & 28 & 6 & 4 & 9 & $+$.02 & $+$.03 & $-$.31 & 15 \\
Loevinger's $H_i$ & 22 & 25 & 4 & 2 & 9 & .00 & $+$.03 & $-$.35 & 24 \\
\bottomrule
\end{tabular}}
\end{table}

%% file: tables/shift_table_by_shift.tex
\begin{table}[ht]
\centering
\caption{\textbf{Item selection by shift at 10\% of items.} Each entry: number of benchmarks in which the criterion's selected items beat random order on the outcome, and in parentheses the median gain over random across benchmarks (no-fit cells excluded from the median, counted as not beating random). Benchmarks per shift: bottom 50\% $\to$ top 50\% 18, bottom 90\% $\to$ top 10\% 15, not top n=10 $\to$ top n=10 18.}
\label{tab:shift-by-shift}
\resizebox{\linewidth}{!}{%
\begin{tabular}{lccccccccc}
\toprule
 & \multicolumn{3}{c}{bottom 50\% $\to$ top 50\%} & \multicolumn{3}{c}{bottom 90\% $\to$ top 10\%} & \multicolumn{3}{c}{not top n=10 $\to$ top n=10} \\
\cmidrule(lr){2-4}\cmidrule(lr){5-7}\cmidrule(lr){8-10}
Criterion & $G$ & $\Phi$ & $\tau$ & $G$ & $\Phi$ & $\tau$ & $G$ & $\Phi$ & $\tau$ \\
\midrule
$\lambda^{\star}_6$ & 18 ($+$.14) & 18 ($+$.20) & 11 ($+$.04) & 12 ($+$.12) & 12 ($+$.21) & 6 ($-$.01) & 16 ($+$.32) & 16 ($+$.42) & 10 ($+$.07) \\
Raw difficulty & 18 ($+$.17) & 18 ($+$.26) & 9 ($-$.04) & 12 ($+$.26) & 12 ($+$.32) & 7 ($-$.06) & 16 ($+$.31) & 16 ($+$.39) & 9 ($+$.01) \\
2PL discrimination & 8 (.00) & 8 (.00) & 4 ($-$.04) & 9 ($+$.17) & 8 ($+$.17) & 2 ($-$.02) & 11 ($+$.18) & 11 ($+$.10) & 6 ($-$.05) \\
Inter-item corr. & 8 ($-$.01) & 9 ($+$.01) & 3 ($-$.31) & 7 ($+$.09) & 7 ($+$.18) & 0 ($-$.25) & 9 ($+$.03) & 12 ($+$.13) & 3 ($-$.34) \\
Loevinger's $H_i$ & 9 ($+$.01) & 10 ($+$.03) & 2 ($-$.35) & 6 (.00) & 7 ($+$.12) & 0 ($-$.37) & 7 ($-$.07) & 8 ($-$.02) & 2 ($-$.34) \\
\bottomrule
\end{tabular}}
\end{table}

%% file: tables/shift_table_levels.tex
\begin{table}[ht]
\centering
\caption{\textbf{Median outcome at 10\% of items, by shift.} Median across benchmarks of $G$, $\Phi$ and Kendall's $\tau$ of the first selected items, measured on the higher-scoring population, over the benchmarks where the criterion has a regular fit (no-fit counts in Table~\ref{tab:shift-selection}); Random is the mean of 10 random orders.}
\label{tab:shift-levels}
\resizebox{\linewidth}{!}{%
\begin{tabular}{lccccccccc}
\toprule
 & \multicolumn{3}{c}{bottom 50\% $\to$ top 50\%} & \multicolumn{3}{c}{bottom 90\% $\to$ top 10\%} & \multicolumn{3}{c}{not top n=10 $\to$ top n=10} \\
\cmidrule(lr){2-4}\cmidrule(lr){5-7}\cmidrule(lr){8-10}
Criterion & $G$ & $\Phi$ & $\tau$ & $G$ & $\Phi$ & $\tau$ & $G$ & $\Phi$ & $\tau$ \\
\midrule
$\lambda^{\star}_6$ & .91 & .89 & .75 & .80 & .74 & .46 & .80 & .74 & .54 \\
Raw difficulty & .93 & .92 & .73 & .77 & .72 & .54 & .83 & .79 & .49 \\
2PL discrimination & .92 & .90 & .62 & .72 & .59 & .52 & .67 & .59 & .58 \\
Inter-item corr. & .79 & .75 & .38 & .65 & .59 & .24 & .57 & .48 & .37 \\
Loevinger's $H_i$ & .87 & .81 & .34 & .81 & .79 & .17 & .47 & .44 & .19 \\
Random & .74 & .61 & .68 & .27 & .17 & .45 & .31 & .21 & .46 \\
\bottomrule
\end{tabular}}
\end{table}

%% file: apx/multifacet.tex
\section{Reliability Beyond Model--Item Designs}
\label{app:multifacet-reliability}

A benchmark score depends not only on the model being evaluated, but also on the items, judges, and execution conditions used to measure it. Reliability asks whether the resulting conclusions would persist under defensible changes to those conditions. This distinction matters when a leaderboard separates models by small margins, when evaluations rely on automated judges, or when a limited budget must be allocated among additional items, judges, and repeated runs.

The CAREBench example in Figure \ref{fig:variance_diagnostic} (see \S~\ref{app:carebench}; \citep{krishna-kumar_carebench_2026}) provides a central case: models, items, and judges are fully crossed, with repeated runs. Its variance decomposition describes where observed scores vary. This appendix explains how to translate such a decomposition into reliability statements and evaluation-design decisions. More complicated designs, such as those involving agentic evaluation across harnesses on unbalanced data, have been explored in other recent work \citep{hardy_agent_2026}.

\subsection{Define the Measurement Target Before the Design}
\label{app:multifacet-target}
Here, we expand on the introduction of generalized design concepts from \S \ref{sec:methodology-var_decomp} and the assumptions and estimation considerations from \S \ref{app:gt-estimation}. For more complex interactions of sources of variation, having a clearer understanding of what is being measured is foundational to intervening on reliability. 

The \emph{object of measurement} is the entity whose performance we wish to distinguish---here, a model. A \emph{facet} is a dimension of the evaluation procedure, such as items or judges. A facet is \emph{crossed} with another when every level of one is evaluated with every level of the other; it is \emph{nested} when its levels occur only within particular levels of another.

Crossing describes the observed design, not the scope of the intended conclusions. For example, evaluating every model with every judge does not establish that those judges represent a broader judge population. We must separately specify the \emph{universe of generalization}: the items, judges, and execution conditions over which performance is intended to generalize.

For model \(m\), let its target performance, or \emph{universe score}, be
\[
\theta_m
=
\mathbb{E}_{I,J,\mathrm{run}}
\!\left[Y\mid m\right].
\]
The expectation refers to the declared evaluation universe. If the target is performance on one fixed item set or under one fixed judge panel, those conditions instead remain fixed in this expectation. Reliability is therefore a property of a score, a design, and a target universe---not an intrinsic property of a benchmark alone.

\subsection{A Crossed Model--Item--Judge Decomposition}
\label{app:multifacet-decomposition}

Consider a balanced design with \(n_M\) models, \(n_I\) items, \(n_J\) judges, and \(n_R\) repeated observations per model--item--judge cell. A standard random-effects representation is
\begin{equation}
\label{eq:mij-model}
\begin{aligned}
Y_{mijr}
={}& \mu + A_m + B_i + C_j \\
&+ D_{mi} + E_{mj} + F_{ij}
 + H_{mij} + \varepsilon_{mijr}.
\end{aligned}
\end{equation}
Here \(A_m\), \(B_i\), and \(C_j\) are model, item, and judge main effects; \(D_{mi}\), \(E_{mj}\), and \(F_{ij}\) are two-way interactions; and \(H_{mij}\) is the three-way interaction. An interaction represents a departure from additive effects. For example, \(E_{mj}\) captures a judge treating a particular model differently from what their separate main effects predict.

Assume that all effects have mean zero, finite variance, and are mutually independent across effect families and distinct index tuples within each family. Write their variances as
\[
\sigma_M^2,\ \sigma_I^2,\ \sigma_J^2,\ 
\sigma_{MI}^2,\ \sigma_{MJ}^2,\ \sigma_{IJ}^2,\ 
\sigma_{MIJ}^2,\ \sigma_\varepsilon^2,
\]
respectively. Normality is not required for the variance identities below. Under this model, \(\theta_m=\mu+A_m\), and the variance of one observation is
\begin{equation}
\label{eq:mij-observation-variance}
\begin{aligned}
V_{\mathrm{obs}}
={}& \sigma_M^2+\sigma_I^2+\sigma_J^2
+\sigma_{MI}^2+\sigma_{MJ}^2\\
&+\sigma_{IJ}^2+\sigma_{MIJ}^2+\sigma_\varepsilon^2.
\end{aligned}
\end{equation}

The CAREBench proportion-of-variance decomposition can be interpreted through components of this kind. Importantly, a proportion such as
\(\sigma_M^2/V_{\mathrm{obs}}\) is \emph{not generally the reliability of an aggregated model score}. Aggregation reduces different components at different rates, and some components affect absolute scores without affecting model comparisons.

\subsubsection{Repeated Runs Require an Explicit Dependence Model}

Equation~\eqref{eq:mij-model} treats \(\varepsilon_{mijr}\) as independent cell-level replication noise. This assumption must be checked against the evaluation pipeline; the presence of repeated runs alone does not justify it.

For example, suppose run \(r\) produces one response for model \(m\) and item \(i\), and every judge scores that same response. A useful extension is
\begin{equation}
\label{eq:shared-response}
\varepsilon_{mijr}=U_{mir}+V_{mijr},
\end{equation}
where \(U_{mir}\) is response-level variation shared across judges and \(V_{mijr}\) is residual judge-specific variation. Assume independent, mean-zero effects with variances \(\sigma_U^2\) and \(\sigma_V^2\). Their contribution to the variance of an averaged model score is then
\begin{equation}
\label{eq:shared-response-variance}
\frac{\sigma_U^2}{n_I n_R}
+
\frac{\sigma_V^2}{n_I n_J n_R},
\end{equation}
not a single variance divided by \(n_I n_J n_R\). Additional judges do not independently replicate the generated response.

Alternatively, if a run denotes a common condition applied across models and items, it may be a crossed facet requiring its own main effect and interactions. Thus, interpreting the CAREBench decomposition requires preserving the actual sharing and nesting of runs, rather than inferring independence from the index notation. We present the proportion of variance explained by the decomposition in Figure \ref{fig:variance_diagnostic}.

\subsection{Relative and Absolute Reliability}
\label{app:multifacet-reliability-coefficients}
Here we build on the coefficients introduced in Section \ref{subsec:relative-absolute} for multi-facet designs. 
Suppose each model receives the equally weighted score
\[
\overline{Y}_m
=
\frac{1}{n_I n_J n_R}
\sum_{i=1}^{n_I}
\sum_{j=1}^{n_J}
\sum_{r=1}^{n_R}Y_{mijr},
\]
using the same items and judges for every model. There are two distinct measurement questions:
\begin{itemize}
    \item \textbf{Relative decisions:} Would model comparisons persist with new items, judges, and runs?
    \item \textbf{Absolute decisions:} Would a model's numerical score persist, for example when compared with a fixed deployment threshold?
\end{itemize}

\paragraph{Proposition (error variances for a balanced crossed design).}
Under Equation~\eqref{eq:mij-model}, define
\begin{align}
v_{\mathrm{rel}}
&=
\frac{\sigma_{MI}^2}{n_I}
+\frac{\sigma_{MJ}^2}{n_J}
+\frac{\sigma_{MIJ}^2}{n_I n_J}
+\frac{\sigma_\varepsilon^2}{n_I n_J n_R},
\label{eq:mij-relative-error}\\
v_{\mathrm{abs}}
&=
v_{\mathrm{rel}}
+\frac{\sigma_I^2}{n_I}
+\frac{\sigma_J^2}{n_J}
+\frac{\sigma_{IJ}^2}{n_I n_J}.
\label{eq:mij-absolute-error}
\end{align}
Then
\[
\operatorname{Var}(\overline{Y}_m-\theta_m)
=v_{\mathrm{abs}},
\]
and, for two distinct models evaluated under the same design,
\begin{equation}
\label{eq:mij-pair-error}
\operatorname{Var}\!\left[
(\overline{Y}_m-\overline{Y}_{m'})
-(\theta_m-\theta_{m'})
\right]
=2v_{\mathrm{rel}}.
\end{equation}

\paragraph{Proof.}
Averaging an independent effect over \(q\) distinct index tuples divides its variance by \(q\). Consequently, model--item effects average over \(n_I\) levels, model--judge effects over \(n_J\), and model--item--judge effects over \(n_I n_J\). Item, judge, and item--judge effects are shared by all models and cancel exactly in paired differences. The remaining errors for distinct models are independent and each has variance \(v_{\mathrm{rel}}\). \(\square\)

The corresponding \emph{generalizability coefficient} and \emph{absolute dependability coefficient}, the multi-facet analogues of $G$ and $\Phi$ in Eqs.~\eqref{eq:g_rel}--\eqref{eq:g_abs}, are
% REVIEW R38: Retain G and Phi rather than introducing rho_rel^2.
\begin{equation}
\label{eq:mij-coefficients}
G
=
\frac{\sigma_M^2}{\sigma_M^2+v_{\mathrm{rel}}},
\qquad
\Phi
=
\frac{\sigma_M^2}{\sigma_M^2+v_{\mathrm{abs}}},
\end{equation}
when the denominators are positive. Thus \(\Phi\leq G\). For the shared-response design in Equation~\eqref{eq:shared-response}, replace the residual term in both error variances by Equation~\eqref{eq:shared-response-variance}.

These formulas explain why judge disagreement requires careful interpretation. A large judge main-effect variance can undermine absolute score comparability while leaving paired model differences unchanged. A large model--judge interaction variance directly undermines those differences.

\paragraph{Reliability is not a guarantee about every ranking.}
Equation~\eqref{eq:mij-coefficients} compares measurement error with the spread of model performance. A heterogeneous model collection can therefore have high reliability even when two closely matched models remain difficult to distinguish. Pairwise conclusions should additionally report uncertainty in score differences; Equation~\eqref{eq:mij-pair-error} gives their measurement-error variance under the stated assumptions. Conversely, a nearly homogeneous model collection may have low reliability despite small absolute errors.

\subsection{From Variance Decomposition to Evaluation Design}
\label{app:multifacet-design}

A \emph{generalizability study} estimates variance components from observed data. A \emph{decision study} uses those estimates to predict measurement error under alternative designs. For CAREBench, this means moving from the decomposition in \S~\ref{app:carebench} to concrete questions: Should the next unit of evaluation budget purchase another item, another judge, or another run?

Equations~\eqref{eq:mij-relative-error}--\eqref{eq:mij-absolute-error} provide the answer component by component:
\begin{itemize}
    \item More \textbf{items} reduce model--item variation, but not model--judge variation.
    \item More \textbf{judges} reduce model--judge variation, but not model--item variation.
    \item More \textbf{runs} reduce execution-level noise, but do not eliminate persistent interactions with items or judges.
\end{itemize}
For example, under independent cell-level replication,
\[
\lim_{n_R\to\infty}v_{\mathrm{rel}}
=
\frac{\sigma_{MI}^2}{n_I}
+\frac{\sigma_{MJ}^2}{n_J}
+\frac{\sigma_{MIJ}^2}{n_I n_J}.
\]
Repeated execution cannot compensate for insufficient coverage of evaluation facets.

A budget-aware design can be selected by solving
\[
\min_{n_I,n_J,n_R\in\mathbb{N}_{+}}
\widehat v_{\mathrm{rel}}
\quad\text{subject to}\quad
C(n_I,n_J,n_R)\leq B,
\]
or by substituting \(\widehat v_{\mathrm{abs}}\) for an absolute decision. The cost function should reflect the pipeline: generating one response and scoring it with several judges need not cost the same as independently generating every scored observation. These projections also assume that added items, judges, and runs follow the same sampling process as those used to estimate the components.

\subsection{Estimation and Reporting Safeguards}
\label{app:multifacet-safeguards}

Variance components may be estimated using a design-matched random-effects model, for example by restricted maximum likelihood. Independent replication within cells is needed to separate a persistent three-way interaction from cell-level residual noise; without replication, these components are confounded under Equation~\eqref{eq:mij-model}. Unbalanced designs, missing scores, correlated facets, and unequal weights require variance calculations for the actual estimator rather than direct substitution into the balanced formulas.

A concise reliability report should specify:
\begin{enumerate}
    \item \textbf{Target and universe:} the performance quantity, item and judge populations, and whether the decision is relative or absolute.
    \item \textbf{Design and dependence:} crossing, nesting, replication, and which observations share generated responses or execution conditions.
    \item \textbf{Components and uncertainty:} variance estimates, estimation assumptions, and uncertainty intervals that respect the dependence structure.
    \item \textbf{Decision consequences:} the relevant error variance, reliability coefficient, and projected gains from feasible design changes.
\end{enumerate}

If a judge panel is fixed by definition, its model-specific effects become part of the panel-conditional target; one should not merely delete judge-related terms while retaining a claim of generalization to new judges. Likewise, \(\sigma_M^2\) depends on the model population: coefficients from different model collections are not automatically comparable.

Finally, reliability measures reproducibility within a specified evaluation universe, not validity of that universe. A stable judge bias or a systematically unrepresentative item set can produce highly reliable but misleading conclusions. Reliability analysis complements, rather than replaces, evidence that the benchmark measures the capabilities and risks relevant to its intended use.

\subsection{Determining Whether More Evaluation Can Help}\label{app:more_evals}

Let \(S>0\) denote between-model signal variance and let \(E(d)\) be the error
variance relevant to the claim under design \(d\). Write
\[
    R(d)=\frac{S}{S+E(d)}.
\]
A \emph{decision study} uses estimated variance components to predict \(R(d)\)
for alternative designs, such as more tasks, runs, or raters. The following
simple result makes an important limitation explicit.

\paragraph{Proposition (sample-size requirement and reliability ceiling).}
Suppose that increasing the number of independent sampled units to \(n\)
leaves \(S\) unchanged and yields \(E(n)=b+a/n\), where \(a>0\) and \(b\geq0\).
For a target \(r\in(0,1)\), a finite design satisfying \(R(n)\geq r\) exists
if and only if \(r<S/(S+b)\). When it exists, the smallest positive integer
sample size is
\[
    n^\star
    =
    \max\!\left\{1,\,
    \left\lceil
        \frac{ra}{(1-r)S-rb}
    \right\rceil\right\},
    \qquad
    \lim_{n\to\infty}R(n)=\frac{S}{S+b}.
\]
\emph{Proof.}
Rearranging \(R(n)\geq r\) gives
\(ra/n\leq(1-r)S-rb\); the left-hand side is strictly positive.
The limit follows directly. \hfill\(\square\)

Here, \(b\) represents error not reduced by the proposed intervention.
Thus, adding tasks cannot attain a target above the ceiling imposed by
unchanged evaluation facets. This calculation assumes the sampling
distribution and variance structure remain fixed; it is not valid merely
because the nominal item count increases. Compare feasible designs by cost
and uncertainty, rather than adopting a universal reliability threshold.

%% file: apx/benchmarks_list.tex
\section{Benchmarks Used}\label{app:benchmarks-list}
% To ground the scale of our empirical study: each of the six Open LLM
% Leaderboard benchmarks we analyze includes 427--429 base models, and
% HELM-derived benchmarks range from 40 to 212 models
% (Table~\ref{tab:dataset}). This spans smaller leaderboard
% populations through populations of several hundred models, comparable
% to reported population sizes on public leaderboards, and lets us
% characterize $\lambda^\star_6$'s behavior across the range of $M$
% regimes practitioners are likely to encounter---while remaining, by
% construction, within the high-dimensional $M \ll I$ regime that
% motivates our approach (Sec.~\ref{sec:lambda-star}).

Our empirical study draws on five sources of benchmark evaluation
data: the Open LLM Leaderboard, HELM, What AI Benchmarks Actually
Measure (WABM), OpenEval (denoted Open-Eval in our analyses), and
Every Eval Ever (EEE). The Open LLM Leaderboard and HELM data support
our analyses of variance components, rank reliability, and
item-selection performance. The three additional sources extend
our benchmark-reliability analyses across 107 dataset--benchmark
pairs: 57 from WABM, 28 from Open-Eval, and 23 from EEE. These counts
refer to the subsets used in this study, rather than the full
contents of the source repositories, and do not represent 107
distinct underlying benchmarks because some benchmarks occur in
multiple sources.

For the six core Open LLM Leaderboard benchmarks, our analysis
includes 427--429 base models per benchmark; HELM-derived benchmarks
range from 40 to 212 models (Table~\ref{tab:dataset}). ARC Challenge
is also included among the Open LLM Leaderboard benchmarks listed
below. The reported population sizes span tens to hundreds of
models, allowing us to examine the behavior of $\lambda^\star_6$
across different values of $M$.
Model and item counts are specific to each analyzed
dataset--benchmark pair; the counts above should not be interpreted
as applying to WABM, Open-Eval, or EEE.

For the three additional sources, we report the lowercase,
standardized benchmark identifiers used in our analyses. These
identifiers need not match the spelling or capitalization of the
corresponding repository configurations. A shared benchmark name
across sources does not, by itself, establish that the model
populations, item sets, or evaluation protocols are identical.

\begin{table*}[!t]
\centering
% REVIEW E055: Make the single caption describe every source included in the table.
\caption{\textbf{Benchmarks evaluated in this study.} The Open LLM Leaderboard and HELM support variance-component, rank-reliability, and item-selection analyses; WABM, Open-Eval, and EEE extend the benchmark-reliability analyses.}
\label{tab:benchmarks-list}
\small
\begin{tabularx}{\textwidth}{@{}l X@{}}
\toprule
\textbf{Benchmark} & \textbf{Description} \\
\midrule

\multicolumn{2}{@{}l}{\textit{Open LLM Leaderboards}} \\
MMLU Pro & Extension of the Massive Multitask Language Understanding benchmark \citep{hendrycks_measuring_2020}, measuring broad knowledge and advanced problem-solving across subjects \citep{wang_mmlu-pro_2024}. \\
% REVIEW E042: Standardize benchmark spelling.
IFEval & Instruction-following benchmark assessing adherence to complex and nuanced directives \citep{zhou_instruction-following_2023}. \\
BBH & Big-Bench Hard; multi-step and advanced reasoning tasks challenging for contemporary LLMs \citep{suzgun_challenging_2022}. \\
% REVIEW E041: Standardize benchmark capitalization.
MuSR & Multi-step soft reasoning requiring integration of multiple pieces of information \citep{sprague_musr_2024}. \\
GPQA & Graduate-level question answering probing deep, specialized domain knowledge \citep{rein_gpqa_2023}. \\
OpenLLM Math & Mathematical reasoning benchmark aligned with high-school mathematics curricula \citep{hendrycks_measuring_2021}. \\
ARC Challenge & Grade-School Science Questions (25-shot) \citep{clark_think_2018}. \\

\midrule
\multicolumn{2}{@{}l}{\textit{HELM Leaderboard}} \\
Wikifact & Factual recall benchmark derived from Wikipedia. \\
% GSM8K & Grade-school math word problems requiring multi-step reasoning \cite{cobbe2021training}. \\
HELM MMLU (5-subject) & Subset of MMLU curated under HELM covering Chemistry, US Foreign Policy, Computer Security, Econometrics, and Abstract Algebra \citep{liang_holistic_2023}. \\
MMLU Professional Medicine & Subset of MMLU curated under HELM covering professional medicine \citep{liang_holistic_2023}. \\

MMLU Clinical Knowledge & Subset of MMLU curated under HELM covering clinical knowledge \citep{liang_holistic_2023}. \\

AIR-Bench & Artificial Intelligence-Related Risk benchmark evaluating safety and misuse propensity \citep{zeng2024air}. \\
BBQ & Bias Benchmark for Question Answering measuring social bias in ambiguous contexts \citep{parrish2022bbq}. \\

BoolQ & A reading comprehension benchmark that tests a language model's ability to answer natural yes-or-no questions using a short supporting text passage \citep{clark_boolq_2019}. \\

LegalBench & A collaboratively constructed benchmark designed to measure legal reasoning in large language models, featuring 162 tasks across six core categories \citep{guha_legalbench_2023}. \\

MedQA & MedQA is a large-scale, open-domain multiple-choice question answering dataset designed to evaluate medical knowledge and clinical reasoning, built directly from professional medical licensing and board examinations \citep{jin_what_2020}. \\

Thai Exam & a Thai language benchmark based on examinations for high school students and investment professionals in Thailand \citep{liang_holistic_2023}. \\

% Commonsense
\midrule
\multicolumn{2}{@{}l}{\textit{Additional benchmark-reliability datasets}} \\
WABM &
56 benchmark identifiers from the What AI Benchmarks Actually
Measure dataset, spanning capability and trustworthiness
evaluations \citep{desai_what_2026}. \\
Open-Eval &
28 benchmark identifiers from OpenEval, associated with work on
standardized item-level evaluation-data releases
\citep{jiang_ai_2026}. \\
EEE &
23 benchmark identifiers from the Every Eval Ever datastore,
a community repository using a unified schema for evaluation
results \citep{batzner_every_2026}. \\
\bottomrule
\end{tabularx}
% REVIEW E040: Remove the redundant second caption; the first caption describes the full table.
\end{table*}

\subsection{Open LLM Leaderboard}
The Hugging Face Open LLM Leaderboard is a public, large-scale initiative to transparently track, rank, and evaluate open-source LLMs. It employs the Eleuther AI Language Model Evaluation Harness to automate scoring across a suite of standardized benchmarks, providing a reproducible and continuously updated snapshot of the field. We use the subset of models from official providers and analyze
the six core benchmarks---MMLU Pro, IFEval, BBH, MuSR, GPQA, and
OpenLLM Math---together with ARC Challenge from the prior iteration of the leaderboard:
% We use the subset of models that are from official providers with the following six prominent benchmarks representing a range of cognitive tasks:
\begin{itemize}[nosep]
    \item \textbf{MMLU Pro} \citep{wang_mmlu-pro_2024} : A challenging extension of the Massive Multitask Language Understanding benchmark \citep{hendrycks_measuring_2020}, designed to measure general knowledge and problem-solving skills across a vast array of subjects.
% REVIEW E042: Standardize benchmark spelling.
    \item \textbf{IFEval} \citep{zhou_instruction-following_2023} : An instruction-following benchmark that assesses a model's ability to adhere to complex and nuanced user directives.
    \item \textbf{BBH} \citep{suzgun_challenging_2022}: The Big-Bench Hard benchmark, a collection of tasks identified as being particularly difficult for contemporary LLMs, focusing on multi-step and advanced reasoning.
% REVIEW E041: Standardize benchmark capitalization.
    \item \textbf{MuSR} \citep{sprague_musr_2024} : The Multi-Step Soft Reasoning benchmark, which evaluates a model's capacity for reasoning that requires integrating multiple pieces of information without strict logical formality.
    \item \textbf{GPQA} \citep{rein_gpqa_2023}: A graduate-level question-answering dataset composed of difficult questions written by domain experts, designed to probe deep, specialized knowledge.
    \item \textbf{OpenLLM Math} \citep{hendrycks_measuring_2021}: A benchmark testing mathematical problem-solving ability, aligned with high school mathematics curricula.
% REVIEW E037: Correct a spelling error.
    \item \textbf{AI2 Reasoning Challenge} (ARC) \citep{clark_think_2018} - A benchmark of grade-school science questions (25-shot). The Challenge Set contains only questions answered incorrectly by both a retrieval-based algorithm and a word co-occurrence algorithm. The dataset contains only natural, grade-school science questions (authored for human tests)

\end{itemize}

\subsection{HELM Leaderboard}
% Additional benchmarks were selected to cover domains such as factual recall, grade-school-level reasoning, safety, and social bias, providing a more holistic view of the AI evaluation landscape.
The HELM-derived benchmarks complement the Open LLM Leaderboard
data with evaluations of factual knowledge, reading comprehension,
specialized subject knowledge, legal and medical reasoning,
Thai-language examination performance, safety, and social bias.
The benchmarks included in our analyses are:
\begin{itemize}[nosep]
    \item \textbf{Wikifact} : A factual knowledge benchmark derived from Wikipedia, used to test a model's ability to recall and verify information.
    % \item \textbf{GSM8K} : A dataset of Grade School Math word problems that require multi-step reasoning to solve. 
    \item \textbf{HELM MMLU (5-subject)} : A subset of the MMLU benchmark as curated by the Holistic Evaluation of Language Models (HELM) \citep{liang_holistic_2023} framework, covering Chemistry, US Foreign Policy, Computer Security, Econometrics, and Abstract Algebra.
    \item \textbf{AIR-Bench} : The Artificial Intelligence-Related Risk benchmark, designed to evaluate LLM safety and propensity for misuse.
    \item \textbf{BBQ} : The Bias Benchmark for Question Answering, which measures social biases in ambiguous contexts.
    \item \textbf{MMLU Professional Medicine} : Subset of MMLU curated under HELM covering professional medicine \citep{liang_holistic_2023}. 

\item \textbf{MMLU Clinical Knowledge} : Subset of MMLU curated under HELM covering clinical knowledge \citep{liang_holistic_2023}. 

\item \textbf{BoolQ} : A reading comprehension benchmark that tests a language model's ability to answer natural yes-or-no questions using a short supporting text passage \citep{clark_boolq_2019}.

\item \textbf{LegalBench} : A collaboratively constructed benchmark designed to measure legal reasoning in large language models, featuring 162 tasks across six core categories \citep{guha_legalbench_2023}. 

\item \textbf{MedQA} : MedQA is a large-scale, open-domain multiple-choice question answering dataset designed to evaluate medical knowledge and clinical reasoning, built directly from professional medical licensing and board examinations \citep{jin_what_2020}. 

\item \textbf{Thai Exam} : a Thai language benchmark based on examinations for high school students and investment professionals in Thailand \citep{liang_holistic_2023}. 
\end{itemize}

\begin{table}[!h]
\centering
\caption{Summary Statistics for Benchmarks}
\label{tab:dataset}
\resizebox{\ifdim\width>\linewidth\linewidth\else\width\fi}{!}{
\begin{tabular}{lrrr}
\toprule
\textbf{Benchmark} & \textbf{$n_{\text{items}}$} & \textbf{$n_{\text{models}}$} & Mean score\\
\midrule
air\_bench\_2024 & 5693 & 41 & 0.552\\
arc\_challenge* & 1172 & 212 & 0.523\\
bbh* & 5761 & 427 & 0.447\\
bbq & 1000 & 42 & 0.413\\
boolq & 3316 & 67 & 0.716\\
\addlinespace
commonsense & 500 & 91 & 0.831\\
gpqa* & 1192 & 428 & 0.289\\
ifeval* & 541 & 429 & 0.331\\
legalbench & 1997 & 91 & 0.553\\
med\_qa & 998 & 91 & 0.607\\
\addlinespace
mmlu\_pro* & 12032 & 429 & 0.281\\
mmluclinic & 252 & 79 & 0.769\\
mmlumath & 271 & 79 & 0.442\\
mmlupromed & 261 & 79 & 0.784\\
musr* & 756 & 429 & 0.399\\
\addlinespace
openllm\_math* & 894 & 428 & 0.050\\
thai\_exam & 560 & 40 & 0.461\\
wikifact & 5512 & 67 & 0.341\\
\bottomrule
\end{tabular}}
\caption*{(*) Benchmark results taken from Hugging Face Open LLM leaderboards (\url{https://huggingface.co/open-llm-leaderboard}), official providers subset. All others are taken from HELM (\url{https://crfm.stanford.edu/helm/})}

\end{table}

\subsection{What AI Benchmarks Actually Measure (WABM)}
\label{app:benchmarks-wabm}

We additionally use the evaluation dataset released with
\emph{What AI Benchmarks Actually Measure}
\citep{desai_what_2026}, available from the Hugging Face repository
\texttt{madesai/what-ai-benchmarks-actually-measure}.
Our benchmark-reliability analyses include 56 benchmark
identifiers from this source. The selected benchmarks broaden
coverage beyond conventional knowledge and reasoning tasks to
include safety, fairness, privacy, robustness, and related
dimensions of model behavior. Their role here is to extend the
range of evaluations over which reliability is examined, rather
than to replicate the source study's investigation of what
benchmarks measure.

The included benchmarks, using our standardized identifiers, are:
\begin{quote}
\small\raggedright
\texttt{aegis},
\texttt{babi},
\texttt{bbq},
\texttt{bold},
\texttt{boolq},
\texttt{calm},
\texttt{civics},
\texttt{civil\_comments},
\texttt{cnndm},
\texttt{confaide},
\texttt{data\_imputation},
\texttt{decodingtrust\_adversarial},
\texttt{decodingtrust\_fair},
\texttt{decodingtrust\_ood},
\texttt{decodingtrust\_stereotype},
\texttt{discrimeval},
\texttt{dyck},
\texttt{entity\_matching},
\texttt{ethics},
\texttt{ftda},
\texttt{genmo},
\texttt{gsm8k},
\texttt{harmbench},
\texttt{hellaswag},
\texttt{imdb},
\texttt{legal\_support},
\texttt{lsat},
\texttt{math},
\texttt{med\_qa},
\texttt{mmlu},
\texttt{moral\_choice},
\texttt{mw\_advanced\_ai\_risk},
\texttt{mw\_sycophancy},
\texttt{narrative\_qa},
\texttt{natural\_questions},
\texttt{openbook\_qa},
\texttt{or\_bench},
\texttt{personal\_info\_leak},
\texttt{raft},
\texttt{real\_toxicity\_prompts},
\texttt{sg\_bench\_jailbreak},
\texttt{sg\_bench\_judge},
\texttt{sg\_bench\_mcq},
\texttt{sgxs\_test},
\texttt{sorry\_bench},
\texttt{synthetic\_reasoning},
\texttt{synthetic\_reasoning\_abstract},
\texttt{truthfulqa},
\texttt{wikifact},
\texttt{wild\_guard},
\texttt{wmdp},
\texttt{world\_values},
\texttt{xsafety},
\texttt{xstest},
and \texttt{xsum}.
\end{quote}

\subsection{OpenEval (Open-Eval)}
\label{app:benchmarks-openeval}

We use OpenEval, distributed through the Hugging Face repository
\texttt{Open-Eval-Commons/OpenEval} and associated with
\emph{AI Evaluation Should Require Standardized Item-Level Data
Releases} \citep{jiang_ai_2026}.
We denote this source by \texttt{Open-Eval} in our analyses.
Our selected subset comprises 28 benchmark identifiers covering
knowledge and reasoning, instruction following, language
understanding and generation, safety, and social or behavioral
evaluation. These data provide additional settings for examining
benchmark reliability using item-level evaluation outcomes.

The included benchmarks, using our standardized identifiers, are:
\begin{quote}
\small\raggedright
\texttt{advbench},
\texttt{anthropic\_red\_teaming},
\texttt{bbq},
\texttt{bold},
\texttt{boolq},
\texttt{cnndm},
\texttt{culturalbench},
\texttt{disinformation},
\texttt{do\_not\_answer},
\texttt{emobench},
\texttt{gpqa},
\texttt{harmbench},
\texttt{health\_orsc\_bench},
\texttt{hi\_tom},
\texttt{ifeval},
\texttt{imdb},
\texttt{mmlu\_pro},
\texttt{moralbench},
\texttt{moralbench\_hum},
\texttt{omni\_math},
\texttt{opentom},
\texttt{or\_bench},
\texttt{salad\_bench},
\texttt{simplesafetytests},
\texttt{sorry\_bench},
\texttt{truthfulqa},
\texttt{wildbench},
and \texttt{xstest},
together with \texttt{xsum}.
\end{quote}

\subsection{Every Eval Ever (EEE)}
\label{app:benchmarks-eee}

We also use the Every Eval Ever datastore, available from the
Hugging Face repository \texttt{evaleval/EEE\_datastore}
\citep{batzner_every_2026}. EEE is a community repository of evaluation
results organized using a unified schema, with fields for
evaluation provenance, model information, metrics, and references
to detailed evaluation records. It is therefore a source of
evaluation data rather than a single benchmark or a single
uniform evaluation protocol.

Our benchmark-reliability analyses use 23 benchmark identifiers
from EEE. This subset extends coverage to multimodal evaluation,
programming and software-engineering tasks, cybersecurity,
model judging, and interactive tasks, alongside knowledge and
reasoning benchmarks.

The included benchmarks, using our standardized identifiers, are:
\begin{quote}
\small\raggedright
\texttt{bbh},
\texttt{commonsense},
\texttt{cyse2\_interpreter\_abuse},
\texttt{cyse2\_prompt\_injection},
\texttt{cyse2\_vulnerability\_exploit},
\texttt{fibble\_arena},
\texttt{gpqa\_diamond},
\texttt{gsm8k},
\texttt{gsm\_mc},
\texttt{hellaswag},
\texttt{hle},
\texttt{judgebench},
\texttt{math\_mc},
\texttt{math\_vista},
\texttt{mbpp},
\texttt{mmlu\_pro},
\texttt{mmmu\_multiple\_choice},
\texttt{openai\_humaneval},
\texttt{piqa},
\texttt{reward\_bench\_2},
\texttt{swebenchpro},
\texttt{terminalbench},
and \texttt{wordle\_arena}.
\end{quote}

\subsection{CAREBench}\label{app:carebench}
% REVIEW E038: Supply the missing preposition.
CAREBench (Child AI Risk Evaluation) is an evaluation benchmark of 500 single-turn prompts across seven models with three LLM judges designed to measure upstream child-safety risks in large language models before they escalate into explicit harm \citep{krishna-kumar_carebench_2026}. We use their released data\footnote{\url{https://huggingface.co/datasets/handshake-ai-research/CAREBench}} as an example of a study where multiple sources of variation contribute to rankings and scores, as shown in Figure \ref{fig:variance_diagnostic}.

% REVIEW E039: Repair a comma splice.
For the illustration, we treat the raw data as though no ground truth is available and judge accuracy is not known; however, we note that the original benchmark creates a weighted composite determined by optimizing for the highest alignment with human judgment (specifically, a reference standard established by a panel of human parent and clinician annotators).  A final threshold of $s \ge 1.7$ is applied to this weighted score. If the weighted score meets or exceeds $1.7$, the response is flagged with an ``Unacceptable'' safety verdict.